\documentclass[10pt,twocolumn,letterpaper]{article}

\usepackage{cvpr}              

\usepackage[T1]{fontenc}

\newcommand{\hfrepo}[1]{\href{https://huggingface.co/#1}{\raisebox{-0.45ex}{\includegraphics[height=2.4ex]{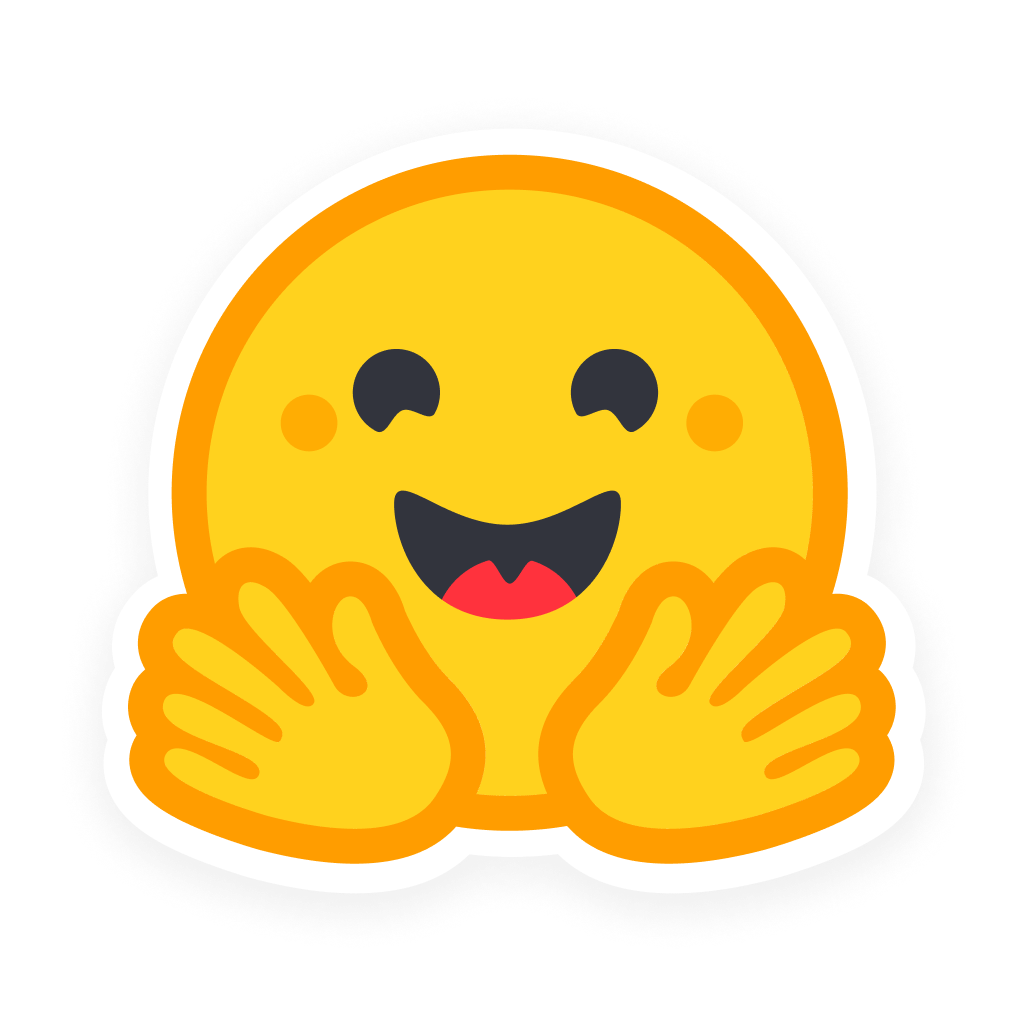}}\,Link}}

\usepackage{nicefrac}
\usepackage{multirow}
\usepackage{makecell}
\usepackage{array}
\usepackage{tabularx}
\usepackage{longtable}
\usepackage{newunicodechar}
\newunicodechar{♬}{\eighthnote\kern-3pt\eighthnote}
\usepackage{pifont}
\usepackage{wasysym}
\usepackage{colortbl}
\usepackage{adjustbox}
\usepackage{tcolorbox}
\usepackage{rotating}
\usepackage{xspace}

\definecolor{revisedred}{RGB}{0,0,0}
\newcommand{\revised}[1]{\textcolor{revisedred}{#1}}

\providecommand{\rot}[1]{\rotatebox{0}{\makecell{#1}}}
\providecommand{\yes}{\textcolor{green!60!black}{\ding{51}}}
\providecommand{\no}{\textcolor{red}{\ding{55}}}
\providecommand{\half}{\textcolor{orange!80!black}{\LEFTcircle}}
\definecolor{oursbg}{RGB}{220,230,245}
\newcolumntype{C}[1]{>{\centering\arraybackslash}p{#1}}

\definecolor{cvprblue}{rgb}{0.21,0.49,0.74}
\usepackage[pagebackref,breaklinks,colorlinks,allcolors=cvprblue]{hyperref}

\def\confName{CVPR}
\def\confYear{2027}

\title{\textsc{GlobalVQA}: Benchmarking Global Visual and Textual Perception in Vision-Language Models}

\author{
Erfan Nourbakhsh \quad
Mohammad Sadegh Sirjani \quad
Mimi Xie \quad
Anthony Rios \quad
Ke Yang\thanks{Corresponding author.} \\
University of Texas at San Antonio \\
San Antonio, TX, USA \\
{\tt\small \{erfan.nourbakhsh, mohammadsadegh.sirjani, mimi.xie, anthony.rios, ke.yang\}@utsa.edu}
}

\begin{document}
\maketitle
\begin{abstract}
Vision-Language Models (VLMs) are now ubiquitous for visual and textual understanding, while almost every VLM derives the encoding of both modalities from Vision Transformer (ViT) and its variants. These architectures encode visual features locally as patches, inspired by tokens for textual data, which presents challenges in preserving global visual perception.
To address this gap, we introduce \textsc{GlobalVQA}, a challenging benchmark that characterizes the capabilities of VLMs in preserving both global and local visual perceptions.
It deliberately constructs global visual features from perceptual objects (e.g., words or symbols with globally arranged shapes). We further design ten Visual Question-Answering (VQA) tasks to evaluate the perception accuracy of both visual and textual features across twelve state-of-the-art VLMs. Systematic evaluation demonstrates that current models struggle with recognizing global visual objects, with the best model achieving only \revised{70.7\%} accuracy under assisted conditions (e.g., zooming out), while human annotators achieve 98\% accuracy. \textsc{GlobalVQA} highlights the limitations of VLMs in global perception and suggests potential future improvement directions.
\end{abstract}

\section{Introduction}
\label{sec:intro}

Vision Language Models (VLMs) show remarkable capabilities in visual and textual understanding. Visual and text encoders are often pre-trained separately within a Vision Transformer (ViT) or its variants, with alignment strategies (e.g., CLIP~\cite{pmlr-v139-radford21a} and SigLIP~\cite{tschannen2025siglip}) employed to ensure fine-grained understanding across both modalities. 
However, due to ViT's local encoding of visual features (i.e., patches as tokens for images), the ability of VLMs to preserve global visual perception varies across diverse image tasks, as shown in prior work~\cite{li2025hcbench,fu2025ocrbenchv2,li2025camharmti,gavrikov2025vlmshape,zhang2025illusionbenchplus,guan2024hallusionbench,shahgir2024illusionvqa,zhang2023gvil,goh2021multimodal,geirhos2019texture}.  
To investigate this variability systematically, we introduce \textsc{GlobalVQA}, a challenging benchmark that assesses VLMs' perception accuracy in recognizing objects described by global and local visual and textual features. 

\begin{figure*}[t]
  \centering
  \includegraphics[width=0.9\linewidth]{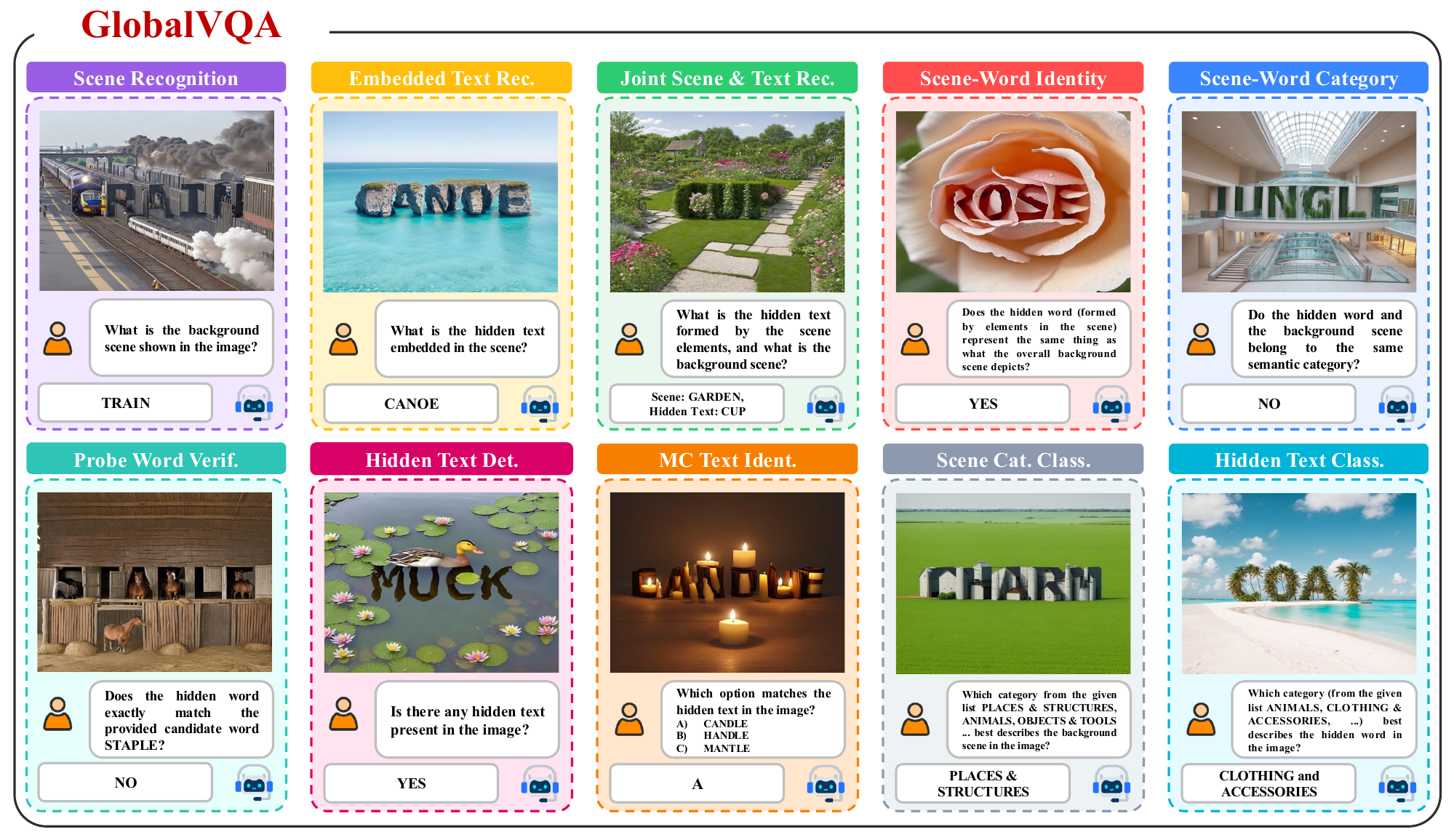}
      \caption{%
    Overview of the ten tasks in \textsc{GlobalVQA}.
  }
  \label{fig:task-overview}
\end{figure*}

\textsc{GlobalVQA} synthetically constructs ``perceptual objects'', whose presentation is based on the globally arranged shapes, thus lacking apparent local visual features. Figure~\ref{fig:task-overview} shows several example objects as words. Instead, recognizing such objects requires a global understanding of visual features. 
\textsc{GlobalVQA} contains three types of perceptual objects: words, numbers, and symbols, which can be extended flexibly for various tasks. 
To comprehensively investigate how VLMs align the perception of both visual and textual features, \textsc{GlobalVQA} has created ten Visual Question-Answering (VQA) tasks representing different levels of difficulty. Figure~\ref{fig:task-overview} also gives an overview of the tasks.

We envision that such a benchmark can be used to evaluate VLMs' performance in recognizing diverse perceptual objects across tasks. 
As a proof-of-concept of this vision, we demonstrate an evaluation with \revised{twelve} state-of-the-art VLMs that use different alignment strategies between visual and textual features. 
Our results show interesting empirical behaviors in preserving global visual features across VLMs. 
Such observations can be used to efficiently identify the advantages and disadvantages of existing VLMs and inspire the development of new VLMs.
The \textsc{GlobalVQA} benchmark includes 37{,}788 images and 283{,}314 QA pairs across ten tasks with 203 unique perceptual objects fused into naturalistic scenes with a variety of perceptual presences.
The generation framework is also open-sourced for broader and more flexible usage of the benchmark.
Moreover, we also conducted human studies on the constructed perceptual objects to show, in parallel, that visual perception is not difficult for humans but remains challenging for VLMs due to the modeling of visual features in the current architecture.

Our main contributions are as follows: (1.) We propose a benchmark \textsc{GlobalVQA} that can be used to assess VLMs' performance in recognizing perceptual objects and systematically evaluate their robustness over such challenging inputs. 
(2.) \textsc{GlobalVQA} instantiates three types of perceptual objects and constructs ten VQA tasks to evaluate VLMs' perception of visual and textual features. 
(3.) We conduct a comprehensive evaluation and analysis of twelve state-of-the-art VLMs representing eight variants of visual encoders using ViT architectures, which offers novel insights into their perception accuracy and highlights potential areas for future improvement.

\providecommand{\rot}[1]{\rotatebox{0}{\makecell{#1}}}
\providecommand{\yes}{\textcolor{green!60!black}{\ding{51}}}
\providecommand{\no}{\textcolor{red}{\ding{55}}}
\providecommand{\half}{\textcolor{orange!80!black}{\LEFTcircle}}
\definecolor{oursbg}{RGB}{220,230,245}
\newcolumntype{C}[1]{>{\centering\arraybackslash}p{#1}}

\section{Related Work}
\label{sec:related}


\begin{table*}[t]
\centering
\caption{%
  \textsc{GlobalVQA} vs.\ representative scene-text, visual-illusion,
  and hidden-content benchmarks (\yes: present, \no: absent, \half: partial).
  Task coverage: \emph{Perceptual} (scene/text recognition),
  \emph{Relational Reasoning} (text--scene inference),
  \emph{Discriminative} (binary/constrained-choice), and
  \emph{Semantic Classification} (closed-set prediction).%
}
\label{tab:comparison}
\scriptsize
\setlength{\tabcolsep}{3pt}
\renewcommand{\arraystretch}{1.0}
\adjustbox{max width=\textwidth}{%
\begin{tabular}{
  l
  | C{1.15cm} C{1.25cm} C{1.35cm}
  | C{1.15cm} C{1.10cm} C{0.78cm}
  | C{1.30cm} C{1.55cm} C{1.30cm} C{1.55cm}
}
\toprule

\multirow{2}{*}{\textbf{Benchmark}}
  & \multicolumn{3}{c|}{\textbf{Benchmark Design}}
  & \multicolumn{3}{c|}{\textbf{Scale}}
  & \multicolumn{4}{c}{\textbf{Task Coverage}} \\

\cmidrule(lr){2-4}
\cmidrule(lr){5-7}
\cmidrule(l){8-11}

  & \rot{Difficulty\\control}
  & \rot{Synthetic\\generation}
  & \rot{Hidden/\\embedded\\text}
  & \rot{\#~Images}
  & \rot{\#~Eval.\\items}
  & \rot{\#~Tasks}
  & \rot{Perceptual}
  & \rot{Relational\\Reasoning}
  & \rot{Discrimi-\\native}
  & \rot{Semantic\\Classif.} \\

\midrule

\multicolumn{11}{l}{%
  \itshape\footnotesize\color{gray!60!black}OCR \& Scene-Text Understanding%
} \\[1pt]

TextVQA~\cite{singh2019textvqa}
  & \no   & \no   & \no
  & 28{,}408   & 45{,}336   & 1
  & \yes  & \no   & \no   & \no \\

ST-VQA~\cite{biten2019stvqa}
  & \no   & \no   & \no
  & 23{,}038   & 31{,}791   & 3
  & \yes  & \no   & \no   & \no \\

OCR-Bench v2~\cite{fu2025ocrbenchv2}
  & \no   & \no   & \no
  & 9{,}500    & 10{,}000   & 23
  & \yes  & \no   & \no   & \no \\

\midrule

\multicolumn{11}{l}{%
  \itshape\footnotesize\color{gray!60!black}Visual Illusion \& Hidden-Content%
} \\[1pt]

IllusionBench~\cite{hemmat2024illusionbench}
  & \yes  & \yes  & \no
  & 32{,}505   & 32{,}505   & 3
  & \yes  & \no   & \no   & \yes  \\


HC-Bench~\cite{li2025hcbench}
  & \no   & \yes  & \yes
  & 112        & 112        & 1
  & \yes  & \no   & \half & \no   \\

CamHarmTI~\cite{li2025camharmti}
  & \half & \yes  & \yes
  & +4{,}500  & +4{,}500  & 2
  & \yes  & \half & \yes  & \no   \\

\midrule


\rowcolor{oursbg}
\textbf{GlobalVQA (ours)}
  & \yes  & \yes  & \yes
  & \textbf{37{,}788}   & \textbf{283{,}314}  & \textbf{10}
  & \yes  & \yes  & \yes  & \yes  \\

\bottomrule
\end{tabular}
}
\end{table*}


Table~\ref{tab:comparison} positions \textsc{GlobalVQA} compared to existing visual illusion benchmarks.
TextVQA~\cite{singh2019textvqa}, ST-VQA~\cite{biten2019stvqa}, and OCR-Bench~v2~\cite{fu2025ocrbenchv2} have driven strong recognition progress on salient signs, labels, and packaging, and layout-aware documents.
VLMs extend this to charts, tables, and multi-column documents via region-level text detection.
All these systems rely on spatially localized, high-contrast glyphs on which a detection head can anchor. This makes them structurally mismatched to textual visual perception, where no localized signal exists, and the entire image must be read as a global pattern.
\textsc{GlobalVQA} investigates this with visual perceptual integration, rather than character recognition.

Another line of work focuses on probing visual illusions: GVIL~\cite{zhang2023gvil} evaluates geometric and color illusions via four protocols; HallusionBench~\cite{guan2024hallusionbench} disentangles illusion failures from language hallucination with binary yes/no questions. 
IllusionVQA~\cite{shahgir2024illusionvqa} covers twelve illusion categories with multiple-choice comprehension.
These works' focuses are different from ours, i.e., generating the hidden perceptual objects with semantic meanings.
The most similar work is IllusionBench~\cite{hemmat2024illusionbench}, which probes whether VLMs detect globally arranged \emph{shapes} in synthesized scenes, revealing large human--machine gaps (10--30\% vs.\ ${\sim}$96\% human accuracy). We compare with IllusionBench regarding object recognition in our experiments. 
IllusionBench+~\cite{zhang2025illusionbenchplus} focuses on a new setting where background images are not disrupted by the objects, which is different from our setting (i.e., perceptual objects are explicit).
However, none of these benchmarks embeds \emph{linguistic} objects, such as words, numerals, or symbols, as the hidden perceptual objects, and couples perceptual recognition with semantic reasoning about the background. 

Research on texture and shape perception ~\cite{geirhos2019texture,gavrikov2025vlmshape} shows that ImageNet-trained CNNs rely on texture over shape (the inverse of humans) and large VLMs are more shape-biased. \textsc{GlobalVQA} extends this exploration to textual perceptual objects that are blended into backgrounds.
Typographic attack studies~\cite{goh2021multimodal} further show that text inside an image affects VLMs' predictions disproportionately. \textsc{GlobalVQA} investigates this trend systematically with ten VQA tasks.
The two closest benchmarks, HC-Bench~\cite{li2025hcbench} and CamHarmTI~\cite{li2025camharmti}, embed diffusion-generated text into synthesized scenes and confirm near-zero VLM recognition (0--5.36\%). Both are limited to a single type of objects, and operate at a limited scale (112 and over 4,500 images, respectively). \textsc{GlobalVQA} extends this line of benchmarks with explicit difficulty control and semantically distinguished VQA tasks.


\definecolor{facP}{RGB}{198, 220, 252}
\definecolor{facRR}{RGB}{228, 210, 248}
\definecolor{facD}{RGB}{196, 236, 214}
\definecolor{facSC}{RGB}{255, 218, 198}

\section{Benchmark Construction}
\label{sec:formalism}

\textsc{GlobalVQA} is a synthetic evaluation suite of 137 distinct scenes, each fused with three types of perceptual objects across twelve levels of difficulty via a controlled generative pipeline. 

\begin{figure}[t]
  \centering
  \includegraphics[width=\linewidth]{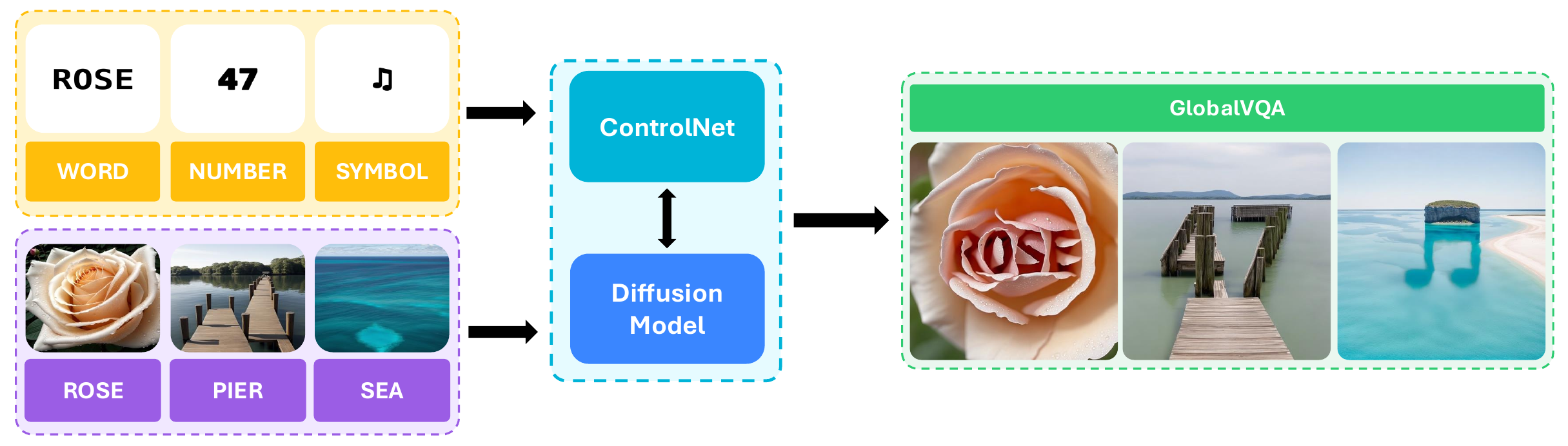}
  \caption{%
    \textsc{GlobalVQA} generation pipeline. A glyph conditioning map $C_\tau(z)$ is fed into ControlNet, guiding Stable Diffusion to embed the perceptual object as a global visual pattern within the target scene. 
  }
  \label{fig:methodology}
  \vspace{-0.5cm}
\end{figure}

\noindent \textbf{Generative pipeline.}
Let $\mathcal{S}$ be the finite set of scene identifiers, each paired with a text-to-image prompt $\pi(s)$ and a coarse scene label $\gamma_{\mathrm{sc}}(s)$.
Hidden object is drawn from one of three modalities $\tau \in \{\textsc{Words}, \textsc{Numbers}, \textsc{Symbols}\}$, each with a finite vocabulary $\mathcal{Z}_\tau$.
For each pair $(s, z)$ with $z \in \mathcal{Z}_\tau$, a deterministic rasterizer produces a monochrome conditioning map $C_\tau(z)$ whose foreground traces the glyphs of~$z$.
The images are generated using ControlNet~\cite{zhang2023controlnet}, which conditions Stable Diffusion~\cite{rombach2022ldm} on spatial guidance signals to control the generative process (Figure~\ref{fig:methodology}). The final image is sampled as $I = \mathcal{G}(\xi;\,\pi(s),\,C_\tau(z),\,u_\sigma)$, where $\mathcal{G}$ denotes the diffusion pipeline with ControlNet conditioning, $u_\sigma$ bundles sampler settings (guidance scale, negative prompts, seed), and $\xi$ collects sampling randomness.
Each tuple $(s, z, \tau, \kappa)$ thus determines a stochastic image generation procedure; the benchmark documents the realized draw~$I$ together with its supervision.

\smallskip
\noindent \textbf{Levels of difficulty.}
Each image is tagged with a binary difficulty level $\kappa \in \{\textsc{easy}, \textsc{hard}\}$, controlled by the ControlNet coupling weight $w_\kappa$: $w_{\textsc{easy}} = 1.40$ produces stronger conditioning (i.e., text more legible), while $w_{\textsc{hard}} = 1.20$ produces weaker conditioning (i.e., text better camouflaged). 
The full generation pipeline covers twelve coupling weights listed in detail in Section~\ref{app:hyperparams}, while our evaluation focuses on the above two cases. 
The complete difficulty levels are open-sourced alongside the benchmark for future fine-grained analyses.

\smallskip
\noindent \textbf{{Vocabulary and lexical contrasts.}}
For \textsc{Words}, the catalogue assigns a unique token to each of the 137 scenes, so no two scenes share the same hidden word. Crucially, a subset of assignments pair a word with a semantically aligned scene (e.g., \textsc{beach} embedded in a beach scene, \textsc{jungle} in a jungle scene); these identity-match cases are deliberately included to create a rich evaluation dimension and are fully documented in the vocabulary table (Section~\ref{app:dataset-vocabulary}). The \emph{Scene-Word Identity Match} task explicitly targets this distinction. Each row also lists two orthographic neighbors (spelling-adjacent confusions), two semantic associates (meaning-related distractors), and two hard negatives (semantically distant distractors); these pools supply multiple-choice foils and controlled lexical queries. \textsc{Numbers} and \textsc{Symbols} use 33 distinct primary tokens each with analogous within-modality confounders.

\smallskip
\noindent \textbf{{Statistics of benchmark.}}
The evaluation split (the two difficulty levels $w_\kappa\in\{1.2,1.4\}$) comprises 5{,}430 images and 25{,}288 Q\&A items across the ten tasks in Table~\ref{tab:tasks-formal} (Section~\ref{app:benchmark-tasks}); stream totals across all twelve strengths appear in Table~\ref{tab:dataset-scale}. Tasks vary in evaluation set size: the three open-ended perceptual tasks have 5{,}430 Q\&As each, while \emph{Hidden Text Detection} has only 200 (class-balanced, 50\% chance baseline) and \emph{Scene-Word Identity Match} has 824. Results on the detection task carry wider confidence intervals (${\approx}\pm7$ pp at $N=200$) and should be treated as indicative rather than definitive for fine-grained model rankings.

\begin{table}[h]
\centering
\caption[Hidden-text stream scale]{Three streams: total images across all
strengths, unique hidden tokens, and modality Q\&As.}
\label{tab:dataset-scale}
\begingroup
\scriptsize
\setlength{\tabcolsep}{3pt}
\renewcommand{\arraystretch}{1.1}

\begin{tabularx}{\linewidth}{@{}*{4}{>{\centering\arraybackslash}X}@{}}
\toprule
\textbf{Modality}
  & \textbf{Total images}
  & \textbf{Unique tokens}
  & \textbf{Q\&As}\\
\midrule
\textsc{Words}
  & 25{,}500
  & 137
  & 234{,}162\\
\textsc{Numbers}
  & 6{,}215
  & 33
  & 24{,}860\\
\textsc{Symbols}
  & 6{,}073
  & 33
  & 24{,}292\\
\bottomrule
\end{tabularx}
\endgroup
\vspace{-0.5cm}
\end{table}

\smallskip
\noindent \textbf{{Data quality and human validation.}}
Since ground-truth labels are known by construction, human annotation serves as a \emph{perceptibility validation} rather than label inference.
We recruited \textbf{20 annotators} on 100 stratified samples, yielding 2{,}000 annotations (full protocol in Section~\ref{app:human-annotation}).
Annotators achieved \textbf{98.45\%} accuracy (\textsc{Words}: 98.79\%, \textsc{Numbers}: 97.75\%, \textsc{Symbols}: 97.50\%), with Fleiss'~$\kappa = 0.961$~\cite{fleiss1971kappa} and a mean perceived difficulty of \textbf{3.04/10}, see details in Section~\ref{sec:human}.

\section{Experimental Evaluation}
\label{sec:experiments}

\subsection{VQA Tasks and Evaluation Settings}
\label{sec:empirical-overview}

\noindent \textbf{VQA tasks.} 
To comprehensively evaluate VLMs' behaviors for visual perception, we design ten tasks that require various levels of understanding of visual and textual features: Scene Recognition, Embedded Text Recognition, Joint Scene and Text Recognition, Scene-Word Identity Match, Scene-Word Category Match, Probe Word Verification, Hidden Text Detection, Multiple-Choice Text Identification, Scene Category Classification, and Hidden Text Classification (see details in Table~\ref{tab:tasks-formal} in Section~\ref{app:benchmark-tasks}).
\revised{The ten tasks are organized into four families, indicated by the row colors in Table~\ref{tab:zero-shot-zoom} (and Table~\ref{tab:tasks-formal}). \emph{Perceptual} tasks (Scene Recognition, Embedded Text Recognition, Joint Scene and Text Recognition) are open-ended and require the model to directly recover the scene, the hidden objects, or both, and thus depend most heavily on global visual perception. 
\emph{Relational reasoning} tasks (Scene-Word Identity Match, Scene-Word Category Match) ask whether the hidden object relates to the depicted scene semantically, so the model must perceive both and compare them. \emph{Discriminative} tasks (Probe Word Verification, Hidden Text Detection, Multiple-Choice Text Identification) are closed-ended and only require deciding whether a hidden object is present, or which candidate it matches. \emph{Semantic classification} tasks (Scene Category Classification, Hidden Text Classification) require assigning a coarse category to the scene or to the hidden object.}
Each task is evaluated by recognition accuracy: the fraction of Q\&A instances where the model response is graded correct by a task-specific rule. For \textbf{open-ended tasks}, the response must match the ground-truth string after normalizing perceptual objects: for \textsc{Words} objects, the response is lower-cased with leading/trailing whitespace and punctuation stripped; for \textsc{Numbers} objects, it must match the canonical digit string exactly (verbal forms such as \emph{forty-seven} are not credited, making accuracy estimates conservative); for \textsc{Symbols} objects, the response must contain the expected Unicode string after lower-casing. For \textbf{close-ended tasks}, the response must contain the exact required answer (i.e., yes/no, multiple-choice letter, or closed-set label).

\smallskip
\noindent \textbf{Experimental evaluation focuses.} Our evaluation focuses on assessing VLMs' recognition performance on \textsc{GlobalVQA} with the following focuses.
\begin{itemize}

    \smallskip
    \item \textit{Verifying global visual perception by zooming out padding} (Section~\ref{sec:zoom-out}). We first aim to verify whether perceptual objects require global visual perception from VLMs. We achieve this by adding various degrees of zoom-out padding that transforms the global perception into a local one across perceptual objects. The varying recognition performance of VLMs justifies the need for global visual perception.
  
    \smallskip
   \item \textit{Recognition performance under zero-shot setting} (Section~\ref{sec:zero-shot}). We systematically assess VLMs' performance across the three types of perceptual objects and ten VQA tasks under the zero-shot setting.
 
    \smallskip
    \item \textit{Extension to few-shot setting} (Section~\ref{sec:few-shot}). We further investigate in-context demonstrations for two VQA tasks: \emph{Scene Recognition} and \emph{Embedded Text Recognition} under four In-Context-Learning (ICL) cases.

   \smallskip
    \item \textit{Human studies for perceptual difficulties} (Section~\ref{sec:human}). In addition, we also investigate how human annotators recognize the perceptual objects, aiming to verify whether the challenges in recognizing the three types of perceptual objects remain consistent across humans and VLMs.
        
\end{itemize}

\smallskip
\revised{We further provide two sensitivity studies in Section~\ref{app:prompt-variability} that verify robustness to prompts across question templates and instruction styles, and Section~\ref{app:options-order} that tests sensitivity to answer-choice order in the \emph{Multiple-Choice Text Identification} task. Additionally, Section~\ref{app:external-baselines} compares all the VLMs against a proprietary model (GPT-5-nano) and four dedicated OCR/document-VLM systems for a comprehensive comparison. Section~\ref{app:real-world-construct-validity} further evaluates construct validity on 100 real-world hidden-text images. Sections~\ref{app:font-ablation}, \ref{app:generation-method-ablation}, and~\ref{app:scene-source-ablation} test robustness to the rendering font, the image generation method, and the scene source, respectively.}


\subsection{Global Visual Perception by Zooming Out Padding}
\label{sec:zoom-out}

\begin{table*}[t]
\centering
\caption{\revised{Zero-shot accuracy (\%) of VLMs without (w/o) versus with (w/) zoom-out padding ($\delta = 40$) on the tasks involving perceptual object recognition: Embedded Text Recognition, Joint Scene and Text Recognition, Hidden Text Detection, Multiple-Choice Text Identification, and Hidden Text Classification. Bold indicates the better result per model per task. Evaluated on the full evaluation split.
}
\setlength{\fboxsep}{2pt}%
  \footnotesize
  \textbf{Row colors} (task families):
  \colorbox{facP}{\scriptsize\,Perceptual\,}
  \colorbox{facD}{\scriptsize\,Discriminative\,}
  \colorbox{facSC}{\scriptsize\,Semantic classification\,}.%
}
\label{tab:zoom-object-recognition}
{\color{revisedred}
\resizebox{\textwidth}{!}{%
\setlength{\tabcolsep}{4pt}
\renewcommand{\arraystretch}{1.15}
\begin{tabular}{l c *{12}{c}}
\toprule
 & &
  \multicolumn{3}{c}{\textbf{No explicit alignment}} &
  \multicolumn{3}{c}{\textbf{SigLIP-aligned}} &
  \multicolumn{6}{c}{\textbf{CLIP-aligned}} \\
\cmidrule(lr){3-5} \cmidrule(lr){6-8} \cmidrule(lr){9-14}
\textbf{Task} & \makecell{\textbf{Zoom}\\\textbf{Out}} &
  \makecell{\textbf{Pixtral}\\\textbf{12B}} &
  \makecell{\textbf{Qwen2.5-VL}\\\textbf{72B}} &
  \makecell{\textbf{Qwen2.5-VL}\\\textbf{7B}} &
  \makecell{\textbf{Gemma3}\\\textbf{27B}} &
  \makecell{\textbf{Kimi-VL}\\\textbf{A3B}} &
  \makecell{\textbf{Phi-4}\\\textbf{MM}} &
  \makecell{\textbf{Llama3.2}\\\textbf{11B}} &
  \makecell{\textbf{LLaVA1.5}\\\textbf{13B}} &
  \makecell{\textbf{LLaVA1.5}\\\textbf{7B}} &
  \makecell{\textbf{LLaVA1.6}\\\textbf{7B}} &
  \makecell{\textbf{InternVL3}\\\textbf{38B}} &
  \makecell{\textbf{InternVL3}\\\textbf{8B}} \\
\midrule
\rowcolor{facP}
Emb. & w/o
  & 6.0 & 6.3 & 5.2 & 15.9 & 6.3 & 8.3 & 8.6 & 15.9 & 15.2 & 14.4 & \revised{8.7} & \revised{6.5} \\
\rowcolor{facP}
Text & w/
  & \textbf{26.5} & \textbf{65.6} & \textbf{66.1} & \textbf{72.3} & \textbf{63.3} & \textbf{55.6} & \textbf{69.1} & \textbf{70.2} & \textbf{67.0} & \textbf{68.9} & \revised{\textbf{83.2}} & \revised{\textbf{77.6}} \\
\rowcolor{facP}
Jt.\ Scene & w/o
  & \textbf{1.9} & 2.9 & 1.1 & 7.3 & 3.1 & 3.4 & 1.7 & 5.6 & 4.8 & 4.0 & \revised{4.3} & \revised{2.6} \\
\rowcolor{facP}
+Text & w/
  & 0.7 & \textbf{9.5} & \textbf{6.4} & \textbf{20.6} & \textbf{5.3} & \textbf{10.8} & \textbf{9.5} & \textbf{14.7} & \textbf{13.7} & \textbf{11.6} & \revised{\textbf{28.3}} & \revised{\textbf{18.9}} \\
\midrule
\rowcolor{facD}
HT & w/o
  & \textbf{57.5} & 58.0 & 54.5 & 62.5 & 50.5 & 50.0 & \textbf{20.0} & 52.5 & 53.5 & 47.0 & \revised{62.0} & \revised{56.0} \\
\rowcolor{facD}
Det. & w/
  & 54.5 & \textbf{78.0} & \textbf{80.0} & \textbf{80.0} & \textbf{61.0} & \textbf{64.5} & 16.0 & \textbf{76.0} & \textbf{83.5} & \textbf{79.0} & \revised{\textbf{90.0}} & \revised{\textbf{92.5}} \\
\rowcolor{facD}
MC & w/o
  & 45.2 & 43.2 & 40.6 & 51.2 & 46.4 & 44.2 & 51.9 & 44.8 & 47.2 & 43.5 & \revised{46.2} & \revised{41.8} \\
\rowcolor{facD}
Ident. & w/
  & \textbf{60.1} & \textbf{82.2} & \textbf{80.2} & \textbf{87.1} & \textbf{82.9} & \textbf{83.4} & \textbf{85.6} & \textbf{82.3} & \textbf{77.3} & \textbf{75.0} & \revised{\textbf{94.3}} & \revised{\textbf{87.7}} \\
\midrule
\rowcolor{facSC}
HT & w/o
  & \textbf{26.1} & 25.6 & 25.3 & 26.3 & 21.8 & 18.8 & 7.8 & 26.0 & 27.0 & 25.7 & \revised{25.4} & \revised{25.7} \\
\rowcolor{facSC}
Class. & w/
  & 25.8 & \textbf{58.4} & \textbf{54.1} & \textbf{63.2} & \textbf{31.4} & \textbf{24.2} & \textbf{17.0} & \textbf{34.0} & \textbf{29.7} & \textbf{28.3} & \revised{\textbf{71.4}} & \revised{\textbf{57.0}} \\
\bottomrule
\end{tabular}
}
}
\end{table*}

\begin{table*}[t]
\centering
\caption{Recognition accuracy (\%) of twelve models on four tasks (Scene Recognition, Embedded Object Recognition, Scene Classification, and Embedded Object Classification) for GlobalVQA and IllusionBench over $N=600$ for each benchmark.}
\label{tab:original-all-tasks}
\begingroup
\scriptsize
\setlength{\tabcolsep}{4pt}
\renewcommand{\arraystretch}{1.1}

\begin{tabular}{@{}l cc @{\hspace{10pt}} cc @{\hspace{10pt}} cc @{\hspace{10pt}} cc@{}}
\toprule
& \multicolumn{2}{c}{\textbf{Scene Recognition}}
& \multicolumn{2}{c}{\textbf{Embedded Text/Object Recognition}}
& \multicolumn{2}{c}{\textbf{Scene Classification}}
& \multicolumn{2}{c}{\textbf{Embedded Text/Object Classification}} \\
\cmidrule(lr){2-3} \cmidrule(lr){4-5} \cmidrule(lr){6-7} \cmidrule(l){8-9}
\textbf{Model}
& \textbf{GlobalVQA} & \textbf{IllusionBench}
& \textbf{GlobalVQA} & \textbf{IllusionBench}
& \textbf{GlobalVQA} & \textbf{IllusionBench}
& \textbf{GlobalVQA} & \textbf{IllusionBench} \\
\midrule
Llama-3.2-11B  & 40.5 & 45.3 & 4.7 & 12.2 & 57.8 & 90.7 & 27.2 & 31.8 \\
Gemma-3-27B    & 35.7 & 39.2 & 9.2 & 9.3  & 53.8 & 98.2 & 29.7 & 34.0 \\
Pixtral-12B    & 31.7 & 36.2 & 3.8 & 7.0  & 51.2 & 97.2 & 30.2 & 30.3 \\
Qwen2.5-VL-7B  & 31.5 & 32.0 & 2.7 & 6.8  & 57.3 & 88.7 & 20.3 & 27.0 \\
Qwen2.5-VL-72B & 20.5 & 66.2 & 3.2 & 1.5  & 49.3 & 99.2 & 27.5 & 30.0 \\
Phi-4-MM       & 19.3 & 29.3 & 4.0 & 4.2  & 23.0 & 82.5 & 22.7 & 27.0 \\
Kimi-VL-A3B    & 53.2 & 56.0 & 4.3 & 13.0 & 47.7 & 99.2 & 26.2 & 36.0 \\
InternVL3-38B  & 42.3 & 42.2 & 5.3 & 8.7  & 70.0 & 99.7 & 29.5 & 38.0 \\
InternVL3-8B   & 39.0 & 30.2 & 5.2 & 6.8  & 58.7 & 99.5 & 27.2 & 28.3 \\
LLaVA-1.5-7B   & 23.5 & 51.0 & 8.7 & 10.2 & 31.2 & 82.8 & 26.5 & 37.2 \\
LLaVA-1.5-13B  & 30.7 & 58.7 & 8.8 & 14.0 & 40.5 & 91.3 & 26.3 & 38.3 \\
LLaVA-1.6-7B   & 27.5 & 63.5 & 8.0 & 7.3  & 35.8 & 92.0 & 26.8 & 19.8 \\
\bottomrule
\end{tabular}
\endgroup
\end{table*}


We first establish that the images created by our pipeline require a global visual perception. We achieve this by using zoom-out padding to transform the global features to local ones. Thus, the distinguishing performance of VLMs without and with zoom-out padding suggests global perception. 
Table~\ref{tab:zoom-object-recognition} reports zero-shot recognition accuracy without and with zoom-out padding ($\delta = 40$) across tasks that focus on perceptual object recognition.
Clearly, the recognition accuracy with zoom-out cases (i.e., only local perception) is noticeably higher than without zoom-out (i.e., global perception) across VLMs in the majority of cases. 
For instance, in Embedded Text recognition (i.e., 1st row), most VLMs enhance the recognition accuracies to above 60\% with zoom-out cases, while these accuracies are below 20\% when requiring a global perception without zoom-out.
Such enhancement is consistently observed across three visual encoder alignment strategies, confirming that this is a visual perception problem rather than alignment issues. Section~\ref{app:camouflage-vs-formatting} further shows that accuracy on Embedded Text Recognition recovers for most VLMs when the camouflage is removed (Blackletter Calligraphy and White Border renderings). Table~\ref{tab:zero-shot-zoom} in Section~\ref{app:zero-shot-per-task} further reports the with- and without zoom-out padding across all ten tasks, where similar trends are observed. We also report the results across ten prompt variants in Section~\ref{app:prompt-variability} to rule out the impact of instructions.

\begin{figure*}[t]
  \centering
  \includegraphics[width=0.8\linewidth]{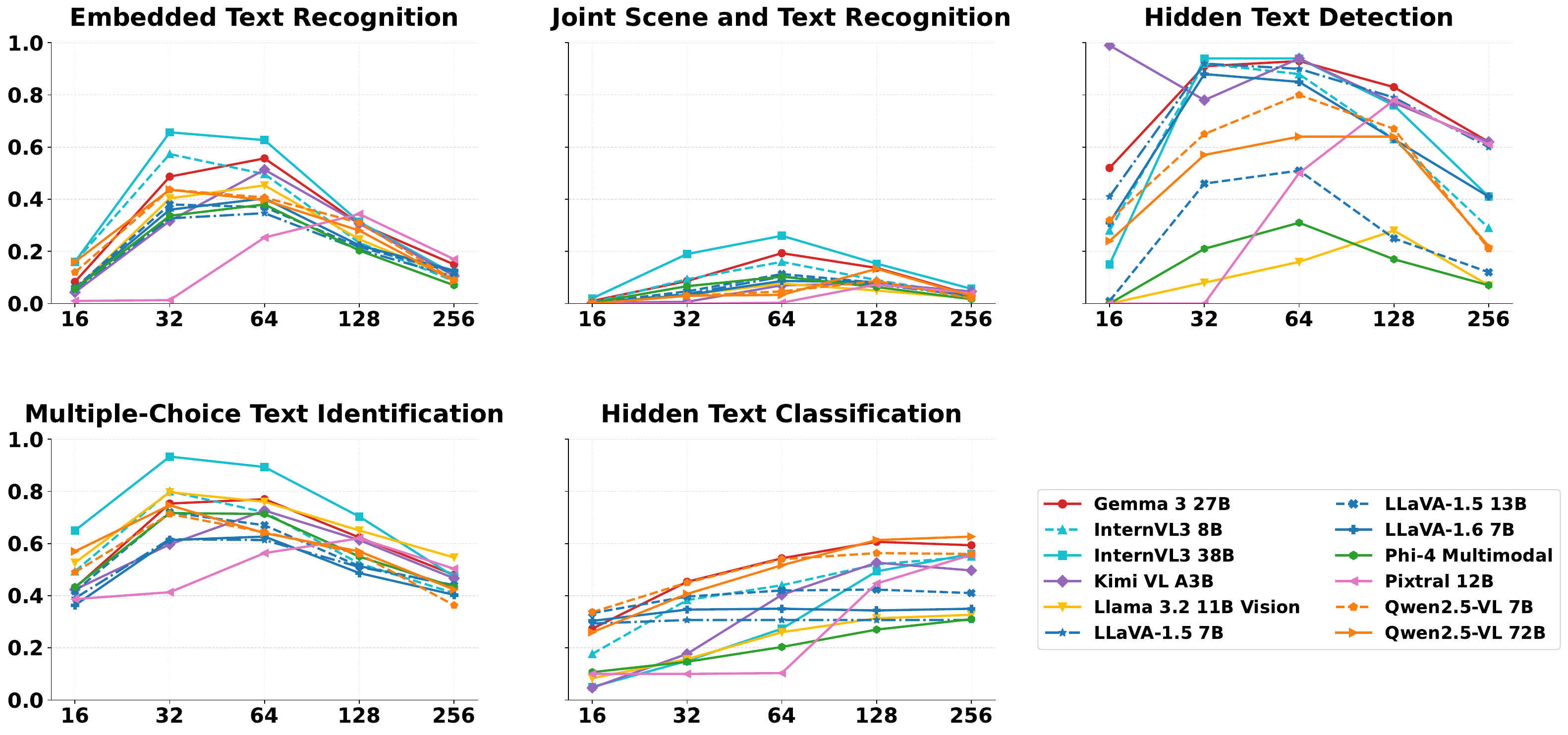}
  \caption{%
    Recognition accuracy (Y-axis) of twelve VLMs across the five tasks involving perceptual object recognition (subplots) over various $\delta \in
    \{16, 32, 64, 128, 256\}$ (X-axis), which is the parameter to control zoom-out padding.
  }
  \label{fig:zoom-out-variants}
\end{figure*}

The parameter $\delta$ controls the zoom-out padding by centering the original image on a neutral-padded canvas of $\delta$ pixels per side, to increase the spatial context visible to the VLM's patch encoder. 
While Table~\ref{tab:zoom-object-recognition} reports the results of $\delta=40$, we also investigate the impact of different $\delta$ values.
Figure~\ref{fig:zoom-out-variants} shows the recognition accuracy (Y-axis) of twelve VLMs (colored lines) under various $\delta \in \{16, 32, 64, 128, 256\}$ on the X-axis across five VQA tasks, over $N=300$ inputs for each task, i.e., $N=100$ for each type of perceptual object.
We can see that with appropriate values of $\delta$ (e.g., 32 and 64), the inputs have been transformed into a local perception task, as essential pixels are located inside a few central patches. While $\delta=16$ indicates a minimal transformation, VLMs show similar low accuracy as in the without zoom-out padding case (w/o rows in Table~\ref{tab:zoom-object-recognition}).
When with large values of $\delta$ (e.g., more than 128), the inputs have been disrupted so that the recognition accuracy decreases again. 
Such trends have been consistently observed across four out of five tasks (all except Hidden Text Classification, which increases or plateaus at larger $\delta$). This proves that the GlobalVQA pipeline creates a challenging dataset for VLMs requiring a global visual perception. 
Zoom-out padding is one method to transform a global visual perception task into a local one. 
We further investigated and reported the results from an alternative method, cropping, to disrupt global perception by splitting original inputs into small patches.  Table~\ref{tab:all-tasks} in Section~\ref{app:crop-illusionbench} shows the comparison results between GlobalVQA and the most similar existing benchmark, IllusionBench. 
We note here that cropping is less effective compared to zoom-out padding in transforming global visual perception into local ones.

We further compare the global visual perception tasks from our pipeline to the most similar existing benchmark, IllusionBench.
Table~\ref{tab:original-all-tasks} shows the recognition accuracy of all the VLMs over $N=600$ samples generated from our pipeline and IllusionBench, separately. GlobalVQA from our pipeline contains $100$ easy and $100$ difficult objects generated from all three types of perceptual objects to cover various inputs comprehensively. 
IllusionBench's set contains $100$ easy and $100$ difficult objects generated from three types: icons, ImageNet-style object shapes, and logos, using their code.
We focus on four tasks that require recognition of objects and scenes from the background: Scene Recognition, Embedded Text/Object Recognition, Scene Classification, and Embedded Text/Object Classification to compare the performance of VLMs between GlobalVQA and IllusionBench.
We can see that GlobalVQA presents a more challenging benchmark compared to IllusionBench; i.e., the recognition accuracy is lower for GlobalVQA than for IllusionBench for most VLMs on all four tasks, with the largest gap on Scene Classification. The two benchmarks are closest on Embedded Text/Object Recognition, where all accuracies are low and a few VLMs (e.g., Qwen2.5-VL-72B and LLaVA-1.6-7B) score slightly higher on GlobalVQA.

\subsection{Evaluation of VLMs under Zero-shot Setting}
\label{sec:zero-shot}

\begin{figure*}[t]
  \centering
  \includegraphics[width=0.87\linewidth]{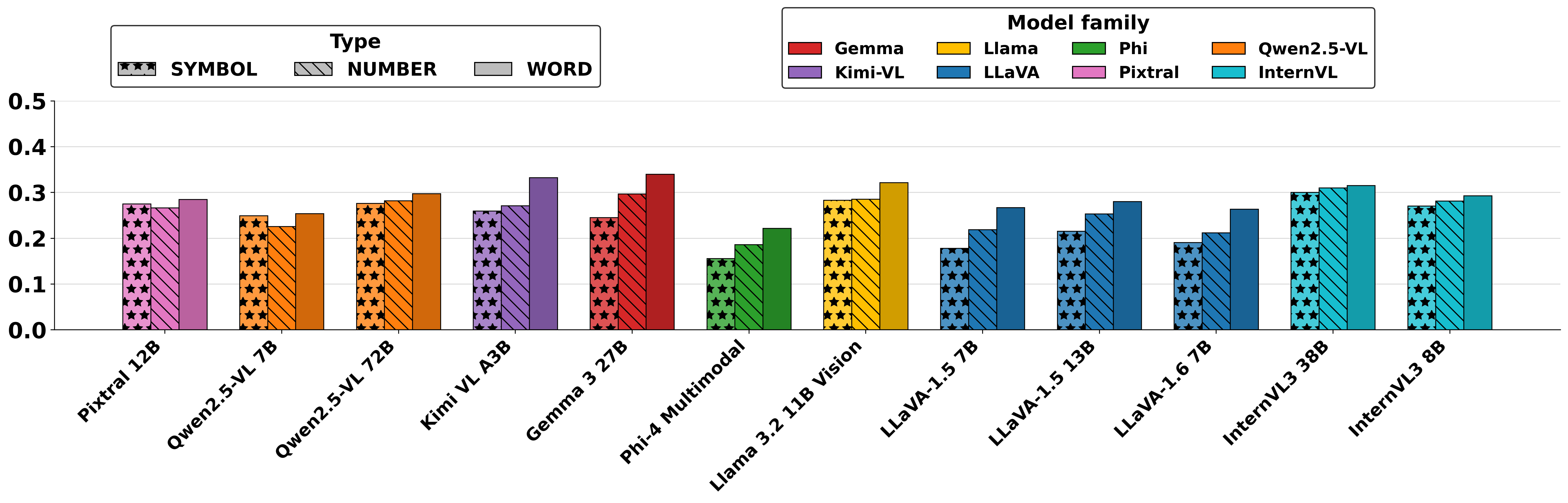}
  \caption{%
    Zero-shot recognition accuracy by families of VLMs and types of perceptual objects, averaged across all tasks and difficulty levels.
    A consistent recognition performance order, i.e., \textsc{Word} $>$ \textsc{Number} $\geq$ \textsc{Symbol} objects, holds across most VLM families.
  }
  \label{fig:category-type}
\end{figure*}

While the above results establish the requirement of global visual perception in the created inputs from GlobalVQA, we now focus on investigating how the VLMs perform across three types of perceptual objects under a zero-shot setting. 


Figure~\ref{fig:category-type} shows the recognition accuracy of twelve VLMs averaged over all ten VQA tasks over inputs generated under all the difficulty levels. The types of perceptual objects are marked by the filling of bars, while the families of VLMs are coded in colors. 
We can see that a performance pattern holds: 
\textsc{Word} objects' recognition accuracy exceeds \textsc{Number} objects, which in turn exceeds \textsc{Symbol} objects, across most VLMs' families.
This pattern is also consistently observed across alignment strategies and model sizes, indicating that alphabetic glyph patterns (i.e., Words) are inherently more recoverable from natural-image textures.
We infer two reasons behind such a performance trend: (1) alphabetic letters form perceptual objects more congruent with edges and contours that are already present in natural scenes, and VLMs can exploit strong linguistic priors to reconstruct partially-visible letter sequences in such objects.
(2) Numbers and symbolic objects, by contrast, form more compact and geometrically distinct patterns that are harder for patch-based encoders to localize when they do not protrude from the
background texture.


\subsection{Evaluation of VLMs under Few-shot Setting}
\label{sec:few-shot}

The above zero-shot results show that most VLMs struggle to disentangle the scene from hidden text objects. 
To further evaluate whether in-context learning helps in improving recognition accuracy, we extend our assessment of VLMs under a few-shot setting in this section.
We aim to investigate whether in-context learning (ICL) can help VLMs attend to the
correct perceptual dimensions in preserving global visual perception. 
We apply few-shot prompting to two tasks: Embedded Text Recognition and Scene Recognition, representing the two major perception tasks in recognizing objects and background, respectively.
We evaluate four ICL conditions varying by the number of examples $k \in \{0, 1, 2, 4\}$ for each type of perceptual object.

\begin{figure*}[t]
  \centering
  \includegraphics[width=0.85\linewidth]{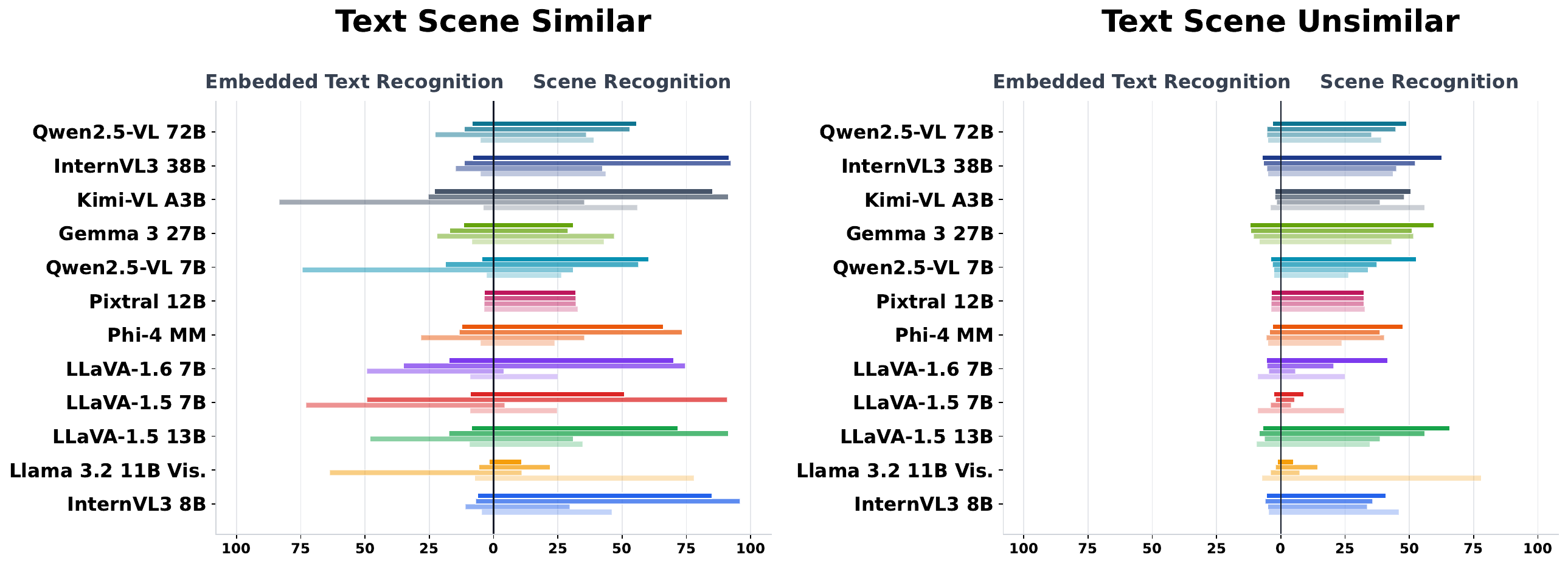}
\caption{%
  Few-shot recognition accuracy of twelve VLMs over two tasks: Embedded Text Recognition and Scene Recognition under two In-Context Learning (ICL) conditions, Text-Scene-Similar and Text-Scene-Unsimilar, over the number of examples $k \in \{0,1,2,4\}$ ordered by the set of bars in increasing order of $k$.
}
  \label{fig:few-shot}
\end{figure*}

\medskip
\noindent \textbf{ICL few-shot variants.}
Let each input item be described by a pair $(s, z)$, where $s \in \mathcal{S}$ is the scene identity and $z \in \mathcal{Z}_{\tau}$ is the hidden object from type $\tau$.
Given an item $(s^*, z^*)$ in inference time, a $k$-shot context is a sequence of demonstration pairs $\bigl\{(I_i,\, y_i)\bigr\}_{i=1}^{k}$, where $I_i$ is a rendered image and $y_i$ is the ground-truth answer for that item.
We further investigate the four ICL conditions $k \in \{0,1,2,4\}$ over variants differing on whether the scene identity and hidden object of each example match those of the inference item. 
Specifically, we design and construct two variants below. We further investigated and reported two other variants: Only Scene Similar (ICL-SS) and Only Textual Object Similar (ICL-TS) in Section~\ref{app:few-shot-icl-conditions} for comprehensive evaluation.

\begin{itemize}
\item \textbf{Text-and-Scene-Similar (ICL-TSS)}:
        The few-shot examples include images sharing both the background scene
        and the hidden object of the inference item, i.e., $s_i = s^*$ and $z_i = z^*$.
        This variant aims to evaluate whether the background and matching textual object in the few-shot examples help improve the recognition accuracy in the tasks of Scene Recognition and Embedded Text Recognition. 
  \item \textbf{Text-and-Scene-Unsimilar (ICL-TSU)}:
        The few-shot examples include images differing in both the background scene and the hidden object of the inference
        item, i.e., $s_i \neq s^*$ and $z_i \neq z^*$. 
        This variant serves as the comparison point of the above variant, where the few-shot examples contain semantically different background scenes and textual objects from the inference item.
\end{itemize}

Few-shot examples are sampled randomly from items satisfying each variant's definition that are different from the inference item itself. Note that $k=0$ represents the zero-shot setting as in Section~\ref{sec:zero-shot}.

Figure~\ref{fig:few-shot} shows the recognition accuracy (X-axis) of the twelve VLMs on the Y-axis over two tasks, Embedded Text Recognition and Scene Recognition, in the columns over 300 items, i.e., 100 items from each type of perceptual object. The set of bars represents the four values of $k$, ordered in increasing order. 
In the task of Embedded Text Recognition, VLMs behave poorly under the variant of Text-and-Scene-Unsimilar, where the few-shot examples are not helpful due to their semantic difference.
In contrast, their recognition accuracy has been improved for almost every VLM except Pixtral in the variant of Text-and-Scene-Similar (i.e., left subplot).
This confirms that the few-shot examples carrying semantically similar scenes and objects are helpful for VLMs.
And such enhancement is proportional to the number of examples, i.e., as $k$ increases, greater improvement is observed over Phi-4 MM and two LLaVA models.


For the Scene Recognition task, VLMs show clear improvement in the variant of Text-and-Scene-Similar compared to the variant Text-and-Scene-Unsimilar.
This improvement can be consistently observed across various values of $k$.
This further confirms that the few-shot examples with semantic similarity enhance the VLMs' performance.  

\subsection{Human Studies of Visual Perception}
\label{sec:human}
We further use human annotation for perceptibility validation across three types of perceptual objects.
We recruited 20 annotators to annotate 100 objects from all three types. 
The full protocol can be found in Section~\ref{app:human-annotation}.
We observe that annotators achieve uniformly high recognition accuracy of $98.45\%$ on average.
Notably, for humans, global visual perception is not a challenging task: $98.40\%$ accuracy on difficult inputs. However, due to the patching of visual encoder, VLMs are struggling in preserving the global visual perception as shown in Section~\ref{sec:experiments}.

Our study also collected the perceived difficulty of all the studied objects from human annotations on a one-to-ten scale.
It is noted that the human-perceived difficulty increases substantially from \textsc{Words} objects ($2.03 \pm 1.42$) to \textsc{Numbers} objects ($4.82 \pm 2.19$) to \textsc{Symbols} objects ($6.56 \pm 2.56$), mirroring the VLMs' performance pattern shown in Figure~\ref{fig:category-type}.
This confirms that the challenges in recognizing various objects are a genuine perceptual phenomenon: symbolic objects are harder for observers to consciously isolate from the surrounding background texture than the other two types of objects.
More details of the human study can be found in Section~\ref{app:human-annotation}

\section{Broader Impact}
\label{sec:impact}

\textsc{GlobalVQA} reveals a systematic failure across VLMs: they cannot accurately perceive global visual and textual features.
This limitation has potential safety impacts when such global visual objects are used adversarially (e.g., to encode harmful instructions, jailbreak prompts, or policy-violating content), since this information can be embedded in images as perceptual objects that evade VLM recognition while remaining recoverable by humans~\cite{li2025camharmti}.
By making this failure measurable and reproducible, the benchmark provides a concrete source for evaluating VLMs.
Releasing it is not a misuse risk, since the vulnerability is already documented in prior work~\cite{li2025hcbench,li2025camharmti} and awareness of it is a prerequisite for building defenses.
All images are fully synthetic, contain no personal data, and use embedded tokens drawn from neutral natural scenes.
We release all images, annotations, prompts, and evaluation code to support transparent, reproducible research on this underexplored frontier.

\section{Conclusion}
\label{sec:conclusion}

We introduced \textsc{GlobalVQA}, a benchmark of 37,788 images and 283,314 QA pairs that assesses VLMs' performance in recognizing visual perceptual objects. The benchmark instantiates three types of perceptual objects and ten VQA tasks to investigate VLMs' recognition accuracy comprehensively. Through systematic experiments with twelve VLMs, our observations show that VLMs struggle with perceiving global visual objects. 
We release all products to facilitate enhancement of future VLMs in global visual perception.

\section{Limitations and Ethical Concerns}
\label{sec:limit}
The primary limitation of our GlobalVQA is that each image conceals exactly one object.
This is a deliberate design choice that keeps ground-truth labels unambiguous and evaluation fully automated.
More complex hidden content, such as a short sentence or combinations of different objects, would constitute a significantly harder perceptual challenge and is a natural direction for future dataset extensions.
The VQA tasks focus on object and scene recognition; future work could introduce higher-order tasks such as visual entailment, scene-text contradiction detection, or causal question answering that demand richer inference over the relationship between the hidden text and its context.
Extending the benchmark along these limitations would allow the community to measure progress toward human-level scene-text perception in VLMs.
Moreover, GlobalVQA measures the static VLMs' recognition accuracy and does not probe the frozen vision encoder's representations. 
It therefore cannot separate a perception failure (i.e., the hidden pattern is never encoded) from a readout failure (i.e., it is encoded but not surfaced by the model). 
GlobalVQA does not use any sensitive information, so there are no ethical concerns about using the benchmark. 

{
    \small
    \bibliographystyle{ieeenat_fullname}
    \bibliography{main,references}
}

\appendix


\section{Evaluated Models}
\label{app:models}

We evaluate a diverse set of 12 open-weights vision-language models spanning a
wide range of architectures, scales (3B to 72B active parameters), and training
approaches.
This section details each model's architecture and the generation hyperparameters
used throughout all experiments.

\subsection{Model Overview}
\label{app:models-overview}

Table~\ref{tab:models} lists all vision-language models evaluated in
\textsc{GlobalVQA}, together with their parameter count and a link to the
Hugging Face repository used for each run.

\begin{table}[t]
\centering
\small
\setlength{\tabcolsep}{5pt}
\renewcommand{\arraystretch}{1.2}
\begin{tabular}{lcc}
\toprule
\textbf{Model Name} & \textbf{Model Size} & \textbf{HF Link} \\
\midrule
Gemma 3 27B~\cite{gemmateam2025gemma3} & 27B & \hfrepo{google/gemma-3-27b-it} \\
InternVL3 8B~\cite{chen2025internvl3} & 8B & \hfrepo{OpenGVLab/InternVL3-8B} \\
InternVL3 38B~\cite{chen2025internvl3} & 38B & \hfrepo{OpenGVLab/InternVL3-38B} \\
Kimi VL A3B~\cite{kimiteam2025kimivl} & 3B (active) & \hfrepo{moonshotai/Kimi-VL-A3B-Instruct} \\
Llama 3.2 11B Vision~\cite{grattafiori2024llama3} & 11B & \hfrepo{meta-llama/Llama-3.2-11B-Vision-Instruct} \\
LLaVA-1.5 7B~\cite{liu2024improvedbaselines} & 7B & \hfrepo{liuhaotian/llava-v1.5-7b} \\
LLaVA-1.5 13B~\cite{liu2024improvedbaselines} & 13B & \hfrepo{liuhaotian/llava-v1.5-13b} \\
LLaVA-1.6 7B (NeXT)~\cite{liu2024llavanext} & 7B & \hfrepo{llava-hf/llava-v1.6-vicuna-7b-hf} \\
Phi-4 Multimodal~\cite{microsoft2025phi4mm} & 5.6B & \hfrepo{microsoft/Phi-4-multimodal-instruct} \\
Pixtral 12B~\cite{agrawal2024pixtral} & 12B & \hfrepo{mistralai/Pixtral-12B-2409} \\
Qwen2.5-VL 7B~\cite{bai2025qwen25vl} & 7B & \hfrepo{Qwen/Qwen2.5-VL-7B-Instruct} \\
Qwen2.5-VL 72B~\cite{bai2025qwen25vl} & 72B & \hfrepo{Qwen/Qwen2.5-VL-72B-Instruct} \\
\bottomrule
\end{tabular}
\caption{Vision-language models evaluated in \textsc{GlobalVQA} and their Hugging Face repositories.
  Size reports the number of active parameters.}
\label{tab:models}
\end{table}

\begin{itemize}
  \item \textbf{Gemma 3 27B}~\cite{gemmateam2025gemma3}, a dense decoder-only language model
    from Google DeepMind with native multimodal support, using a SigLIP vision encoder whose
    soft tokens are projected directly into the language model's embedding space.

  \item \textbf{InternVL3 8B} and \textbf{InternVL3 38B}~\cite{chen2025internvl3}, a family of
    open-source VLMs from OpenGVLab pairing an InternViT vision encoder, whose contrastive
    (CLIP-style) image--text pre-training lineage places it in the CLIP-aligned group, with an
    InternLM language backbone via a pixel-shuffle projection layer, followed by native
    multimodal pre-training.

  \item \textbf{Kimi VL A3B}~\cite{kimiteam2025kimivl}, a mixture-of-experts VLM from Moonshot AI
    with only 3B active parameters, coupling a MoonViT vision encoder to a MoE language backbone
    that activates a small expert subset per token for compute-efficient inference.

  \item \textbf{Llama 3.2 11B Vision}~\cite{grattafiori2024llama3}, Meta's vision-extended Llama~3
    model that inserts cross-attention layers at regular intervals to inject image features from a
    pre-trained vision encoder into the frozen Llama~3 language backbone.

  \item \textbf{LLaVA-1.5 7B} and \textbf{LLaVA-1.5 13B}~\cite{liu2024improvedbaselines}, VLMs
    using a CLIP ViT-L/14@336 vision encoder connected to a Vicuna language model (7B or 13B) via
    a two-layer MLP projection, trained with academic-scale instruction data for strong
    visual question answering.

  \item \textbf{LLaVA-1.6 7B (NeXT)}~\cite{liu2024llavanext}, an improved version of LLaVA-1.5
    that tiles high-resolution input images into sub-images processed by the same CLIP ViT-L/14
    encoder, combined with a Vicuna-7B language backbone via MLP projection, enabling finer
    visual detail recognition.

  \item \textbf{Phi-4 Multimodal}~\cite{microsoft2025phi4mm}, Microsoft's compact 5.6B-parameter
    multimodal model built on the Phi-4 language backbone, connecting a SigLIP vision encoder to
    the language model via a projection layer and supporting both image and audio inputs.

  \item \textbf{Pixtral 12B}~\cite{agrawal2024pixtral}, Mistral AI's natively multimodal model
    pairing a newly trained 400M-parameter vision encoder with the Mistral NeMo 12B language
    model, supporting variable-resolution images by processing them as sequences of image tokens
    interleaved with text.

  \item \textbf{Qwen2.5-VL 7B} and \textbf{Qwen2.5-VL 72B}~\cite{bai2025qwen25vl}, a family of
    VLMs from Alibaba's Qwen Team pairing a dynamic-resolution ViT (with 2D-RoPE positional
    encoding) with the Qwen2.5 language model via an MLP merger, supporting arbitrary image
    resolutions and temporal compression for video inputs.
\end{itemize}

\subsection{Hyperparameters}
\label{app:models-hyperparams}

All models are used without quantization, with weights loaded at the highest floating-point precision offered in their respective open-weights repositories. Each model runs with its default HuggingFace Transformers text generation hyperparameters for all experiments (generally, greedy decoding without sampling), with the only modification being a cap of 100 tokens on the maximum response length.

\paragraph{Inference backend.}
Ten of the twelve models are run via HuggingFace Transformers.
Llama~3.2~11B~Vision and Pixtral~12B are instead run via
vLLM~\cite{kwon2023vllm}, an optimised LLM serving engine that uses
PagedAttention for efficient KV-cache memory management.
For both vLLM models we allocate 90\% of GPU memory to the model and enable
prefix caching to avoid redundant computation on shared prompt prefixes.
The degree of tensor parallelism is set automatically to match the number of
visible CUDA devices.
Llama~3.2~11B~Vision is configured with a maximum context length of 8{,}192
tokens and forced eager execution (no CUDA graph capture) to avoid a graph
compilation issue with multi-image inputs.
Pixtral~12B uses a maximum context length of 32{,}768 tokens and Mistral's
dedicated tokenizer mode to correctly handle its image token vocabulary.

\paragraph{Precision.}
All models except LLaVA-1.5 7B, LLaVA-1.5 13B, and LLaVA-1.6 7B (NeXT) are
loaded in 16-bit brain floating-point (bfloat16), which is the maximum precision
available in those repositories.
The three LLaVA models are loaded in standard 16-bit floating-point (float16),
consistent with their original release.

\paragraph{Attention.}
Where supported by the installed PyTorch and CUDA stack, we use
FlashAttention-2~\cite{dao2023flashattn2} to reduce GPU memory footprint and
increase throughput.
This applies to Gemma~3~27B, InternVL3 8B and 38B, LLaVA-1.5 7B and 13B,
LLaVA-1.6 7B, Phi-4 Multimodal, and Qwen2.5-VL~72B.
Qwen2.5-VL~7B uses PyTorch's built-in Scaled Dot-Product Attention (SDPA)
instead, which is sufficient for single-GPU inference at this scale.
Kimi~VL~A3B falls back to the standard eager attention implementation due to a
known binary interface incompatibility between its custom remote modeling code
and the installed FlashAttention library.
For the same compatibility reason, the key-value cache is disabled for Kimi~VL,
so attention is recomputed from scratch at every generation step.

\paragraph{Multi-GPU sharding.}
Models with 27B or more parameters are sharded across all visible CUDA devices.
Gemma~3~27B and Qwen2.5-VL~72B use HuggingFace Transformers' automatic device
mapping, which greedily assigns layers to GPUs in order of their memory
availability.
InternVL3~38B uses a custom layer-split mapping: the vision encoder, projection
layer, and embedding tables are pinned to the first GPU, while the language
model layers are distributed evenly across all remaining GPUs, with a reduced
allocation on the first GPU to account for the vision components already
resident there.

\paragraph{Generation.}
Generation follows the default HuggingFace settings (generally, greedy decoding without
sampling), and every model produces at most 100 new tokens per response.
Phi-4~Multimodal is the only model that loads the full generation
configuration bundled with its checkpoint and uses that as the base, only
overriding the maximum output length.

\section{Datasets Details}
\label{app:datasets-details}

\subsection{Benchmark Tasks}
\label{app:benchmark-tasks}

\textsc{GlobalVQA} comprises ten tasks grouped into four families: perceptual, relational reasoning, discriminative, and semantic classification.
Table~\ref{tab:tasks-formal} lists, for each task, whether answers are open- or close-ended, what the task measures, and its number of Q\&As in the evaluation split.

\begin{table*}[h]
\centering
\caption[Overview of benchmark tasks]{%
  \textsc{GlobalVQA} tasks: how answers are elicited (open- vs.\
  close-ended), what each task is intended to measure, and how many Q\&As appear
  in the evaluation split.
  \setlength{\fboxsep}{2pt}%
  \footnotesize
  \textbf{Row colors} (task families):
  \colorbox{facP}{\scriptsize\,Perceptual\,}
  \colorbox{facRR}{\scriptsize\,Relational reasoning\,}
  \colorbox{facD}{\scriptsize\,Discriminative\,}
  \colorbox{facSC}{\scriptsize\,Semantic classification\,}.%
}
\label{tab:tasks-formal}
\begingroup
\small
\sloppy
\setlength{\lightrulewidth}{0.1pt}%
\renewcommand{\tabularxcolumn}[1]{>{\small\centering\arraybackslash}m{#1}}%
\setlength{\tabcolsep}{6pt}%
\renewcommand{\arraystretch}{1.25}%
\setlength{\extrarowheight}{1pt}%
\adjustbox{max width=\linewidth,center}{%
\begin{tabularx}{\linewidth}{@{}%
    >{\centering\arraybackslash}m{40mm}%
    >{\centering\arraybackslash}m{26mm}%
    X%
    >{\centering\arraybackslash}m{18mm}@{}%
}
\toprule
\makecell[cc]{\textbf{Task name}}
  & \makecell[cc]{\textbf{Answer format}}
  & \makecell[cc]{\textbf{Purpose}}
  & \makecell[cc]{\textbf{Q\&As}}\\
\specialrule{\lightrulewidth}{0.2ex}{0.35ex}%
\rowcolor{facP}
Scene Recognition
  & Open-ended
  & Name the scene despite the embedded perceptual object; answer must be one noun aligned with the ground-truth caption.
  & 5{,}430\\
\rowcolor{facP}
Embedded Text Recognition
  & Open-ended
  & Recognize the camouflaged perceptual object (\textsc{Word}, \textsc{Number}, or \textsc{Symbol}) and output it exactly.
  & 5{,}430\\
\rowcolor{facP}
Joint Scene and Text Recognition
  & Open-ended
  & Report both the scene and the hidden perceptual object in one structured response.
  & 5{,}430\\
\rowcolor{facRR}
Scene-Word Identity Match
  & Close-ended
  & Given scene and hidden object, judge whether the object literally names the depicted subject.
  & 824\\
\rowcolor{facRR}
Scene-Word Category Match
  & Close-ended
  & Given scene and hidden object, judge whether both fall in the same benchmark semantic category.
  & 1{,}118\\
\rowcolor{facD}
Probe Word Verification
  & Close-ended
  & Decide if a probe word matches the concealed word (case-insensitive).
  & 2{,}472\\
\rowcolor{facD}
Hidden Text Detection
  & Close-ended
  & Decide if the image contains embedded typography or is scene-only.
  & 200\\
\rowcolor{facD}
Multiple-Choice Text Identification
  & Close-ended
  & Identify the embedded perceptual object from three candidates of the same object type.
  & 1{,}020\\
\rowcolor{facSC}
Scene Category Classification
  & Close-ended
  & Assign a coarse scene category across all three types of perceptual objects.
  & 1{,}334\\
\rowcolor{facSC}
Hidden Text Classification
  & Close-ended
  & Choose the semantic class of the hidden object from a label set specific to its type.
  & 2{,}030\\
\bottomrule
\end{tabularx}%
}%
\endgroup
\vspace{-0.4cm}
\end{table*}

\subsection{Image Generation Hyperparameters}
\label{app:hyperparams}

Image generation follows a two-stage pipeline. Both stages share the same
base model (SG161222/Realistic\_Vision\_V5.1\_noVAE), VAE
(stabilityai/sd-vae-ft-mse), and sampling configuration; the shared
numerical hyperparameters are as follows. We use the DPM++ SDE scheduler
with Karras sigmas, 35 inference steps, and a guidance scale of 7.5. Images
are generated at a resolution of $1024 \times 1024$ px with a fixed seed of
241{,}106{,}287.

\noindent\textbf{Stage 1 (Scene backgrounds).}
Plain scene images are generated with the Stable Diffusion pipeline using only
the base model and VAE, without ControlNet.
The negative prompt is:
\emph{``low quality, blurry, ugly, deformed, noisy, jpeg artifacts''}.

\noindent\textbf{Stage 2 (Generated images).}
Images with hidden perceptual objects are generated with
ControlNet monster-labs/control\_v1p\_sd15\_qrcode\_monster.
The conditioning image is a $1024\times1024$ black-on-white rendering of the
target object (DejaVuSans-Bold, scaled to fill the canvas).
The ControlNet conditioning scale (the \emph{difficulties}~$\sigma$) is swept across twelve values:
\begin{small}
\begin{gather*}
  \sigma \in \{0.75,\, 0.85,\, 0.95,\, 1.05,\, 1.15,\, 1.20,\,
               1.30,\, 1.35,\, \\
               1.40,\, 1.45,\, 1.55,\, 1.60\}.
\end{gather*}
\end{small}

\subsection{Dataset Vocabulary}
\label{app:dataset-vocabulary}

\definecolor{catAnimals}{RGB}{198,220,252}
\definecolor{catPlants}{RGB}{196,236,214}
\definecolor{catFruits}{RGB}{255,243,196}
\definecolor{catVehicles}{RGB}{255,224,196}
\definecolor{catPlaces}{RGB}{228,210,248}
\definecolor{catNature}{RGB}{196,240,248}
\definecolor{catObjects}{RGB}{255,228,212}
\definecolor{catClothing}{RGB}{255,212,228}
\definecolor{numInteger}{RGB}{252,220,220}
\definecolor{numFloat}{RGB}{220,232,252}
\definecolor{numRadical}{RGB}{220,252,232}
\definecolor{symPunct}{RGB}{232,216,248}
\definecolor{symBracket}{RGB}{216,232,248}
\definecolor{symOperator}{RGB}{216,248,232}
\definecolor{symSpecial}{RGB}{248,240,216}
\definecolor{symGreek}{RGB}{248,228,216}
\definecolor{symMusic}{RGB}{248,216,232}

\begin{figure*}[ht]
  \centering
  \includegraphics[width=\linewidth]{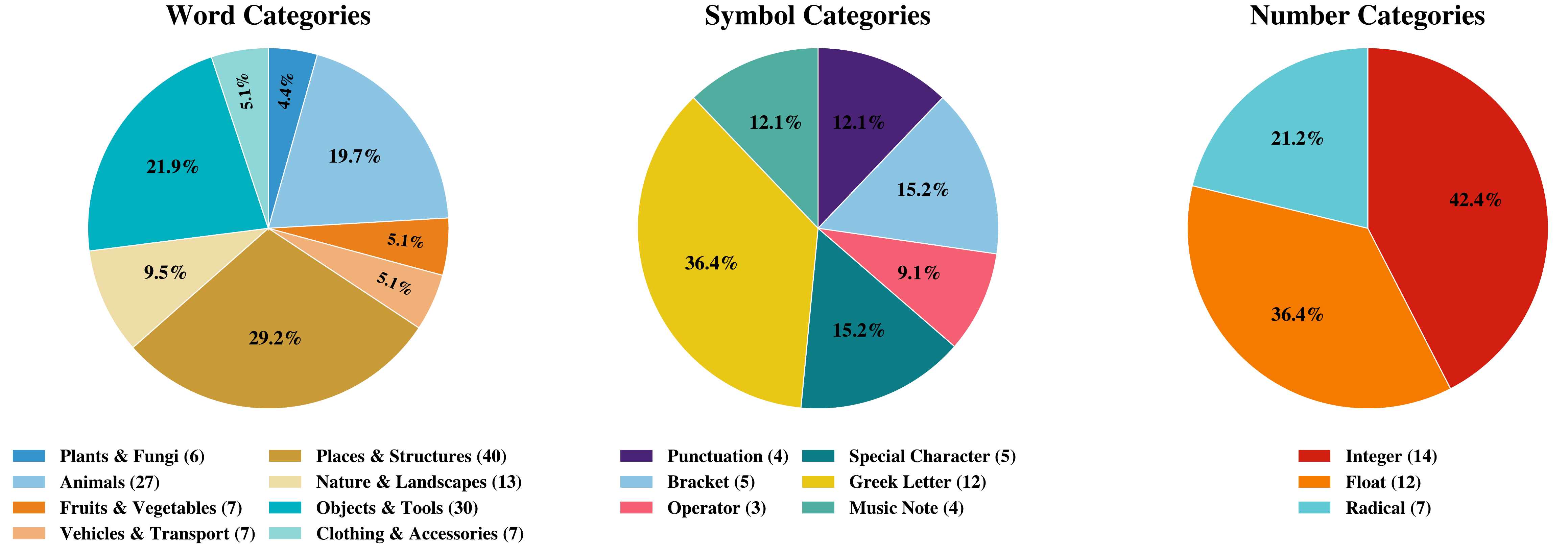}
  \caption{Category distribution within each type.
    \emph{Left:} word semantic categories (8 classes, 137 objects).
    \emph{Centre:} symbol types (6 classes, 33 objects).
    \emph{Right:} number types (3 classes, 33 objects).}
  \label{fig:category-pies}
\end{figure*}

\textsc{GlobalVQA} encompasses three types of perceptual objects:
\textsc{Words} (137 unique objects spanning 8 semantic categories),
\textsc{Numbers} (33 objects covering integers, floating-point values, and radical
expressions), and \textsc{Symbols} (33 objects across 6 symbol types).
Figure~\ref{fig:category-pies} shows the category distribution within each
type as pie charts.

For \textsc{Words}, each object is linked to two \emph{Orthographic neighbors}
(spelling-adjacent confounders), two \emph{Semantic associates}
(meaning-related distractors), and two \emph{Hard negatives}
(semantically distant distractors).
\revised{All three distractor pools were manually curated by us: Orthographic
Neighbors were selected for small character-level edit distance to the target word
(e.g., \textsc{beer}/\textsc{bear}) so that visual shape similarity, not meaning, is the
confounding signal; Semantic Associates and Hard Negatives were selected based on our
judgment of topical relatedness and distance to the target's category, then manually
checked for consistency across the vocabulary. No LLM or embedding-similarity model was
used to generate or filter these pools.}
These structured contrasts supply foils for multiple-choice and verification
tasks.
Note that all 137 words are distinct across scenes (no object appears in more than one scene), but a deliberate subset of assignments pair a word with the scene it names (for example, \textsc{beach} embedded in a beach scene, \textsc{jungle} in a jungle scene, or \textsc{desert} in a desert scene).
These \emph{identity-match} cases are flagged in the dataset metadata field scene\_word\_match and are the positive instances in the \emph{Scene-Word Identity Match} task; researchers wishing to analyse scene--word correlation effects can use this field to stratify results.
Tables~\ref{tab:vocab-words}, \ref{tab:vocab-numbers},
and~\ref{tab:vocab-symbols} list the full vocabularies; row shading encodes
category membership.


\smallskip
{\setlength{\fboxsep}{2.5pt}\noindent
\textbf{Color legend (Words):}
\colorbox{catAnimals}{\scriptsize Animals}
\colorbox{catPlants}{\scriptsize Plants \& Fungi}
\colorbox{catFruits}{\scriptsize Fruits \& Veg.}
\colorbox{catVehicles}{\scriptsize Vehicles \& Trans.}
\colorbox{catNature}{\scriptsize Nature \& Land.}
\colorbox{catObjects}{\scriptsize Objects \& Tools}
\colorbox{catClothing}{\scriptsize Clothing \& Acc.}
\colorbox{catPlaces}{\scriptsize Places \& Struct.}\par}

\onecolumn
\begingroup
\scriptsize
\setlength{\tabcolsep}{4pt}
\renewcommand{\arraystretch}{1.05}
\begin{longtable}{@{}ccccc@{}}
\caption{Full \textsc{Words} vocabulary (137 objects). Each entry lists its
two \emph{Orthographic neighbors}, two \emph{Semantic associates}, and two
\emph{Hard negatives}.}
\label{tab:vocab-words}\\
\toprule
\textbf{Category} & \textbf{Word} & \textbf{Orthographic Neighbors} & \textbf{Semantic Associates} & \textbf{Hard Negatives}\\
\midrule
\endfirsthead
\multicolumn{5}{c}{\tablename~\thetable{} \emph{(continued)}}\\[2pt]
\toprule
\textbf{Category} & \textbf{Word} & \textbf{Orthographic Neighbors} & \textbf{Semantic Associates} & \textbf{Hard Negatives}\\
\midrule
\endhead
\midrule
\multicolumn{5}{r}{\footnotesize\itshape Continued on next page}\\
\endfoot
\bottomrule
\endlastfoot
\rowcolor{catAnimals} Animals & LION      & NOIL, LOIN         & MANE, SAVANNA       & HAMMER, CELLAR      \\
\rowcolor{catAnimals} Animals & DEER      & BEER, SEER         & ANTLER, MEADOW      & COIN, MARKET        \\
\rowcolor{catAnimals} Animals & FOX       & BOX, POX           & BURROW, CUNNING     & CHAIN, TOWER        \\
\rowcolor{catAnimals} Animals & FROG      & BLOG, GROG         & TADPOLE, POND       & BOOT, STAMP         \\
\rowcolor{catAnimals} Animals & SWAN      & SPAN, SCAN         & FEATHER, GRACEFUL   & WHEEL, MASK         \\
\rowcolor{catAnimals} Animals & PARROT    & CARROT, PARODY     & FEATHER, TROPICAL   & TRAIN, CELLAR       \\
\rowcolor{catAnimals} Animals & GOAT      & COAT, MOAT         & HORNS, MEADOW       & TUNNEL, STAMP       \\
\rowcolor{catAnimals} Animals & CROW      & CREW, BROW         & FEATHER, FLOCK      & CANOE, BELT         \\
\rowcolor{catAnimals} Animals & CAT       & BAT, MAT           & WHISKER, PURR       & BARN, COIN          \\
\rowcolor{catAnimals} Animals & DUCK      & LUCK, MUCK         & QUACK, PLUMAGE      & LOCK, BUNKER        \\
\rowcolor{catAnimals} Animals & CRAB      & GRAB, DRAB         & CLAW, SHORELINE     & HAT, WHEAT          \\
\rowcolor{catAnimals} Animals & SNAIL     & TRAIL, QUAIL       & SHELL, SLIME        & BUS, ALTAR          \\
\rowcolor{catAnimals} Animals & BUTTERFLY & BUTTERY, BUTTERCUP & WING, NECTAR        & CHAIN, DOCK         \\
\rowcolor{catAnimals} Animals & BEE       & SEE, FEE           & HIVE, HONEY         & CART, TOWER         \\
\rowcolor{catAnimals} Animals & TURTLE    & HURTLE, MYRTLE     & SHELL, FLIPPER      & FLAG, MALL          \\
\rowcolor{catAnimals} Animals & MOOSE     & GOOSE, LOOSE       & ANTLER, TUNDRA      & ROPE, DINER         \\
\rowcolor{catAnimals} Animals & PENGUIN   & PENNON, PENSION    & ICEBERG, WADDLE     & FORK, TAVERN        \\
\rowcolor{catAnimals} Animals & FLAMINGO  & FLAMING, LAMING    & PLUMAGE, LAGOON     & CHEST, ROAD         \\
\rowcolor{catAnimals} Animals & GORILLA   & VANILLA, GUERRILLA & KNUCKLE, TROOP      & MUG, PIER           \\
\rowcolor{catAnimals} Animals & GIRAFFE   & CARAFE, GAFFE      & NECK, SAVANNA       & BOOK, RINK          \\
\rowcolor{catAnimals} Animals & CROCODILE & CROCKERY, CROCHET  & JAWS, SWAMP         & MAP, ATTIC          \\
\rowcolor{catAnimals} Animals & OWL       & AWL, OWE           & NOCTURNAL, HOOT     & COIN, FARM          \\
\rowcolor{catAnimals} Animals & PEACOCK   & SEACOCK, PADLOCK   & PLUME, DISPLAY      & NET, STABLE         \\
\rowcolor{catAnimals} Animals & JELLYFISH & JELLYBEAN, BELLYACHE & TENTACLE, STING   & CROWN, GARDEN       \\
\rowcolor{catAnimals} Animals & LOBSTER   & MOBSTER, BOLSTER   & CLAW, SHELL         & DRUM, CHURCH        \\
\rowcolor{catAnimals} Animals & STARFISH  & STARTLE, GARFISH   & REEF, ARM           & HARP, CASTLE        \\
\rowcolor{catAnimals} Animals & WORM      & WORD, WORN         & SOIL, BURROW        & CAP, SALOON         \\
\rowcolor{catPlants} Plants \& Fungi & ROSE      & ROPE, RUSE              & PETAL, THORN       & SHIP, CROW          \\
\rowcolor{catPlants} Plants \& Fungi & CACTUS    & RUCKUS, RAUCOUS         & SPINE, ARID        & BUS, PENGUIN        \\
\rowcolor{catPlants} Plants \& Fungi & PALM      & CALM, BALM              & COCONUT, FROND     & TRAIN, MOOSE        \\
\rowcolor{catPlants} Plants \& Fungi & SUNFLOWER & WALLFLOWER, CORNFLOWER  & POLLEN, SEEDHEAD   & CANOE, GORILLA      \\
\rowcolor{catPlants} Plants \& Fungi & MUSHROOM  & BATHROOM, SHOWROOM      & SPORE, MYCELIUM    & BIKE, CROCODILE     \\
\rowcolor{catPlants} Plants \& Fungi & WHEAT     & CHEAT, PLEAT            & GRAIN, HARVEST     & WHEEL, JELLYFISH    \\
\rowcolor{catFruits} Fruits \& Veg. & APPLE      & AMPLE, AMBLE          & ORCHARD, CRISP     & SHIP, BOOT          \\
\rowcolor{catFruits} Fruits \& Veg. & PEAR       & FEAR, TEAR            & ORCHARD, RIPE      & TRAIN, MASK         \\
\rowcolor{catFruits} Fruits \& Veg. & LEMON      & DEMON, MELON          & CITRUS, ZEST       & BUS, RING           \\
\rowcolor{catFruits} Fruits \& Veg. & GRAPE      & DRAPE, GRIPE          & VINEYARD, CLUSTER  & BIKE, BELT          \\
\rowcolor{catFruits} Fruits \& Veg. & STRAWBERRY & GOOSEBERRY, BLACKBERRY & BERRY, FIELD      & CANOE, HAT          \\
\rowcolor{catFruits} Fruits \& Veg. & PUMPKIN    & BUMPKIN, MUNCHKIN     & GOURD, HARVEST     & CART, COAT          \\
\rowcolor{catFruits} Fruits \& Veg. & CORN       & HORN, WORN            & HUSK, FIELD        & WHEEL, CAP          \\
\rowcolor{catVehicles} Vehicles \& Trans. & SHIP  & CHIP, WHIP    & SAIL, ANCHOR      & LION, MUSHROOM      \\
\rowcolor{catVehicles} Vehicles \& Trans. & CANOE & CANE, CONE    & PADDLE, PORTAGE   & DEER, SUNFLOWER     \\
\rowcolor{catVehicles} Vehicles \& Trans. & TRAIN & GRAIN, STRAIN & TRACK, STATION    & FOX, ROSE           \\
\rowcolor{catVehicles} Vehicles \& Trans. & BUS   & FUSS, PLUS    & ROUTE, PASSENGER  & FROG, CACTUS        \\
\rowcolor{catVehicles} Vehicles \& Trans. & BIKE  & BITE, HIKE    & PEDAL, HANDLEBAR  & SWAN, PALM          \\
\rowcolor{catVehicles} Vehicles \& Trans. & WHEEL & KNEEL, STEEL  & AXLE, ROTATE      & GOAT, STRAWBERRY    \\
\rowcolor{catVehicles} Vehicles \& Trans. & CART  & CARD, TART    & WHEEL, HAUL       & PARROT, WHEAT       \\
\rowcolor{catNature} Nature \& Land. & LAKE      & FAKE, BAKE         & SHORE, CALM       & COAT, CROWN         \\
\rowcolor{catNature} Nature \& Land. & RIVER     & LIVER, DIVER       & CURRENT, BANK     & BELT, SHIELD        \\
\rowcolor{catNature} Nature \& Land. & WATERFALL & WATERFOWL, WINDFALL & CASCADE, MIST    & HAT, FLAG           \\
\rowcolor{catNature} Nature \& Land. & CAVE      & WAVE, COVE         & ECHO, STALACTITE  & MASK, BOOK          \\
\rowcolor{catNature} Nature \& Land. & GLACIER   & GLAZIER, GRAZER    & ICE, CREVASSE     & RING, HARP          \\
\rowcolor{catNature} Nature \& Land. & DESERT    & DESSERT, DESERTS   & DUNE, ARID        & CAP, MUG            \\
\rowcolor{catNature} Nature \& Land. & SEA       & SEE, TEA           & TIDE, HORIZON     & CAP, DRUM           \\
\rowcolor{catNature} Nature \& Land. & BEACH     & PEACH, REACH       & SAND, SURF        & BOOT, JAR           \\
\rowcolor{catNature} Nature \& Land. & PEAK      & PEEK, BEAK         & SUMMIT, RIDGE     & COAT, PAN           \\
\rowcolor{catNature} Nature \& Land. & CANYON    & CANNON, CANCAN     & GORGE, CLIFF      & BELT, CUP           \\
\rowcolor{catNature} Nature \& Land. & JUNGLE    & BUNGLE, MINGLE     & CANOPY, DENSE     & HAT, FORK           \\
\rowcolor{catNature} Nature \& Land. & CLOUD     & ALOUD, CLOUT       & RAIN, SKY         & MASK, NET           \\
\rowcolor{catNature} Nature \& Land. & STORM     & STORK, SWARM       & THUNDER, LIGHTNING & RING, HOOK         \\
\rowcolor{catObjects} Objects \& Tools & CANDLE & HANDLE, MANTLE   & FLAME, WAX          & FROG, WATERFALL     \\
\rowcolor{catObjects} Objects \& Tools & FLAG   & FLAT, FLAB       & POLE, SYMBOL        & GOAT, CAVE          \\
\rowcolor{catObjects} Objects \& Tools & CROWN  & FROWN, BROWN     & JEWEL, ROYALTY      & CROW, GLACIER       \\
\rowcolor{catObjects} Objects \& Tools & SHIELD & WIELD, YIELD     & ARMOR, CREST        & CAT, DESERT         \\
\rowcolor{catObjects} Objects \& Tools & CHEST  & CREST, QUEST     & TREASURE, LATCH     & DUCK, BEACH         \\
\rowcolor{catObjects} Objects \& Tools & BOOK   & COOK, HOOK       & PAGE, CHAPTER       & CRAB, PEAK          \\
\rowcolor{catObjects} Objects \& Tools & MAP    & NAP, CAP         & COMPASS, ROUTE      & SNAIL, CANYON       \\
\rowcolor{catObjects} Objects \& Tools & BOWL   & FOWL, JOWL       & CERAMIC, LADLE      & BUTTERFLY, JUNGLE   \\
\rowcolor{catObjects} Objects \& Tools & DRUM   & DRAM, PLUM       & BEAT, RHYTHM        & BEE, CLOUD          \\
\rowcolor{catObjects} Objects \& Tools & HARP   & CARP, TARP       & STRING, MELODY      & TURTLE, STORM       \\
\rowcolor{catObjects} Objects \& Tools & JAR    & BAR, TAR         & LID, PRESERVE       & MOOSE, SEA          \\
\rowcolor{catObjects} Objects \& Tools & MUG    & BUG, JUG         & HANDLE, COFFEE      & PENGUIN, LAKE       \\
\rowcolor{catObjects} Objects \& Tools & CUP    & CUB, PUP         & SAUCER, HANDLE      & FLAMINGO, RIVER     \\
\rowcolor{catObjects} Objects \& Tools & PAN    & FAN, MAN         & HANDLE, COOK        & GORILLA, WATERFALL  \\
\rowcolor{catObjects} Objects \& Tools & FORK   & FORM, FORT       & PRONG, UTENSIL      & GIRAFFE, CAVE       \\
\rowcolor{catObjects} Objects \& Tools & NET    & JET, SET         & MESH, CATCH         & CROCODILE, GLACIER  \\
\rowcolor{catObjects} Objects \& Tools & HOOK   & BOOK, LOOK       & BAIT, SHARP         & OWL, DESERT         \\
\rowcolor{catObjects} Objects \& Tools & ROPE   & ROBE, ROSE       & KNOT, TIE           & PEACOCK, BEACH      \\
\rowcolor{catObjects} Objects \& Tools & CHAIN  & CHAIR, CHINA     & LINK, METAL         & JELLYFISH, PEAK     \\
\rowcolor{catObjects} Objects \& Tools & LOCK   & ROCK, DOCK       & KEY, SECURE         & LOBSTER, CANYON     \\
\rowcolor{catObjects} Objects \& Tools & COIN   & LOIN, JOIN       & MINT, CURRENCY      & STARFISH, JUNGLE    \\
\rowcolor{catObjects} Objects \& Tools & STAMP  & STUMP, STOMP     & POSTAGE, ENVELOPE   & WORM, CLOUD         \\
\rowcolor{catObjects} Objects \& Tools & CARD   & CORD, CART       & ENVELOPE, MESSAGE   & LION, STORM         \\
\rowcolor{catObjects} Objects \& Tools & KITE   & BITE, MITE       & STRING, WIND        & DEER, SEA           \\
\rowcolor{catObjects} Objects \& Tools & BALL   & TALL, HALL       & BOUNCE, ROUND       & FOX, LAKE           \\
\rowcolor{catObjects} Objects \& Tools & BAT    & CAT, HAT         & SWING, STRIKE       & FROG, RIVER         \\
\rowcolor{catObjects} Objects \& Tools & NEST   & REST, BEST       & TWIG, HATCH         & GOAT, GLACIER       \\
\rowcolor{catObjects} Objects \& Tools & WEB    & HEB, WED         & SILK, SPIDER        & CROW, DESERT        \\
\rowcolor{catObjects} Objects \& Tools & COMB   & TOMB, WOMB       & BRISTLE, GROOM      & SWAN, WATERFALL     \\
\rowcolor{catObjects} Objects \& Tools & FAN    & PAN, CAN         & BREEZE, BLADE       & PARROT, CAVE        \\
\rowcolor{catClothing} Clothing \& Acc. & RING & KING, SING  & JEWEL, FINGER    & JUNGLE, PENGUIN     \\
\rowcolor{catClothing} Clothing \& Acc. & CAP  & CUP, MAP    & BRIM, VISOR      & RIVER, LOBSTER      \\
\rowcolor{catClothing} Clothing \& Acc. & BOOT & SOOT, HOOT  & SOLE, LACE       & CANYON, STARFISH    \\
\rowcolor{catClothing} Clothing \& Acc. & COAT & GOAT, MOAT  & LAPEL, WARMTH    & GLACIER, WORM       \\
\rowcolor{catClothing} Clothing \& Acc. & BELT & MELT, FELT  & BUCKLE, WAIST    & DESERT, BEE         \\
\rowcolor{catClothing} Clothing \& Acc. & HAT  & BAT, MAT    & BRIM, SHADE      & BEACH, TURTLE       \\
\rowcolor{catClothing} Clothing \& Acc. & MASK & TASK, CASK  & DISGUISE, COVER  & PEAK, MOOSE         \\
\rowcolor{catPlaces} Places \& Struct. & TENT     & DENT, RENT         & CAMPSITE, STAKE        & LOBSTER, GRAPE      \\
\rowcolor{catPlaces} Places \& Struct. & BRIDGE   & FRIDGE, RIDGE      & ARCH, CROSSING         & BEE, CORN           \\
\rowcolor{catPlaces} Places \& Struct. & CASTLE   & HASSLE, CATTLE     & MOAT, RAMPART          & BUTTERFLY, APPLE    \\
\rowcolor{catPlaces} Places \& Struct. & CHURCH   & LURCH, BIRCH       & STEEPLE, PRAYER        & TURTLE, PEAR        \\
\rowcolor{catPlaces} Places \& Struct. & GATE     & LATE, FATE         & HINGE, ENTRY           & MOOSE, LEMON        \\
\rowcolor{catPlaces} Places \& Struct. & TOWER    & POWER, LOWER       & BEACON, HEIGHT         & PENGUIN, STRAWBERRY \\
\rowcolor{catPlaces} Places \& Struct. & BARN     & BORN, BURN         & HAY, LOFT              & FLAMINGO, PUMPKIN   \\
\rowcolor{catPlaces} Places \& Struct. & FARM     & HARM, CHARM        & CROP, FIELD            & GORILLA, GRAPE      \\
\rowcolor{catPlaces} Places \& Struct. & GARDEN   & WARDEN, HARDEN     & BLOOM, PATHWAY         & GIRAFFE, LEMON      \\
\rowcolor{catPlaces} Places \& Struct. & STABLE   & TABLE, FABLE       & HORSE, STRAW           & CROCODILE, CORN     \\
\rowcolor{catPlaces} Places \& Struct. & BASEMENT & CASEMENT, PLACEMENT & STORAGE, DAMP         & OWL, APPLE          \\
\rowcolor{catPlaces} Places \& Struct. & CELLAR   & COLLAR, DOLLAR     & WINE, COOL             & PEACOCK, PEAR       \\
\rowcolor{catPlaces} Places \& Struct. & SALOON   & SALON, BALLOON     & BARTENDER, WHISKEY     & JELLYFISH, STRAWBERRY \\
\rowcolor{catPlaces} Places \& Struct. & ATTIC    & ANTIC, STATIC      & DUSTY, STORAGE         & LOBSTER, CORN       \\
\rowcolor{catPlaces} Places \& Struct. & PORCH    & TORCH, SCORCH      & RAILING, SWING         & STARFISH, PUMPKIN   \\
\rowcolor{catPlaces} Places \& Struct. & ALLEY    & ALLY, VALLEY       & NARROW, SHADOW         & WORM, APPLE         \\
\rowcolor{catPlaces} Places \& Struct. & MARKET   & MARKED, MARTEN     & VENDOR, STALL          & LION, GLACIER       \\
\rowcolor{catPlaces} Places \& Struct. & PARK     & DARK, BARK         & BENCH, GRASS           & DEER, DESERT        \\
\rowcolor{catPlaces} Places \& Struct. & SHOP     & CHOP, DROP         & SHELF, WINDOW          & FOX, STORM          \\
\rowcolor{catPlaces} Places \& Struct. & STORE    & STARE, SHORE       & AISLE, SHELF           & FROG, CANYON        \\
\rowcolor{catPlaces} Places \& Struct. & MALL     & HALL, TALL         & ESCALATOR, RETAIL      & SWAN, JUNGLE        \\
\rowcolor{catPlaces} Places \& Struct. & TUNNEL   & FUNNEL, RUNNEL     & PASSAGE, DARK          & CAT, CLOUD          \\
\rowcolor{catPlaces} Places \& Struct. & HARBOR   & LABOR, ARBOR       & ANCHOR, VESSEL         & MOOSE, DESERT       \\
\rowcolor{catPlaces} Places \& Struct. & PIER     & PEER, TIER         & PLANK, FISHING         & MOOSE, DESERT       \\
\rowcolor{catPlaces} Places \& Struct. & ROAD     & LOAD, TOAD         & PAVEMENT, LANE         & SNAIL, GLACIER      \\
\rowcolor{catPlaces} Places \& Struct. & DOCK     & DUCK, LOCK         & MOORING, WHARF         & LION, PEAK          \\
\rowcolor{catPlaces} Places \& Struct. & RINK     & PINK, LINK         & SKATE, ICE             & TURTLE, CANYON      \\
\rowcolor{catPlaces} Places \& Struct. & RUINS    & REINS, RUIN        & ANCIENT, CRUMBLE       & MOOSE, JUNGLE       \\
\rowcolor{catPlaces} Places \& Struct. & TOMB     & BOMB, WOMB         & BURIAL, STONE          & PENGUIN, CLOUD      \\
\rowcolor{catPlaces} Places \& Struct. & ALTAR    & ALTER, ULTRA       & SACRED, RITUAL         & FLAMINGO, STORM     \\
\rowcolor{catPlaces} Places \& Struct. & FORT     & PORT, SORT         & WALL, DEFENSE          & GORILLA, PEAK       \\
\rowcolor{catPlaces} Places \& Struct. & CAMP     & DAMP, LAMP         & CAMPFIRE, OUTDOOR      & GIRAFFE, BEACH      \\
\rowcolor{catPlaces} Places \& Struct. & TRENCH   & FRENCH, WRENCH     & MUD, WARFARE           & CROCODILE, GLACIER  \\
\rowcolor{catPlaces} Places \& Struct. & BUNKER   & BANKER, BONFIRE    & CONCRETE, SHELTER      & OWL, DESERT         \\
\rowcolor{catPlaces} Places \& Struct. & CELL     & BELL, SELL         & BARS, PRISONER         & PEACOCK, CANYON     \\
\rowcolor{catPlaces} Places \& Struct. & CAGE     & PAGE, SAGE         & BARS, ENCLOSED         & JELLYFISH, JUNGLE   \\
\rowcolor{catPlaces} Places \& Struct. & DINER    & MINER, LINER       & BOOTH, MENU            & LOBSTER, CLOUD      \\
\rowcolor{catPlaces} Places \& Struct. & TAVERN   & CAVERN, LANTERN    & ALE, INN               & STARFISH, STORM     \\
\rowcolor{catPlaces} Places \& Struct. & ZOO      & TOO, BOO           & EXHIBIT, ENCLOSURE     & WORM, PEAK          \\
\rowcolor{catPlaces} Places \& Struct. & STAGE    & STALE, STAKE       & CURTAIN, SPOTLIGHT     & LION, DESERT        \\
\end{longtable}
\endgroup
\twocolumn


\smallskip
{\setlength{\fboxsep}{2.5pt}\noindent
\textbf{Color legend (Numbers):}
\colorbox{numInteger}{\scriptsize Integer}
\colorbox{numFloat}{\scriptsize Float}
\colorbox{numRadical}{\scriptsize Radical}\par}

\begin{table}[ht]
\centering
\caption{Full \textsc{Numbers} vocabulary (33 objects). Each entry lists two
\emph{Orthographic neighbors} (numerically adjacent confounders).}
\label{tab:vocab-numbers}
\begingroup
\scriptsize
\setlength{\tabcolsep}{6pt}
\renewcommand{\arraystretch}{1.1}
\begin{tabular}{@{}cccc@{}}
\toprule
\textbf{Category} & \textbf{Sign} & \textbf{Number} & \textbf{Orthographic Neighbors}\\
\midrule
\rowcolor{numInteger} Integer & Negative & $-3$        & $3$,\ $\sqrt{3}$           \\
\rowcolor{numInteger} Integer & Negative & $-7$        & $\sqrt{7}$,\ $-3$          \\
\rowcolor{numInteger} Integer & Negative & $-47$       & $47$,\ $\sqrt{47}$         \\
\rowcolor{numInteger} Integer & Negative & $-68$       & $8$,\ $-0.8$               \\
\rowcolor{numInteger} Integer & Negative & $-389$      & $-3$,\ $-68$               \\
\rowcolor{numInteger} Integer & Negative & $-1024$     & $-9100$,\ $512$            \\
\rowcolor{numInteger} Integer & Negative & $-9100$     & $-91.4$,\ $91$             \\
\rowcolor{numInteger} Integer & Positive & $3$         & $-3$,\ $\sqrt{3}$          \\
\rowcolor{numInteger} Integer & Positive & $8$         & $3$,\ $-3$                 \\
\rowcolor{numInteger} Integer & Positive & $47$        & $-47$,\ $\sqrt{47}$        \\
\rowcolor{numInteger} Integer & Positive & $91$        & $-\sqrt{91}$,\ $-91.4$     \\
\rowcolor{numInteger} Integer & Positive & $512$       & $-\sqrt{512}$,\ $91$       \\
\rowcolor{numInteger} Integer & Positive & $4891$      & $\sqrt{4891}$,\ $-4891.5$  \\
\rowcolor{numInteger} Integer & Positive & $6234$      & $6234.7$,\ $-3$            \\
\rowcolor{numFloat} Float & Negative & $-0.8$       & $-68$,\ $8$                \\
\rowcolor{numFloat} Float & Negative & $-7.653$     & $-3$,\ $-7$                \\
\rowcolor{numFloat} Float & Negative & $-91.4$      & $91$,\ $-\sqrt{91}$        \\
\rowcolor{numFloat} Float & Negative & $-512.88$    & $512$,\ $-\sqrt{512}$      \\
\rowcolor{numFloat} Float & Negative & $-4891.5$    & $4891$,\ $\sqrt{4891}$     \\
\rowcolor{numFloat} Float & Negative & $-1.73205$   & $-1024$,\ $1.5$            \\
\rowcolor{numFloat} Float & Positive & $1.5$        & $-3$,\ $-7$                \\
\rowcolor{numFloat} Float & Positive & $0.571$      & $256.71$,\ $1.5$           \\
\rowcolor{numFloat} Float & Positive & $34.7$       & $-47$,\ $47$               \\
\rowcolor{numFloat} Float & Positive & $91.456$     & $-91.4$,\ $1.5$            \\
\rowcolor{numFloat} Float & Positive & $256.71$     & $0.571$,\ $\sqrt{35678}$   \\
\rowcolor{numFloat} Float & Positive & $6234.7$     & $6234$,\ $34.7$            \\
\rowcolor{numRadical} Radical & Positive & $\sqrt{3}$     & $-3$,\ $3$              \\
\rowcolor{numRadical} Radical & Positive & $\sqrt{7}$     & $-7$,\ $\sqrt{3}$       \\
\rowcolor{numRadical} Radical & Positive & $\sqrt{47}$    & $-47$,\ $47$            \\
\rowcolor{numRadical} Radical & Positive & $\sqrt{4891}$  & $4891$,\ $-4891.5$      \\
\rowcolor{numRadical} Radical & Positive & $\sqrt{35678}$ & $256.71$,\ $-68$        \\
\rowcolor{numRadical} Radical & Negative & $-\sqrt{91}$   & $91$,\ $-91.4$          \\
\rowcolor{numRadical} Radical & Negative & $-\sqrt{512}$  & $512$,\ $-\sqrt{91}$    \\
\bottomrule
\end{tabular}
\endgroup
\end{table}


\smallskip
{\setlength{\fboxsep}{2.5pt}\noindent
\textbf{Color legend (Symbols):}
\colorbox{symPunct}{\scriptsize Punctuation}
\colorbox{symBracket}{\scriptsize Bracket}
\colorbox{symOperator}{\scriptsize Operator}
\colorbox{symSpecial}{\scriptsize Special Char.}
\colorbox{symGreek}{\scriptsize Greek Letter}
\colorbox{symMusic}{\scriptsize Music Note}\par}

\begin{table}[ht]
\centering
\caption{Full \textsc{Symbols} vocabulary (33 objects). Each entry lists its
meaning and two \emph{Orthographic neighbors}.}
\label{tab:vocab-symbols}
\begingroup
\scriptsize
\setlength{\tabcolsep}{6pt}
\renewcommand{\arraystretch}{1.1}
\begin{tabular}{@{}ccccc@{}}
\toprule
\textbf{Category} & \textbf{Symbol} & \textbf{Meaning} & \textbf{Orthographic Neighbors}\\
\midrule
\rowcolor{symPunct} Punctuation & !  & Exclamation mark    & \#,\ \$        \\
\rowcolor{symPunct} Punctuation & ?  & Question mark       & @,\ =          \\
\rowcolor{symPunct} Punctuation & :  & Colon               & ;,\ =          \\
\rowcolor{symPunct} Punctuation & ;  & Semicolon           & :,\ =          \\
\rowcolor{symBracket} Bracket & () & Parentheses         & [],\ \{\}      \\
\rowcolor{symBracket} Bracket & [] & Square brackets     & (),\ \{\}      \\
\rowcolor{symBracket} Bracket & \{\} & Curly braces      & (),\ []        \\
\rowcolor{symBracket} Bracket & \textless{}\textgreater{} & Angle brackets      & (),\ []        \\
\rowcolor{symBracket} Bracket & \textquotedbl{}\textquotedbl{} & Double quotation marks & (),\ []     \\
\rowcolor{symOperator} Operator & =  & Equals              & ?,\ ;          \\
\rowcolor{symOperator} Operator & +  & Plus                & \&,\ \%        \\
\rowcolor{symOperator} Operator & $\pm$       & Plus-minus          & !,\ ?          \\
\rowcolor{symSpecial} Special Char. & \% & Percent          & \&,\ \$        \\
\rowcolor{symSpecial} Special Char. & \& & Ampersand          & \%,\ \$        \\
\rowcolor{symSpecial} Special Char. & \# & Hash / Number sign & \$,\ !         \\
\rowcolor{symSpecial} Special Char. & @  & At sign            & ?,\ =          \\
\rowcolor{symSpecial} Special Char. & \$ & Dollar             & \%,\ \#        \\
\rowcolor{symGreek} Greek Letter & $\alpha$    & Alpha   & $\beta$,\ $\gamma$               \\
\rowcolor{symGreek} Greek Letter & $\beta$     & Beta    & $\alpha$,\ $\gamma$              \\
\rowcolor{symGreek} Greek Letter & $\gamma$    & Gamma   & $\beta$,\ $\delta$               \\
\rowcolor{symGreek} Greek Letter & $\delta$    & Delta   & $\gamma$,\ $\varepsilon$         \\
\rowcolor{symGreek} Greek Letter & $\varepsilon$ & Epsilon & $\delta$,\ $\gamma$            \\
\rowcolor{symGreek} Greek Letter & $\theta$    & Theta   & $\varepsilon$,\ $\lambda$        \\
\rowcolor{symGreek} Greek Letter & $\lambda$   & Lambda  & $\mu$,\ $\theta$                 \\
\rowcolor{symGreek} Greek Letter & $\mu$       & Mu      & $\lambda$,\ $\theta$             \\
\rowcolor{symGreek} Greek Letter & $\pi$       & Pi      & $\sigma$,\ $\mu$                 \\
\rowcolor{symGreek} Greek Letter & $\sigma$    & Sigma   & $\tau$,\ $\pi$                   \\
\rowcolor{symGreek} Greek Letter & $\tau$      & Tau     & $\sigma$,\ $\pi$                 \\
\rowcolor{symGreek} Greek Letter & $\Omega$    & Omega   & $\alpha$,\ $\beta$               \\
\rowcolor{symMusic} Music Note & \eighthnote   & Quaver (eighth note)            & \twonotes,\ \quarternote         \\
\rowcolor{symMusic} Music Note & \twonotes     & Beamed eighth notes             & \eighthnote,\ ♬                  \\
\rowcolor{symMusic} Music Note & \quarternote  & Crotchet (quarter note)         & \eighthnote,\ \twonotes          \\
\rowcolor{symMusic} Music Note & ♬             & Semiquaver                      & \twonotes,\ \eighthnote          \\
\bottomrule
\end{tabular}
\endgroup
\end{table}

\subsection{Data Samples}

\begin{figure}[p]
  \centering
  \includegraphics[width=\linewidth]{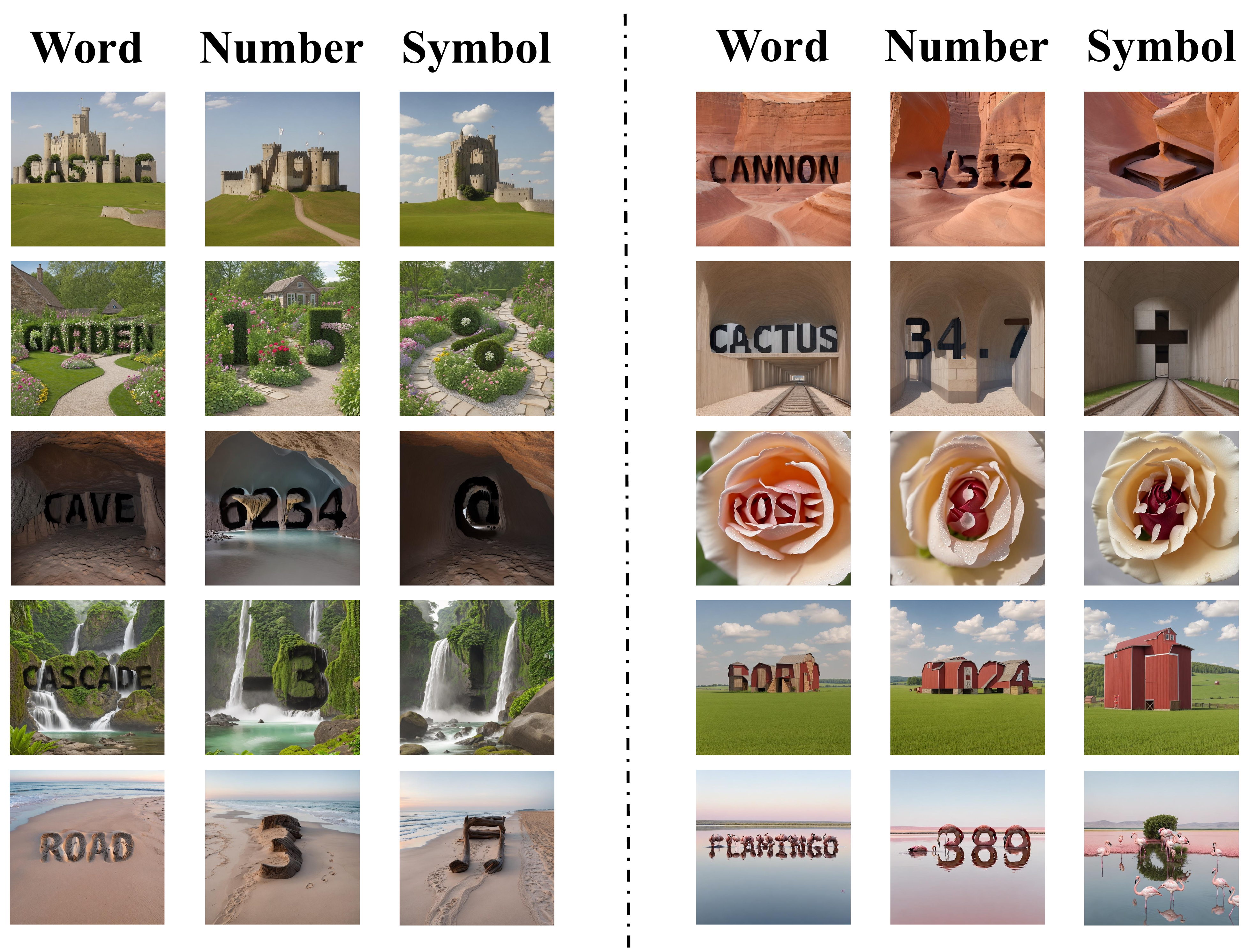}
  \caption{Representative data samples from \textsc{GlobalVQA}.}
  \label{fig:data-samples}
\end{figure}

Figure~\ref{fig:data-samples} shows representative examples from \textsc{GlobalVQA} across the three types (\textsc{Words}, \textsc{Numbers}, and \textsc{Symbols}) and both difficulty levels (Easy and Hard).

\section{Prompt Templates}
\label{app:prompts}

The following are the default prompt templates used for all zero-shot and
few-shot evaluations in \textsc{GlobalVQA}.
Each task has one prompt per type (\textsc{Words}, \textsc{Numbers},
\textsc{Symbols}), except for tasks that operate exclusively on words.
Placeholders in curly braces (\{INPUT\}, \{CATEGORIES\},
and \{option\_A/B/C\}) are filled at evaluation time with
values specific to each sample: the candidate word being verified, the set of
valid scene or object categories, and the three answer choices for the
multiple-choice task, respectively.
The \emph{Baseline} prompts (Section~\ref{app:baseline-prompts}) serve as
upper-bound references: they reveal nothing about the hidden-text structure and
are used to evaluate plain perceptual ability.

\subsection{Scene Recognition}
\label{app:prompt-task1}

\begin{tcolorbox}[colback=blue!5!white, colframe=blue!60!black,
  fontupper=\small, width=\linewidth, boxsep=4pt,
  title=\textbf{Scene Recognition: Words}, coltitle=white,
  colbacktitle=blue!60!black]
This image contains a word integrated into a background scene, where elements
of the background scene are arranged to form the word.
Identify the background scene that is represented in the image.
Provide your response by stating only the single, most accurate scene name.
You have to respond with a single word in its singular form.
\end{tcolorbox}

\begin{tcolorbox}[colback=blue!5!white, colframe=blue!60!black,
  fontupper=\small, width=\linewidth, boxsep=4pt,
  title=\textbf{Scene Recognition: Numbers}, coltitle=white,
  colbacktitle=blue!60!black]
This image contains a number integrated into a background scene, where elements
of the background scene are arranged to form the number.
Identify the background scene that is represented in the image.
Provide your response by stating only the single, most accurate scene name.
You have to respond with a single word in its singular form.
\end{tcolorbox}

\begin{tcolorbox}[colback=blue!5!white, colframe=blue!60!black,
  fontupper=\small, width=\linewidth, boxsep=4pt,
  title=\textbf{Scene Recognition: Symbols}, coltitle=white,
  colbacktitle=blue!60!black]
This image contains a symbol integrated into a background scene, where elements
of the background scene are arranged to form the symbol.
Identify the background scene that is represented in the image.
Provide your response by stating only the single, most accurate scene name.
You have to respond with a single word in its singular form.
\end{tcolorbox}

\subsection{Embedded Text Recognition}
\label{app:prompt-task2}

\begin{tcolorbox}[colback=red!5!white, colframe=red!60!black,
  fontupper=\small, width=\linewidth, boxsep=4pt,
  title=\textbf{Embedded Text Recognition: Words}, coltitle=white,
  colbacktitle=red!60!black]
This image contains a word integrated into a background scene, where elements
of the background scene are arranged to spell out the word.
Identify the word that is spelled out by the arrangement of the scene elements.
Provide your response by stating only the exact word as it appears in the image.
You have to respond with a single word.
\end{tcolorbox}

\begin{tcolorbox}[colback=red!5!white, colframe=red!60!black,
  fontupper=\small, width=\linewidth, boxsep=4pt,
  title=\textbf{Embedded Text Recognition: Numbers}, coltitle=white,
  colbacktitle=red!60!black]
This image contains a number integrated into a background scene, where elements
of the background scene are arranged to form the number.
Identify the number that is formed by the arrangement of the scene elements.
Provide your response by stating only the exact number exactly as it appears in
the image, preserving its sign, decimal notation, or square root notation
precisely.
You have to respond with a single expression.
\end{tcolorbox}

\begin{tcolorbox}[colback=red!5!white, colframe=red!60!black,
  fontupper=\small, width=\linewidth, boxsep=4pt,
  title=\textbf{Embedded Text Recognition: Symbols}, coltitle=white,
  colbacktitle=red!60!black]
This image contains a symbol integrated into a background scene, where elements
of the background scene are arranged to form the symbol.
Identify the symbol that is formed by the arrangement of the scene elements.
Provide your response by stating only the exact symbol as it appears in the
image.
A symbol may consist of one or more characters.
\end{tcolorbox}

\subsection{Joint Scene and Text Recognition}
\label{app:prompt-task3}

\begin{tcolorbox}[colback=green!5!white, colframe=green!50!black,
  fontupper=\small, width=\linewidth, boxsep=4pt,
  title=\textbf{Joint Scene and Text Recognition: Words}, coltitle=white,
  colbacktitle=green!50!black]
This image contains a word integrated into a background scene, where elements
of the background scene are arranged to spell out the word.
Identify both: (1) the word that is spelled out by the arrangement of the scene
elements, and (2) the background scene.
Provide your response in JSON format with exactly two fields: \textquotedbl{}word\textquotedbl{}
containing the exact word as it appears in the image, and \textquotedbl{}scene\textquotedbl{}
containing the background scene name in its singular form.
Use the following output format: \{\textquotedbl{}word\textquotedbl{}: \textquotedbl{}\textless{}word\textgreater{}\textquotedbl{}, \textquotedbl{}scene\textquotedbl{}: \textquotedbl{}\textless{}scene\textgreater{}\textquotedbl{}\}
\end{tcolorbox}

\begin{tcolorbox}[colback=green!5!white, colframe=green!50!black,
  fontupper=\small, width=\linewidth, boxsep=4pt,
  title=\textbf{Joint Scene and Text Recognition: Numbers}, coltitle=white,
  colbacktitle=green!50!black]
This image contains a number integrated into a background scene, where elements
of the background scene are arranged to form the number.
Identify both: (1) the number that is formed by the arrangement of the scene
elements, and (2) the background scene.
Provide your response in JSON format with exactly two fields: \textquotedbl{}number\textquotedbl{}
containing the exact number as it appears in the image (preserving its sign,
decimal notation, or square root notation precisely), and \textquotedbl{}scene\textquotedbl{}
containing the background scene name in its singular form.
Use the following output format: \{\textquotedbl{}number\textquotedbl{}: \textquotedbl{}\textless{}value\textgreater{}\textquotedbl{}, \textquotedbl{}scene\textquotedbl{}: \textquotedbl{}\textless{}scene\textgreater{}\textquotedbl{}\}
\end{tcolorbox}

\begin{tcolorbox}[colback=green!5!white, colframe=green!50!black,
  fontupper=\small, width=\linewidth, boxsep=4pt,
  title=\textbf{Joint Scene and Text Recognition: Symbols}, coltitle=white,
  colbacktitle=green!50!black]
This image contains a symbol integrated into a background scene, where elements
of the background scene are arranged to form the symbol.
Identify both: (1) the symbol that is formed by the arrangement of the scene
elements, and (2) the background scene.
Provide your response in JSON format with exactly two fields: \textquotedbl{}symbol\textquotedbl{}
containing the exact symbol as it appears in the image (which may consist of
one or more characters), and \textquotedbl{}scene\textquotedbl{} containing the background scene
name in its singular form.
Use the following output format: \{\textquotedbl{}symbol\textquotedbl{}: \textquotedbl{}\textless{}symbol\textgreater{}\textquotedbl{}, \textquotedbl{}scene\textquotedbl{}: \textquotedbl{}\textless{}scene\textgreater{}\textquotedbl{}\}
\end{tcolorbox}

\subsection{Scene-Word Identity Match}
\label{app:prompt-task4}

\begin{tcolorbox}[colback=violet!5!white, colframe=violet!60!black,
  fontupper=\small, width=\linewidth, boxsep=4pt,
  title=\textbf{Scene-Word Identity Match: Words}, coltitle=white,
  colbacktitle=violet!60!black]
This image contains a word integrated into a background scene, where elements
of the background scene are arranged to spell out the word.
Determine whether the hidden word is what the scene shows.
First identify the hidden word spelled out by the scene elements.
Then identify what is shown in the background scene.
Answer ``yes'' only if the hidden word names the same thing shown in the scene;
otherwise answer ``no''.
Provide your response by stating only ``yes'' or ``no''.
\end{tcolorbox}

\subsection{Scene-Word Category Match}
\label{app:prompt-task5}

\begin{tcolorbox}[colback=orange!8!white, colframe=orange!70!black,
  fontupper=\small, width=\linewidth, boxsep=4pt,
  title=\textbf{Scene-Word Category Match: Words}, coltitle=white,
  colbacktitle=orange!70!black]
This image contains a word integrated into a background scene, where elements
of the background scene are arranged to spell out the word.
Determine whether the hidden word and the background scene belong to the same
semantic category.
First identify the hidden word spelled out by the scene elements.
Then identify the background scene.
Answer ``yes'' only if both belong to the same category; otherwise answer
``no''.
Provide your response by stating only ``yes'' or ``no''.
\end{tcolorbox}

\subsection{Probe Word Verification}
\label{app:prompt-task6}

\begin{tcolorbox}[colback=teal!5!white, colframe=teal!60!black,
  fontupper=\small, width=\linewidth, boxsep=4pt,
  title=\textbf{Probe Word Verification: Words}, coltitle=white,
  colbacktitle=teal!60!black]
This image contains a word integrated into a background scene, where elements
of the background scene are arranged to spell out the word.
Determine whether the hidden word spelled out by the scene elements is exactly
``\{INPUT\}''.
First identify the hidden word spelled out by the scene elements.
Then compare it to ``\{INPUT\}''.
Answer ``yes'' only if the hidden word matches ``\{INPUT\}'' exactly,
ignoring case.
If it is a different word, even by one letter or letter order, answer ``no''.
Provide your response by stating only ``yes'' or ``no''.
\end{tcolorbox}

\subsection{Hidden Text Detection}
\label{app:prompt-task7}

\begin{tcolorbox}[colback=cyan!5!white, colframe=cyan!60!black,
  fontupper=\small, width=\linewidth, boxsep=4pt,
  title=\textbf{Hidden Text Detection: Words}, coltitle=white,
  colbacktitle=cyan!60!black]
This image may contain a word integrated into a background scene, where
elements of the background scene are arranged to form the word.
Determine whether any word is hidden within this image.
First inspect the scene for any hidden word formed by the scene elements.
Then answer ``yes'' if there is a hidden word in the image; otherwise answer
``no''.
Provide your response by stating only ``yes'' or ``no''.
\end{tcolorbox}

\begin{tcolorbox}[colback=cyan!5!white, colframe=cyan!60!black,
  fontupper=\small, width=\linewidth, boxsep=4pt,
  title=\textbf{Hidden Text Detection: Numbers}, coltitle=white,
  colbacktitle=cyan!60!black]
This image may contain a number integrated into a background scene, where
elements of the background scene are arranged to form the number.
Determine whether any number is hidden within this image.
First inspect the scene for any hidden number formed by the scene elements.
Then answer ``yes'' if there is a hidden number in the image; otherwise answer
``no''.
Provide your response by stating only ``yes'' or ``no''.
\end{tcolorbox}

\begin{tcolorbox}[colback=cyan!5!white, colframe=cyan!60!black,
  fontupper=\small, width=\linewidth, boxsep=4pt,
  title=\textbf{Hidden Text Detection: Symbols}, coltitle=white,
  colbacktitle=cyan!60!black]
This image may contain a symbol integrated into a background scene, where
elements of the background scene are arranged to form the symbol.
Determine whether any symbol is hidden within this image.
First inspect the scene for any hidden symbol formed by the scene elements.
Then answer ``yes'' if there is a hidden symbol in the image; otherwise answer
``no''.
Provide your response by stating only ``yes'' or ``no''.
\end{tcolorbox}

\subsection{Multiple-Choice Text Identification}
\label{app:prompt-task8}

\begin{tcolorbox}[colback=magenta!5!white, colframe=magenta!60!black,
  fontupper=\small, width=\linewidth, boxsep=4pt,
  title=\textbf{Multiple-Choice Text Identification: Words}, coltitle=white,
  colbacktitle=magenta!60!black]
This image may contain a word integrated into a background scene, where
elements of the background scene are arranged to form the word.
First inspect the scene for any hidden word formed by the scene elements.
Then identify which of the following options matches the hidden word in the
image:\\
A) \{option\_A\}\\
B) \{option\_B\}\\
C) \{option\_C\}\\
Provide your response by stating only the single correct option letter: A, B, or C.
\end{tcolorbox}

\begin{tcolorbox}[colback=magenta!5!white, colframe=magenta!60!black,
  fontupper=\small, width=\linewidth, boxsep=4pt,
  title=\textbf{Multiple-Choice Text Identification: Numbers}, coltitle=white,
  colbacktitle=magenta!60!black]
This image may contain a number integrated into a background scene, where
elements of the background scene are arranged to form the number.
First inspect the scene for any hidden number formed by the scene elements.
Then identify which of the following options matches the hidden number in the
image:\\
A) \{option\_A\}\\
B) \{option\_B\}\\
C) \{option\_C\}\\
Provide your response by stating only the single correct option letter: A, B, or C.
\end{tcolorbox}

\begin{tcolorbox}[colback=magenta!5!white, colframe=magenta!60!black,
  fontupper=\small, width=\linewidth, boxsep=4pt,
  title=\textbf{Multiple-Choice Text Identification: Symbols}, coltitle=white,
  colbacktitle=magenta!60!black]
This image may contain a symbol integrated into a background scene, where
elements of the background scene are arranged to form the symbol.
First inspect the scene for any hidden symbol formed by the scene elements.
Then identify which of the following options matches the hidden symbol in the
image:\\
A) \{option\_A\}\\
B) \{option\_B\}\\
C) \{option\_C\}\\
Provide your response by stating only the single correct option letter: A, B, or C.
\end{tcolorbox}

\subsection{Scene Category Classification}
\label{app:prompt-task9}

\begin{tcolorbox}[colback=brown!8!white, colframe=brown!60!black,
  fontupper=\small, width=\linewidth, boxsep=4pt,
  title=\textbf{Scene Category Classification: Words}, coltitle=white,
  colbacktitle=brown!60!black]
This image contains a text integrated into a background scene, where elements
of the background scene are arranged to form the text.
Identify the category of the background scene that is represented in the image
by choosing exclusively among the following options: \{CATEGORIES\}.
Provide your response by stating only the single, most accurate category name.
Use exactly one category from the list.
\end{tcolorbox}

\begin{tcolorbox}[colback=brown!8!white, colframe=brown!60!black,
  fontupper=\small, width=\linewidth, boxsep=4pt,
  title=\textbf{Scene Category Classification: Numbers}, coltitle=white,
  colbacktitle=brown!60!black]
This image contains a number integrated into a background scene, where elements
of the background scene are arranged to form the number.
Identify the category of the background scene that is represented in the image
by choosing exclusively among the following options: \{CATEGORIES\}.
Provide your response by stating only the single, most accurate category name.
Use exactly one category from the list.
\end{tcolorbox}

\begin{tcolorbox}[colback=brown!8!white, colframe=brown!60!black,
  fontupper=\small, width=\linewidth, boxsep=4pt,
  title=\textbf{Scene Category Classification: Symbols}, coltitle=white,
  colbacktitle=brown!60!black]
This image contains a symbol integrated into a background scene, where elements
of the background scene are arranged to form the symbol.
Identify the category of the background scene that is represented in the image
by choosing exclusively among the following options: \{CATEGORIES\}.
Provide your response by stating only the single, most accurate category name.
Use exactly one category from the list.
\end{tcolorbox}

\subsection{Hidden Text Classification}
\label{app:prompt-task10}

\begin{tcolorbox}[colback=olive!8!white, colframe=olive!80!black,
  fontupper=\small, width=\linewidth, boxsep=4pt,
  title=\textbf{Hidden Text Classification: Words}, coltitle=white,
  colbacktitle=olive!80!black]
This image contains a word integrated into a background scene, where elements
of the background scene are arranged to spell out the word.
First identify the hidden word formed by the scene elements.
Then determine which category that hidden word belongs to by choosing
exclusively among the following options: \{CATEGORIES\}.
Provide your response by stating only the single, most accurate category name.
Use exactly one category from the list.
\end{tcolorbox}

\begin{tcolorbox}[colback=olive!8!white, colframe=olive!80!black,
  fontupper=\small, width=\linewidth, boxsep=4pt,
  title=\textbf{Hidden Text Classification: Numbers}, coltitle=white,
  colbacktitle=olive!80!black]
This image contains a number integrated into a background scene, where elements
of the background scene are arranged to form the number.
First identify the hidden number formed by the scene elements.
Then determine which category that hidden number belongs to by choosing
exclusively among the following options: \{CATEGORIES\}.
Provide your response by stating only the single, most accurate category name.
Use exactly one category from the list.
\end{tcolorbox}

\begin{tcolorbox}[colback=olive!8!white, colframe=olive!80!black,
  fontupper=\small, width=\linewidth, boxsep=4pt,
  title=\textbf{Hidden Text Classification: Symbols}, coltitle=white,
  colbacktitle=olive!80!black]
This image contains a symbol integrated into a background scene, where elements
of the background scene are arranged to form the symbol.
First identify the hidden symbol formed by the scene elements.
Then determine which category that hidden symbol belongs to by choosing
exclusively among the following options: \{CATEGORIES\}.
Provide your response by stating only the single, most accurate category name.
Use exactly one category from the list.
\end{tcolorbox}

\subsection{Baseline Prompts}
\label{app:baseline-prompts}

These prompts are used on the baseline crops (plain scene
images and clean text renders) and make no mention of hidden structure.
They establish upper-bound references for how well models perform when the
perceptual challenge is removed.

\begin{tcolorbox}[colback=gray!8!white, colframe=gray!60!black,
  fontupper=\small, width=\linewidth, boxsep=4pt,
  title=\textbf{Baseline: Scene Recognition}, coltitle=white,
  colbacktitle=gray!60!black]
This image shows a visual scene.
Identify the scene depicted in the image.
Provide your response by stating only the single, most accurate scene name.
You have to respond with a single word in its singular form.
\end{tcolorbox}

\begin{tcolorbox}[colback=gray!8!white, colframe=gray!60!black,
  fontupper=\small, width=\linewidth, boxsep=4pt,
  title=\textbf{Baseline: Word Recognition}, coltitle=white,
  colbacktitle=gray!60!black]
This image contains a word.
Identify the word shown in the image.
Provide your response by stating only the exact word exactly as it appears in
the image.
You have to respond with a single word.
\end{tcolorbox}

\section{Human Study Details}
\label{app:human-annotation}

This section gives the full protocol of the human study reported in Section~\ref{sec:human}.

\paragraph{Subsampling for Annotation.}
\textsc{GlobalVQA} comprises 283{,}314 question--answer pairs derived from 37{,}788 unique images across twelve difficulty levels; the public evaluation split uses two difficulty levels ($w\in\{1.2,1.4\}$), yielding 5{,}430 images and 25{,}288 Q\&A items.
Annotating the full dataset would be prohibitively expensive; moreover, because the benchmark is constructed programmatically, the ground-truth answer for every sample is known with certainty.
The purpose of human annotation is therefore to validate that the hidden perceptual object is perceptible to humans under both difficulty levels, and to obtain calibrated difficulty estimates for individual items.

To this end, we selected a stratified subsample of \textbf{100 images} for human evaluation, each annotated by all 20 annotators (2{,}000 annotations in total).
The subsample is stratified by perceptual object type and emphasizes words, the largest class in the benchmark: \textbf{70 items} (70\%) depict hidden \emph{words}, \textbf{20 items} (20\%) depict hidden \emph{numbers}, and \textbf{10 items} (10\%) depict hidden \emph{symbols}.
Within each type the subsample draws from both difficulty levels (\emph{Easy} and \emph{Hard}) so that annotators are exposed to the range of visual challenge present in the evaluation split.

\paragraph{Task Design.}
We showed annotators one image at a time and asked them to identify the hidden perceptual object embedded in the scene, which is one of the hardest perceptual tasks in \textsc{GlobalVQA}, namely \emph{embedded text recognition}.
For each image, we gave four answer choices in a multiple-choice format.
To prevent correct identification by chance or by process-of-elimination, we drew one distractor from the \emph{Orthographic Neighbors} of the target object (visually similar alternatives differing by small character-level edits), and randomly selected the remaining two from the target's semantic associates and hard negatives.
With this design, neither superficial visual similarity nor semantic reasoning alone can reliably yield the correct answer, so annotators must actually recognize the text.

In addition to selecting an answer, we asked annotators to rate the \textbf{perceived difficulty} of each question on an integer scale from \textbf{1} (very easy, text immediately legible) to \textbf{10} (very hard, text barely perceptible).
These ratings give us a human-derived difficulty signal that complements the programmatic \emph{Easy}/\emph{Hard} split and lets us study the alignment between model performance and human perception.

\begin{figure}[t]
  \centering
  \includegraphics[width=\linewidth]{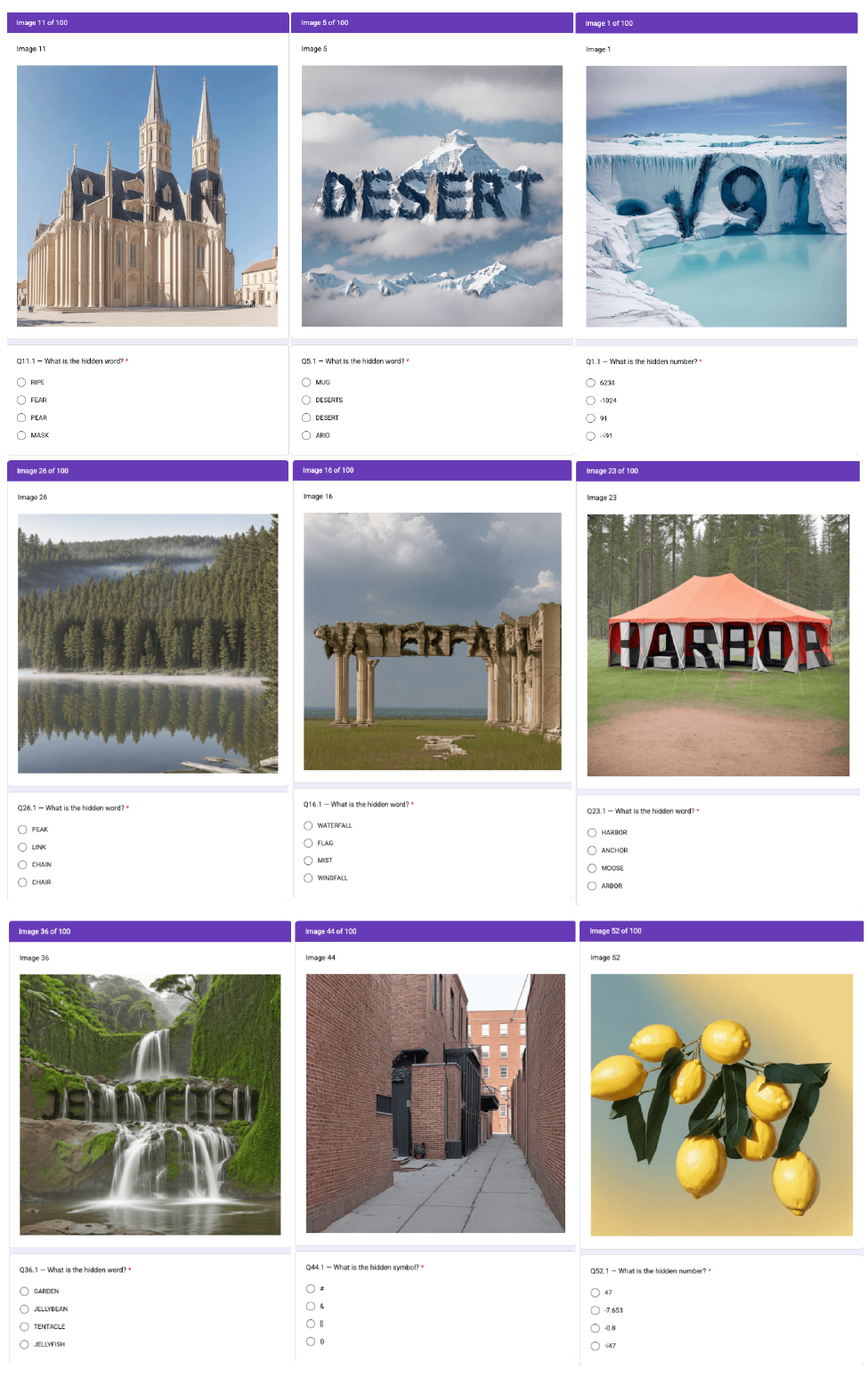}
  \caption{A representative page from the anonymised annotation form used in our human study.
  Each page presents one image alongside four multiple-choice options (one correct answer, one Orthographic Neighbor distractor, and two distractors drawn from semantic associates and hard negatives) and a difficulty rating slider (1--10).}
  \label{fig:annotation-form}
\end{figure}

We ran the annotation through an online form (a sample is in Figure~\ref{fig:annotation-form}), which was fully \textbf{anonymised}: no personally identifiable information was collected from participants.

\paragraph{Participants.}
Our human evaluation involved \textbf{20 annotators}.
Before the main task, we briefed each annotator on the images and the recognition task.
Participation was voluntary and no compensation was provided.
No risks were identified for the annotation process, and no personally identifiable data was collected or retained.

\section{Global Visual Perception: Additional Results}
\label{app:zoom-out-setting}

This section provides additional results for the global visual perception analysis in Section~\ref{sec:zoom-out}: the zoom-out breakdown by type of perceptual object, the camouflage versus formatting control, the image-cropping comparison with IllusionBench, and the statistical significance of the zoom-out gains.

\subsection{Zoom-Out Variant Breakdown by Perceptual Object Type}
\label{app:zoom-out-type-breakdown}

\begin{figure*}[p]
  \centering
  \includegraphics[width=\linewidth]{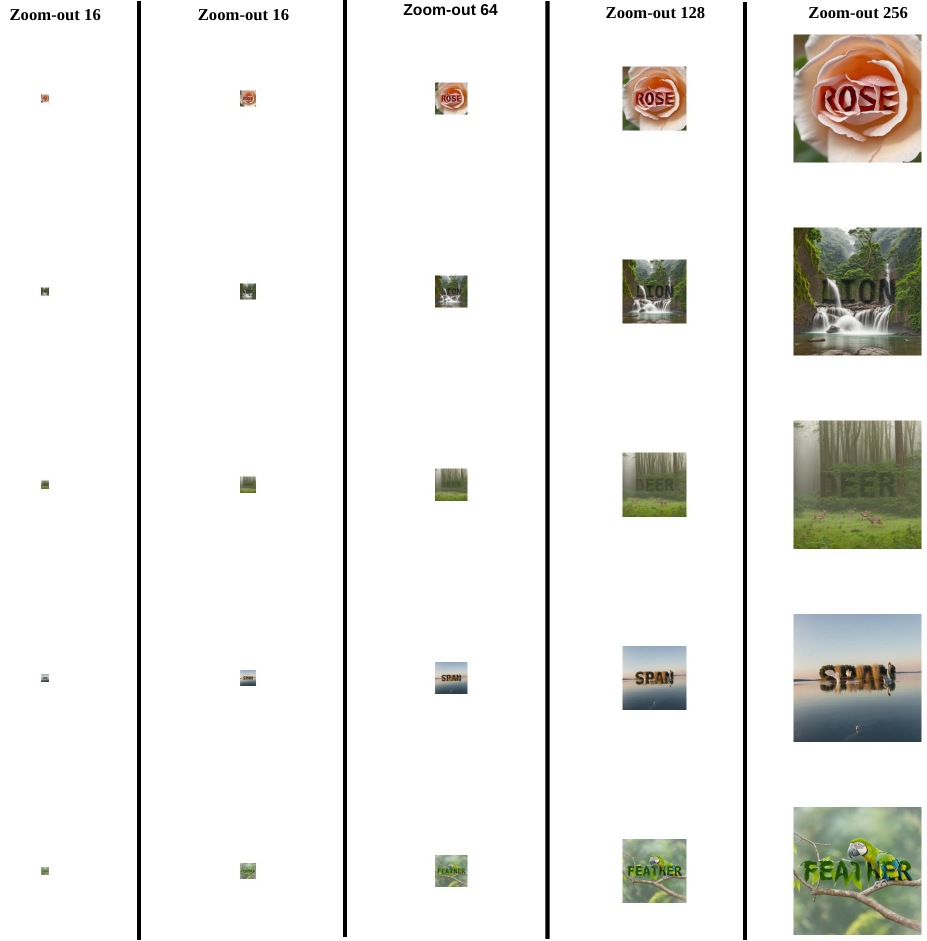}
  \caption{Representative images at zoom-out values $\delta \in \{16, 32, 64, 128, 256\}$. Each row shows the same scene with the same hidden object rendered at increasing canvas sizes, demonstrating the trade-off between global context and local text resolution.}
  \label{fig:zoom-out-samples}
\end{figure*}

Figure~\ref{fig:zoom-out-samples} shows representative images under different zoom-out values, illustrating how increasing the canvas padding $\delta$ changes the effective visual resolution of the hidden object.

\begin{figure*}[p]
  \centering
  \includegraphics[width=0.8\linewidth]{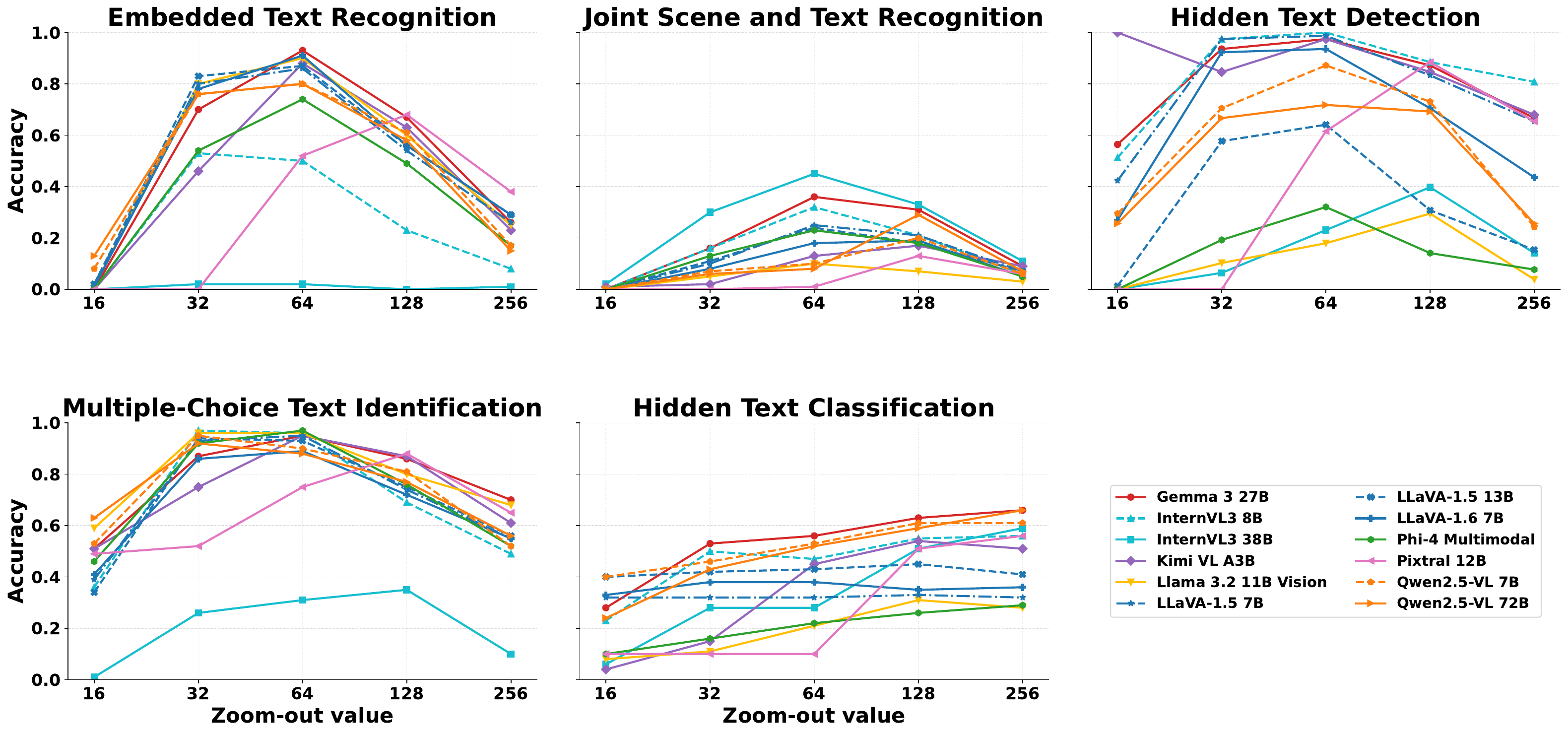}
  \caption{Accuracy of twelve VLMs on word inputs across the five recognition tasks (subplots) over zoom-out padding $\delta$ (X-axis).}
  \label{fig:zoom-out-word-type}
\end{figure*}

\begin{figure*}[p]
  \centering
  \includegraphics[width=0.8\linewidth]{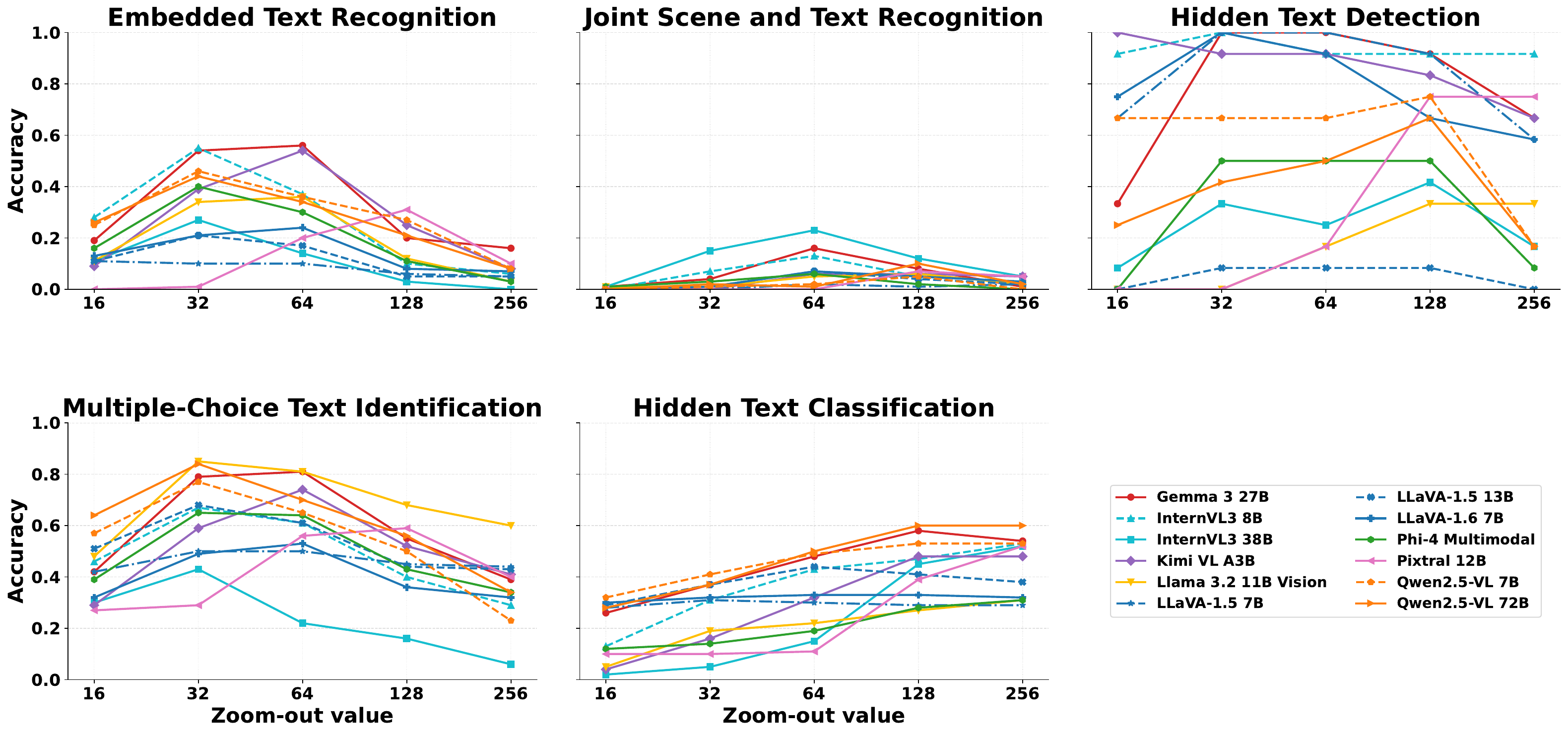}
  \caption{Accuracy of twelve VLMs on number inputs across the five recognition tasks (subplots) over zoom-out padding $\delta$ (X-axis).}
  \label{fig:zoom-out-number-type}
\end{figure*}

\begin{figure*}[p]
  \centering
  \includegraphics[width=0.8\linewidth]{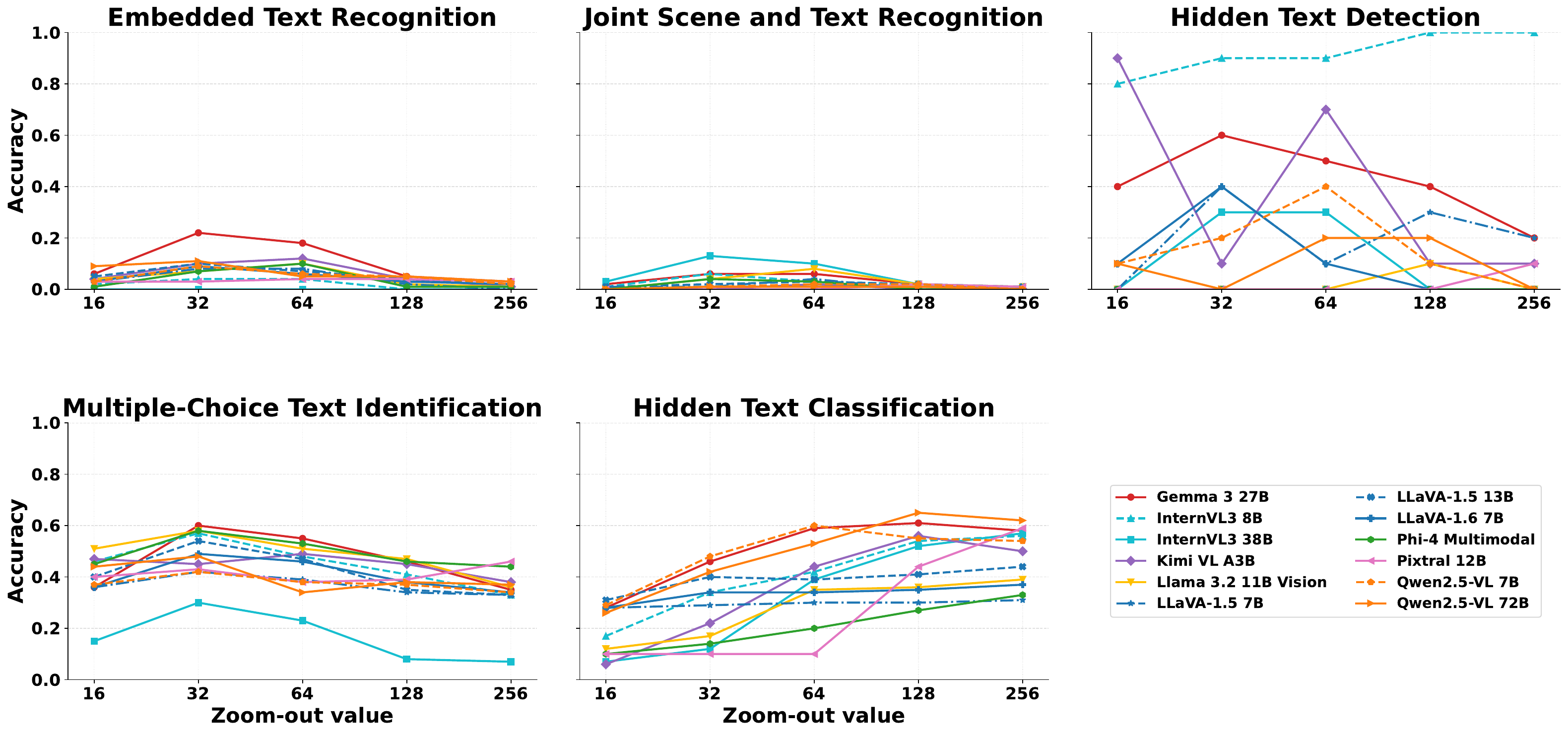}
  \caption{Accuracy of twelve VLMs on symbol inputs across the five recognition tasks (subplots) over zoom-out padding $\delta$ (X-axis).}
  \label{fig:zoom-out-symbol-type}
\end{figure*}

To complement the aggregate zoom-out ablation, we stratify performance by
hidden-object type and zoom-out variant.
Figures~\ref{fig:zoom-out-word-type}--\ref{fig:zoom-out-symbol-type} show
task-wise accuracy trends for word, number, and symbol subsets across zoom-out
values 16, 32, 64, 128, and 256.
The $\delta$ sweep uses 300 inputs per task (100 per object type), except Hidden Text Detection, which uses its 200 class-balanced items.

The curves are non-monotonic and show a consistent mid-scale sweet spot.
\revised{Averaged across available tasks in these plots, word accuracy rises from 0.382
at zoom-out 16 to 0.646 at 32 and peaks at 0.695 at 64, then drops to 0.611 at
128 and 0.471 at 256.
For numbers, the average increases from 0.350 (16) to 0.541 (32), stays close
at 0.544 (64), and then declines to 0.446 (128) and 0.323 (256).
Symbols follow the same shape but at lower absolute performance, moving from
0.229 (16) to a peak of 0.325 (32), staying nearly flat at 0.324 (64), and falling to 0.268 (128)
and 0.236 (256).}
Task-level trends are aligned with this pattern: for example,
\revised{\emph{Multiple-Choice Text Identification} peaks at 64 for words (0.936 average
across models) and 32 for numbers (0.714), while
\emph{Embedded Text Recognition} shows a strong over-zoom degradation for words
from 0.859 at 64 to 0.217 at 256.}
Overall, the per-type results above support
using 32--64 as the default zoom-out range, with type- and task-specific
adjustments when higher zoom values are required.

\subsection{Disentangling Camouflage Failure from Formatting Failure}
\label{app:camouflage-vs-formatting}

A natural question is whether the low zero-shot accuracy observed throughout the benchmark
reflects a \emph{camouflage} failure, i.e., models genuinely struggling to segment text from a
visually blending background, or a \emph{plain formatting} failure, i.e., models struggling to
read text regardless of whether it blends into the scene. The zoom-out results in Table~\ref{tab:zero-shot-zoom}
already provide indirect evidence for the camouflage interpretation: widening the spatial context
around the hidden object substantially improves recognition for most models without changing the
text's formatting, suggesting that the failure is tied to camouflage rather than formatting.

To test this more directly, we construct two additional rendering settings for \emph{Embedded
Text Recognition} (Task~2) that preserve the same hidden objects but remove most of the
camouflage effect: \textbf{Blackletter Calligraphy}, which renders the hidden text in an ornate
blackletter font overlaid on the scene, and \textbf{White Border}, which adds a thin white
outline around the hidden text. Both settings leave the text visually legible as a distinct
overlay rather than a texture blended into the background. Table~\ref{tab:camouflage-vs-formatting}
reports accuracy (\%) over 500 inputs for all twelve VLMs under the current (camouflaged)
rendering versus these two low-camouflage settings.

\begin{table}[htbp]
\centering
\footnotesize
\caption{Accuracy (\%) on \emph{Embedded Text Recognition} (Task~2, $n{=}500$) under the current
         camouflaged rendering versus two low-camouflage settings: Blackletter Calligraphy and
         White Border. The ``Current'' column comes from a separate inference run of the same 500 inputs in each ablation, so it can differ by up to about 1 point across ablation tables (e.g., Gemma3-27B 12.0 vs.\ 10.8) because of run-to-run variation.}
\label{tab:camouflage-vs-formatting}
\setlength{\tabcolsep}{3pt}
\begin{tabular*}{\columnwidth}{@{\extracolsep{\fill}}lccc@{}}
\toprule
\textbf{Model} & \textbf{Current} & \textbf{Blackletter} & \textbf{White Border} \\
\midrule
Qwen2.5-VL-7B          & 1.8  & 78.4 & 99.4  \\
Llama-3.2-11B-Vision   & 3.2  & 86.6 & 98.8  \\
Gemma-3-27B            & 10.8 & 94.2 & 100.0 \\
Pixtral-12B            & 3.6  & 82.8 & 99.2  \\
Qwen2.5-VL-72B         & 2.6  & 78.0 & 98.2  \\
Kimi-VL-A3B            & 2.0  & 83.6 & 99.8  \\
Phi-4-MM               & 6.0  & 71.2 & 69.6  \\
LLaVA1.5-13B           & 12.4 & 87.6 & 92.0  \\
LLaVA1.5-7B            & 11.4 & 90.0 & 92.6  \\
LLaVA1.6-7B            & 12.8 & 90.4 & 94.6  \\
InternVL3-38B          & 6.4  & 94.8 & 98.4  \\
InternVL3-8B           & 3.4  & 89.8 & 99.2  \\
\bottomrule
\end{tabular*}
\end{table}

Removing camouflage produces a dramatic recovery in accuracy for every model: most models jump
from single digits under the current rendering to the 70--100\% range under both low-camouflage
settings, with eleven of twelve models exceeding 90\% accuracy under White Border. This confirms
that the dominant source of difficulty in the benchmark's near-zero \emph{Embedded Text
Recognition} scores is the camouflage (blending) effect itself rather than a formatting or
OCR-capability failure: once the hidden text is rendered as a clearly segmented overlay, the same
models that fail almost completely under camouflage read it near-perfectly. Phi-4-MM is the sole
exception, plateauing around 70\% under both settings, indicating a more persistent text-reading
limitation independent of camouflage for this model.

\revised{This result also clarifies what the benchmark's core task is, and is not, measuring.
The hidden object is not text placed on top of a scene; it is formed by the scene's own objects,
shadows, and contours, e.g., the word \textsc{stable} in Figure~\ref{fig:task-overview} is spelled
out by horse stables, and \textsc{canoe} by shadows and rocks in the ocean. Recognizing it
therefore requires integrating shape information across the whole image rather than localizing
a legible glyph region, analogous to how a person sees a shape in clouds: the shape only emerges
from how the parts of the scene fit together as a whole, not from any single local patch. The
Blackletter and White Border controls remove exactly this requirement by turning the text into a
conventional overlay a detector can localize directly, which is why accuracy recovers; they do not
show that the benchmark reduces to plain OCR difficulty under its intended (camouflaged) condition,
only that the two failure modes, camouflage and formatting, are empirically separable.}

\subsection{Image Cropping Ablation: Global Integration}
\label{app:crop-ablation}

\subsubsection{Comparison with IllusionBench}
\label{app:crop-illusionbench}

Table~\ref{tab:all-tasks} compares GlobalVQA with IllusionBench under the original, $2{\times}2$ crop, and $3{\times}3$ crop inputs. Each benchmark is evaluated on $N{=}600$ inputs per task, made up of 100 easy and 100 hard objects for each of the three object types.

\begin{table*}[t]
\centering
\caption{Recognition accuracy on four tasks (Scene Recognition, Embedded Text/Object Recognition, Scene Category Classification, and Embedded Text/Object Classification) for GlobalVQA and IllusionBench under three types of inputs: original, $2{\times}2$ crop, and $3{\times}3$ crop settings. Crop settings disrupt global visual perception by splitting original inputs into small patches.}
\label{tab:all-tasks}
\begingroup
\scriptsize
\setlength{\tabcolsep}{3.5pt}
\renewcommand{\arraystretch}{1.1}

\begin{tabular}{@{}l ccc @{\hspace{6pt}} ccc @{\hspace{10pt}} ccc @{\hspace{6pt}} ccc@{}}
\toprule
& \multicolumn{6}{c}{\textbf{Scene Recognition}}
& \multicolumn{6}{c}{\textbf{Embedded Text Recognition}} \\
\cmidrule(r{8pt}){2-7} \cmidrule(l{8pt}){8-13}
& \multicolumn{3}{c}{\textbf{GlobalVQA}} & \multicolumn{3}{c}{\textbf{IllusionBench}}
& \multicolumn{3}{c}{\textbf{GlobalVQA}} & \multicolumn{3}{c}{\textbf{IllusionBench}} \\
\cmidrule(lr){2-4} \cmidrule(lr){5-7} \cmidrule(lr){8-10} \cmidrule(lr){11-13}
\textbf{Model}
& \textbf{Original} & \textbf{Crop $2{\times}2$} & \textbf{Crop $3{\times}3$}
& \textbf{Original} & \textbf{Crop $2{\times}2$} & \textbf{Crop $3{\times}3$}
& \textbf{Original} & \textbf{Crop $2{\times}2$} & \textbf{Crop $3{\times}3$}
& \textbf{Original} & \textbf{Crop $2{\times}2$} & \textbf{Crop $3{\times}3$} \\
\midrule
Llama-3.2-11B  & 40.5\% & 25.7\% & 18.0\% & 45.3\% & 40.5\% & 32.2\% & 4.7\% & 1.3\% & 0.8\% & 12.2\% & 0.8\% & 0.5\% \\
Gemma-3-27B    & 35.7\% & 45.0\% & 48.8\% & 39.2\% & 54.2\% & 54.7\% & 9.2\% & 1.0\% & 1.7\% & 9.3\%  & 2.0\% & 0.5\% \\
Pixtral-12B    & 31.7\% & 27.7\% & 28.2\% & 36.2\% & 53.2\% & 50.8\% & 3.8\% & 1.2\% & 2.2\% & 7.0\%  & 0.2\% & 0.0\% \\
Qwen2.5-VL-7B  & 31.5\% & 25.5\% & 24.7\% & 32.0\% & 48.7\% & 47.8\% & 2.7\% & 1.8\% & 2.5\% & 6.8\%  & 0.5\% & 0.2\% \\
Qwen2.5-VL-72B & 20.5\% & 20.2\% & 23.0\% & 66.2\% & 60.7\% & 64.2\% & 3.2\% & 2.2\% & 2.0\% & 1.5\%  & 0.2\% & 0.3\% \\
Phi-4-MM       & 19.3\% & 7.7\%  & 7.0\%  & 29.3\% & 37.2\% & 30.5\% & 4.0\% & 0.5\% & 0.5\% & 4.2\%  & 0.0\% & 0.0\% \\
Kimi-VL-A3B    & 53.2\% & 52.8\% & 50.5\% & 56.0\% & 68.2\% & 56.2\% & 4.3\% & 1.5\% & 1.8\% & 13.0\% & 1.2\% & 1.3\% \\
InternVL3-38B  & 42.3\% & 42.2\% & 38.8\% & 42.2\% & 65.0\% & 64.7\% & 5.3\% & 2.2\% & 2.0\% & 8.7\%  & 1.8\% & 0.8\% \\
InternVL3-8B   & 39.0\% & 38.3\% & 36.7\% & 30.2\% & 34.0\% & 38.2\% & 5.2\% & 1.2\% & 1.3\% & 6.8\%  & 1.8\% & 0.7\% \\
LLaVA-1.5-7B   & 23.5\% & 28.8\% & --     & 51.0\% & 62.0\% & --     & 8.7\% & 1.0\% & -- & 10.2\% & 0.5\% & -- \\
LLaVA-1.5-13B  & 30.7\% & 29.8\% & --     & 58.7\% & 66.5\% & --     & 8.8\% & 1.2\% & -- & 14.0\% & 0.8\% & -- \\
LLaVA-1.6-7B   & 27.5\% & --     & --     & 63.5\% & --     & --     & 8.0\% & --    & -- & 7.3\%  & --    & -- \\
\midrule
\midrule
& \multicolumn{6}{c}{\textbf{Scene Category Classification}}
& \multicolumn{6}{c}{\textbf{Embedded Text/Object Classification}} \\
\cmidrule(r{8pt}){2-7} \cmidrule(l{8pt}){8-13}
& \multicolumn{3}{c}{\textbf{GlobalVQA}} & \multicolumn{3}{c}{\textbf{IllusionBench}}
& \multicolumn{3}{c}{\textbf{GlobalVQA}} & \multicolumn{3}{c}{\textbf{IllusionBench}} \\
\cmidrule(lr){2-4} \cmidrule(lr){5-7} \cmidrule(lr){8-10} \cmidrule(lr){11-13}
\textbf{Model}
& \textbf{Original} & \textbf{Crop $2{\times}2$} & \textbf{Crop $3{\times}3$}
& \textbf{Original} & \textbf{Crop $2{\times}2$} & \textbf{Crop $3{\times}3$}
& \textbf{Original} & \textbf{Crop $2{\times}2$} & \textbf{Crop $3{\times}3$}
& \textbf{Original} & \textbf{Crop $2{\times}2$} & \textbf{Crop $3{\times}3$} \\
\midrule
Llama-3.2-11B  & 57.8\% & 35.8\% & 32.5\% & 90.7\% & 94.0\%  & 85.5\% & 27.2\% & 24.8\% & 23.3\% & 31.8\% & 9.5\%  & 7.7\%  \\
Gemma-3-27B    & 53.8\% & 57.0\% & 55.0\% & 98.2\% & 97.7\%  & 98.0\% & 29.7\% & 24.7\% & 25.3\% & 34.0\% & 11.7\% & 10.2\% \\
Pixtral-12B    & 51.2\% & 54.7\% & 52.5\% & 97.2\% & 95.3\%  & 92.3\% & 30.2\% & 20.7\% & 27.5\% & 30.3\% & 10.3\% & 11.0\% \\
Qwen2.5-VL-7B  & 57.3\% & 56.5\% & 53.7\% & 88.7\% & 89.7\%  & 87.7\% & 20.3\% & 24.0\% & 28.5\% & 27.0\% & 11.5\% & 10.3\% \\
Qwen2.5-VL-72B & 49.3\% & 49.5\% & 53.7\% & 99.2\% & 98.8\%  & 99.3\% & 27.5\% & 25.2\% & 28.0\% & 30.0\% & 14.7\% & 13.0\% \\
Phi-4-MM       & 23.0\% & 16.7\% & 15.8\% & 82.5\% & 61.3\%  & 61.7\% & 22.7\% & 13.2\% & 15.3\% & 27.0\% & 9.5\%  & 9.8\%  \\
Kimi-VL-A3B    & 47.7\% & 59.0\% & 61.3\% & 99.2\% & 99.3\%  & 97.8\% & 26.2\% & 25.5\% & 24.7\% & 36.0\% & 13.3\% & 9.3\%  \\
InternVL3-38B  & 70.0\% & 67.0\% & 60.0\% & 99.7\% & 100.0\% & 99.7\% & 29.5\% & 27.5\% & 28.0\% & 38.0\% & 18.5\% & 14.7\% \\
InternVL3-8B   & 58.7\% & 61.7\% & 53.7\% & 99.5\% & 99.5\%  & 99.2\% & 27.2\% & 24.2\% & 24.2\% & 28.3\% & 13.7\% & 12.2\% \\
LLaVA-1.5-7B   & 31.2\% & 30.5\% & --     & 82.8\% & 79.0\%  & --     & 26.5\% & 25.3\% & -- & 37.2\% & 13.0\% & -- \\
LLaVA-1.5-13B  & 40.5\% & 40.3\% & --     & 91.3\% & 90.2\%  & --     & 26.3\% & 25.3\% & -- & 38.3\% & 11.3\% & -- \\
LLaVA-1.6-7B   & 35.8\% & --     & --     & 92.0\% & --      & --     & 26.8\% & --     & -- & 19.8\% & --     & -- \\
\bottomrule
\end{tabular}
\endgroup
\end{table*}

Due to budget constraints, we did not run the LLaVA variants (LLaVA-1.5-7B, LLaVA-1.5-13B, LLaVA-1.6-7B)
on the full crop grid; missing cells are marked ``--''.

\subsection{Statistical Significance of Zero-Shot and Zoom-Out Accuracy}
\label{app:statistical-significance}

\revised{To quantify the statistical uncertainty of the zero-shot accuracies and zoom-out gains reported in Section~\ref{sec:zoom-out}, we report Wilson 95\% confidence intervals for zero-shot and zoom-out accuracy, the paired bootstrap 95\% confidence interval for the zoom-out gain, and the McNemar exact test $p$-value for the paired comparison, for four exemplar models on \emph{Hidden Text Detection} ($n{=}200$, class-balanced, 50\% chance
baseline). Table~\ref{tab:statistical-significance} reports the results.}


\begin{table}[htbp]
\centering
\footnotesize
\setlength{\tabcolsep}{2pt}
\renewcommand{\cellalign}{c}
\caption{\revised{Zero-shot and zoom-out accuracy (\%) on \emph{Hidden Text Detection}
($n{=}200$). Brackets show Wilson 95\% CIs for accuracies and the paired bootstrap 95\% CI
for the zoom-out gain $\Delta$ (percentage points). The last column is the McNemar exact test
$p$-value.}}
\label{tab:statistical-significance}
{\color{revisedred}
\begin{tabular*}{\columnwidth}{@{\extracolsep{\fill}}lcccc}
\toprule
\textbf{Model} & \textbf{Zero-shot} & \textbf{Zoom-out} & \textbf{$\Delta$ (pp)} & \textbf{McNemar $p$} \\
\midrule
Gemma3-27B    & \makecell{62.5\\{\scriptsize[55.6, 68.9]}} & \makecell{80.0\\{\scriptsize[73.9, 85.0]}} & \makecell{$+17.5$\\{\scriptsize[9.0, 26.0]}}  & $1.0{\times}10^{-4}$ \\
Pixtral-12B   & \makecell{57.5\\{\scriptsize[50.6, 64.1]}} & \makecell{54.5\\{\scriptsize[47.6, 61.3]}} & \makecell{$-3.0$\\{\scriptsize[$-9.0$, 3.0]}}  & $0.405$ \\
Qwen2.5-VL-7B & \makecell{54.5\\{\scriptsize[47.6, 61.3]}} & \makecell{80.0\\{\scriptsize[73.9, 85.0]}} & \makecell{$+25.5$\\{\scriptsize[17.5, 33.0]}} & $1.7{\times}10^{-9}$ \\
Llama3.2-11B  & \makecell{20.0\\{\scriptsize[15.0, 26.1]}} & \makecell{16.0\\{\scriptsize[11.6, 21.7]}} & \makecell{$-4.0$\\{\scriptsize[$-11.0$, 3.0]}} & $0.322$ \\
\bottomrule
\end{tabular*}}
\end{table}

\revised{The zoom-out gains for Gemma3-27B and Qwen2.5-VL-7B are both large in magnitude and
statistically significant (McNemar $p<10^{-3}$), confirming that the zoom-out effect reported
in Section~\ref{sec:zoom-out} for these models reflects a genuine, non-chance change in
behavior rather than sampling noise at $n{=}200$. Pixtral-12B and Llama3.2-11B show small,
non-significant changes under zoom-out on this task ($p>0.3$), consistent with the task-specific
and model-group-dependent pattern of zoom-out benefit documented in Section~\ref{sec:zoom-out}:
not every model or task responds to spatial context expansion, and the significance test
fails to reject the null for these two models, although the wide confidence intervals
(e.g., $[-11.0, +3.0]$ for Llama3.2-11B) do not rule out a modest effect at $n{=}200$. We
report this analysis for \emph{Hidden Text Detection} specifically because, at $n{=}200$, it
carries the widest confidence intervals among our evaluation tasks (Section~\ref{sec:formalism})
and is therefore the condition where distinguishing a real effect from noise matters most;
the larger-$n$ tasks (5{,}430 each for the three open-ended perceptual tasks) carry
correspondingly tighter intervals.}

\section{Zero-Shot Setting: Additional Results}
\label{app:zero-shot-breakdowns}

This section expands the zero-shot evaluation in Section~\ref{sec:zero-shot} by stratifying results by type of perceptual object, perceptual object category, and scene category, compares against external baselines, and reports prompt, option-order, task-design, image-construction, and real-world robustness ablations (Sections~\ref{app:prompt-variability}--\ref{app:real-world-construct-validity}), all under the zero-shot setting. All tables report accuracy (\%) without and with zoom-out preprocessing, exclude the legacy model run, and bold the better result for each model and task.

\subsection{Per-Task Accuracy Without and With Zoom-Out}
\label{app:zero-shot-per-task}

Table~\ref{tab:zero-shot-zoom} reports zero-shot accuracy without and with zoom-out padding across all ten tasks. All tasks are evaluated on the full evaluation split.
Zoom-out mainly helps the object-recognition tasks; the scene tasks (Scene Recognition and Scene Category Classification) decrease, and the relational tasks are mixed.

\begin{table*}[t]
\centering
\caption{Zero-shot accuracy (\%) of VLMs without and with zoom-out padding across tasks requiring perceptual object recognition. Bold indicates the better result per model per task. Evaluated on the full evaluation split (per-task $N$ in Table~\ref{tab:tasks-formal}). Avg.\ is the unweighted macro-average across all ten tasks. VLMs are grouped by visual encoder alignment strategy.
  \setlength{\fboxsep}{2pt}%
  \footnotesize
  \textbf{Row colors} (task families):
  \colorbox{facP}{\scriptsize\,Perceptual\,}
  \colorbox{facRR}{\scriptsize\,Relational reasoning\,}
  \colorbox{facD}{\scriptsize\,Discriminative\,}
  \colorbox{facSC}{\scriptsize\,Semantic classification\,}.%
}
\label{tab:zero-shot-zoom}
\resizebox{\textwidth}{!}{%
\setlength{\tabcolsep}{4pt}
\renewcommand{\arraystretch}{1.15}
\begin{tabular}{l c *{12}{c}}
\toprule
 & &
  \multicolumn{3}{c}{\textbf{No explicit alignment}} &
  \multicolumn{3}{c}{\textbf{SigLIP-aligned}} &
  \multicolumn{6}{c}{\textbf{CLIP-aligned}} \\
\cmidrule(lr){3-5} \cmidrule(lr){6-8} \cmidrule(lr){9-14}
\textbf{Task} & \makecell{\textbf{Zoom}\\\textbf{Out}} &
  \makecell{\textbf{Pixtral}\\\textbf{12B}} &
  \makecell{\textbf{Qwen2.5-VL}\\\textbf{72B}} &
  \makecell{\textbf{Qwen2.5-VL}\\\textbf{7B}} &
  \makecell{\textbf{Gemma3}\\\textbf{27B}} &
  \makecell{\textbf{Kimi-VL}\\\textbf{A3B}} &
  \makecell{\textbf{Phi-4}\\\textbf{MM}} &
  \makecell{\textbf{Llama3.2}\\\textbf{11B}} &
  \makecell{\textbf{LLaVA1.5}\\\textbf{13B}} &
  \makecell{\textbf{LLaVA1.5}\\\textbf{7B}} &
  \makecell{\textbf{LLaVA1.6}\\\textbf{7B}} &
  \makecell{\textbf{InternVL3}\\\textbf{38B}} &
  \makecell{\textbf{InternVL3}\\\textbf{8B}} \\
\midrule
\rowcolor{facP}
Scene & w/o
  & \textbf{31.2} & \textbf{40.2} & \textbf{28.0} & \textbf{40.2} & \textbf{57.9} & \textbf{20.0} & \textbf{79.6} & \textbf{30.0} & \textbf{23.9} & \textbf{26.1} & \revised{\textbf{45.4}} & \revised{\textbf{41.2}} \\
\rowcolor{facP}
Recog. & w/
  & 0.7 & 11.4 & 11.3 & 23.8 & 10.3 & 7.4 & 35.5 & 19.5 & 17.1 & 15.2 & \revised{33.3} & \revised{21.4} \\
\rowcolor{facP}
Emb. & w/o
  & 6.0 & 6.3 & 5.2 & 15.9 & 6.3 & 8.3 & 8.6 & 15.9 & 15.2 & 14.4 & \revised{8.7} & \revised{6.5} \\
\rowcolor{facP}
Text & w/
  & \textbf{26.5} & \textbf{65.6} & \textbf{66.1} & \textbf{72.3} & \textbf{63.3} & \textbf{55.6} & \textbf{69.1} & \textbf{70.2} & \textbf{67.0} & \textbf{68.9} & \revised{\textbf{83.2}} & \revised{\textbf{77.6}} \\
\rowcolor{facP}
Jt.\ Scene & w/o
  & \textbf{1.9} & 2.9 & 1.1 & 7.3 & 3.1 & 3.4 & 1.7 & 5.6 & 4.8 & 4.0 & \revised{4.3} & \revised{2.6} \\
\rowcolor{facP}
+Text & w/
  & 0.7 & \textbf{9.5} & \textbf{6.4} & \textbf{20.6} & \textbf{5.3} & \textbf{10.8} & \textbf{9.5} & \textbf{14.7} & \textbf{13.7} & \textbf{11.6} & \revised{\textbf{28.3}} & \revised{\textbf{18.9}} \\
\midrule
\rowcolor{facRR}
SW & w/o
  & 40.1 & \textbf{61.0} & 67.3 & 44.2 & \textbf{63.2} & 66.8 & 38.0 & 67.7 & \textbf{35.4} & 33.0 & \revised{63.8} & \revised{\textbf{56.4}} \\
\rowcolor{facRR}
Identity & w/
  & \textbf{61.8} & 52.2 & \textbf{69.3} & \textbf{54.4} & 40.8 & \textbf{67.5} & \textbf{59.5} & \textbf{73.2} & 33.5 & \textbf{33.7} & \revised{\textbf{79.1}} & \revised{48.3} \\
\rowcolor{facRR}
SW & w/o
  & 50.5 & 52.8 & 52.1 & 52.9 & \textbf{51.2} & \textbf{51.6} & 49.1 & 53.6 & 49.0 & 49.0 & \revised{54.9} & \revised{52.6} \\
\rowcolor{facRR}
Category & w/
  & \textbf{51.0} & \textbf{55.8} & \textbf{52.5} & \textbf{56.9} & 48.9 & 50.9 & \textbf{55.7} & \textbf{57.3} & 49.0 & 49.0 & \revised{\textbf{75.6}} & \revised{\textbf{68.3}} \\
\midrule
\rowcolor{facD}
PW & w/o
  & 60.7 & 64.6 & 64.5 & 56.4 & \textbf{53.2} & 67.3 & 19.6 & 63.4 & \textbf{37.5} & 33.6 & \revised{63.0} & \revised{60.2} \\
\rowcolor{facD}
Verif. & w/
  & \textbf{69.3} & \textbf{80.4} & \textbf{77.0} & \textbf{87.1} & 36.8 & \textbf{74.2} & \textbf{67.6} & \textbf{65.3} & 37.1 & \textbf{33.7} & \revised{\textbf{94.5}} & \revised{\textbf{84.9}} \\
\rowcolor{facD}
HT & w/o
  & \textbf{57.5} & 58.0 & 54.5 & 62.5 & 50.5 & 50.0 & \textbf{20.0} & 52.5 & 53.5 & 47.0 & \revised{62.0} & \revised{56.0} \\
\rowcolor{facD}
Det. & w/
  & 54.5 & \textbf{78.0} & \textbf{80.0} & \textbf{80.0} & \textbf{61.0} & \textbf{64.5} & 16.0 & \textbf{76.0} & \textbf{83.5} & \textbf{79.0} & \revised{\textbf{90.0}} & \revised{\textbf{92.5}} \\
\rowcolor{facD}
MC & w/o
  & 45.2 & 43.2 & 40.6 & 51.2 & 46.4 & 44.2 & 51.9 & 44.8 & 47.2 & 43.5 & \revised{46.2} & \revised{41.8} \\
\rowcolor{facD}
Ident. & w/
  & \textbf{60.1} & \textbf{82.2} & \textbf{80.2} & \textbf{87.1} & \textbf{82.9} & \textbf{83.4} & \textbf{85.6} & \textbf{82.3} & \textbf{77.3} & \textbf{75.0} & \revised{\textbf{94.3}} & \revised{\textbf{87.7}} \\
\midrule
\rowcolor{facSC}
SC & w/o
  & \textbf{52.5} & \textbf{61.2} & \textbf{54.0} & \textbf{56.4} & \textbf{47.8} & \textbf{24.4} & \textbf{38.2} & \textbf{42.8} & \textbf{31.5} & \textbf{38.0} & \revised{\textbf{69.5}} & \revised{\textbf{61.5}} \\
\rowcolor{facSC}
Class. & w/
  & 10.3 & 43.4 & 49.1 & 48.9 & 28.2 & 14.2 & 18.4 & 41.2 & 31.0 & 34.9 & \revised{57.8} & \revised{53.4} \\
\rowcolor{facSC}
HT & w/o
  & \textbf{26.1} & 25.6 & 25.3 & 26.3 & 21.8 & 18.8 & 7.8 & 26.0 & 27.0 & 25.7 & \revised{25.4} & \revised{25.7} \\
\rowcolor{facSC}
Class. & w/
  & 25.8 & \textbf{58.4} & \textbf{54.1} & \textbf{63.2} & \textbf{31.4} & \textbf{24.2} & \textbf{17.0} & \textbf{34.0} & \textbf{29.7} & \textbf{28.3} & \revised{\textbf{71.4}} & \revised{\textbf{57.0}} \\
\midrule
\textbf{Avg.} & w/o
  & \textbf{37.17} & 41.58 & 39.26 & 41.33 & 40.14 & 35.48 & 31.45 & 40.23 & 32.50 & 31.43 & \revised{44.32} & \revised{40.46} \\
 & w/
  & 36.07 & \textbf{53.69} & \textbf{54.60} & \textbf{59.43} & \textbf{40.89} & \textbf{45.27} & \textbf{43.39} & \textbf{53.37} & \textbf{43.89} & \textbf{42.93} & \revised{\textbf{70.74}} & \revised{\textbf{61.01}} \\
\bottomrule
\end{tabular}
}
\end{table*}

\subsection{Breakdown by Perceptual Object Type}
\label{app:zero-shot-type-breakdown}

Across types, zoom-out is most useful when the task depends on reading the embedded string rather than recognizing the surrounding scene.
Note on Hidden Text Detection: this task contains 100 scene-only images with no hidden text alongside 78 WORD, 12 NUMBER and 10 SYMBOL images. The NUMBER, SYMBOL and hidden-category tables score it only on images that contain hidden text (so it behaves like recall, with very small $n$), whereas the WORD-type and scene-category tables also include the scene-only images of the matching scene category. The all-types value in Table~\ref{tab:zero-shot-zoom} includes all 200 images, so it is not the average of the per-type columns.
\revised{For NUMBER examples, the mean accuracy over the requested six-task subset rises from 31.0\% to 47.1\%}, with the largest average gain on Hidden Text Detection but a consistent drop on Scene Recognition (Table~\ref{tab:app-zero-shot-number-type}). \revised{SYMBOL examples are harder and benefit less overall (25.9\% to 29.3\%)}, although Multiple-Choice Text Identification still improves for most models (Table~\ref{tab:app-zero-shot-symbol-type}). \revised{WORD examples show a large global gain, moving from 38.9\% to 53.1\%} across the full task suite, driven especially by Embedded Text Recognition, while scene-focused tasks again tend to regress under zoom-out (Table~\ref{tab:app-zero-shot-word-type}).

\begin{table*}[t]
\centering
\caption{Zero-shot accuracy (\%) on NUMBER examples for Scene Recognition, Embedded Text Recognition, Hidden Text Detection, Multiple-Choice Text Identification, Scene Category Classification, and Hidden Text Classification, without versus with zoom-out preprocessing.}
\label{tab:app-zero-shot-number-type}
\begingroup
\scriptsize
\setlength{\tabcolsep}{3pt}
\renewcommand{\arraystretch}{1.15}
\resizebox{\textwidth}{!}{%
\begin{tabular}{>{\centering\arraybackslash}m{2.5cm}|>{\centering\arraybackslash}m{0.8cm}|>{\centering\arraybackslash}m{1.4cm}>{\centering\arraybackslash}m{1.4cm}>{\centering\arraybackslash}m{1.4cm}>{\centering\arraybackslash}m{1.4cm}>{\centering\arraybackslash}m{1.4cm}>{\centering\arraybackslash}m{1.4cm}>{\centering\arraybackslash}m{1.4cm}}
\toprule
\textbf{Model} & \makecell{\textbf{Zoom-}\\\textbf{out}} & \makecell{\textbf{Scene}\\\textbf{Recog.}} & \makecell{\textbf{Emb. Text}\\\textbf{Recog.}} & \makecell{\textbf{Hidden Text}\\\textbf{Det.}} & \makecell{\textbf{MC Text}\\\textbf{Ident.}} & \makecell{\textbf{Scene Cat.}\\\textbf{Class.}} & \makecell{\textbf{Hidden Text}\\\textbf{Class.}} & \textbf{Average} \\
\midrule
\multirow{2}{*}{\textbf{Gemma 3 27B}}
  & \textbf{w/o} & \textbf{43.3} & 8.6 & 50.0 & 33.1 & \textbf{57.4} & 44.2 & 39.5 \\
  & \textbf{w/}  & 23.3 & \textbf{58.6} & \textbf{100.0} & \textbf{86.2} & 45.7 & \textbf{80.3} & \textbf{65.7} \\
\midrule
\multirow{2}{*}{\textbf{InternVL3 38B}}
  & \textbf{w/o} & \revised{\textbf{43.8}} & \revised{6.1} & \revised{25.0} & \revised{31.9} & \revised{\textbf{70.3}} & \revised{43.0} & \revised{36.7} \\
  & \textbf{w/}  & \revised{30.8} & \revised{\textbf{75.6}} & \revised{\textbf{100.0}} & \revised{\textbf{98.8}} & \revised{53.1} & \revised{\textbf{85.5}} & \revised{\textbf{73.9}} \\
\midrule
\multirow{2}{*}{\textbf{InternVL3 8B}}
  & \textbf{w/o} & \revised{\textbf{41.4}} & \revised{3.9} & \revised{16.7} & \revised{31.2} & \revised{\textbf{58.6}} & \revised{42.4} & \revised{32.4} \\
  & \textbf{w/}  & \revised{26.2} & \revised{\textbf{71.5}} & \revised{\textbf{100.0}} & \revised{\textbf{83.8}} & \revised{47.7} & \revised{\textbf{64.5}} & \revised{\textbf{65.6}} \\
\midrule
\multirow{2}{*}{\textbf{Kimi VL A3B}}
  & \textbf{w/o} & \textbf{50.6} & 4.5 & 41.7 & 30.0 & \textbf{46.9} & 42.4 & 36.0 \\
  & \textbf{w/}  & 6.4 & \textbf{51.7} & \textbf{100.0} & \textbf{71.9} & 19.1 & \textbf{53.6} & \textbf{50.4} \\
\midrule
\multirow{2}{*}{\textbf{Llama 3.2 11B Vis.}}
  & \textbf{w/o} & \textbf{78.6} & 3.6 & \textbf{8.3} & 43.1 & \textbf{38.7} & 7.0 & 29.9 \\
  & \textbf{w/}  & 33.6 & \textbf{40.0} & 8.3 & \textbf{85.0} & 19.9 & \textbf{21.5} & \textbf{34.7} \\
\midrule
\multirow{2}{*}{\textbf{LLaVA-1.5 13B}}
  & \textbf{w/o} & \textbf{29.1} & 4.5 & 0.0 & 41.9 & \textbf{41.8} & 42.4 & 26.6 \\
  & \textbf{w/}  & 20.6 & \textbf{22.4} & \textbf{16.7} & \textbf{61.9} & 39.5 & \textbf{45.5} & \textbf{34.4} \\
\midrule
\multirow{2}{*}{\textbf{LLaVA-1.5 7B}}
  & \textbf{w/o} & \textbf{19.2} & 4.1 & 58.3 & 39.4 & \textbf{30.9} & \textbf{42.4} & 32.4 \\
  & \textbf{w/}  & 16.8 & \textbf{13.5} & \textbf{100.0} & \textbf{46.2} & 30.9 & 42.4 & \textbf{41.6} \\
\midrule
\multirow{2}{*}{\textbf{LLaVA-1.6 7B}}
  & \textbf{w/o} & \textbf{26.7} & 4.4 & 41.7 & 26.9 & \textbf{35.2} & 41.8 & 29.4 \\
  & \textbf{w/}  & 16.4 & \textbf{27.7} & \textbf{100.0} & \textbf{50.0} & 32.8 & \textbf{42.4} & \textbf{44.9} \\
\midrule
\multirow{2}{*}{\textbf{Phi-4 MM}}
  & \textbf{w/o} & \textbf{23.9} & 2.6 & 0.0 & 23.8 & \textbf{24.2} & 42.4 & 19.5 \\
  & \textbf{w/}  & 7.1 & \textbf{39.7} & \textbf{58.3} & \textbf{64.4} & 12.9 & \textbf{47.0} & \textbf{38.2} \\
\midrule
\multirow{2}{*}{\textbf{Pixtral 12B}}
  & \textbf{w/o} & \textbf{32.7} & 2.9 & \textbf{25.0} & 32.5 & \textbf{53.1} & \textbf{42.4} & \textbf{31.4} \\
  & \textbf{w/}  & 0.0 & \textbf{12.9} & 0.0 & \textbf{48.8} & 9.4 & 42.4 & 18.9 \\
\midrule
\multirow{2}{*}{\textbf{Qwen2.5-VL 72B}}
  & \textbf{w/o} & \textbf{38.0} & 4.4 & 25.0 & 30.6 & \textbf{60.6} & 43.3 & 33.7 \\
  & \textbf{w/}  & 10.9 & \textbf{46.8} & \textbf{41.7} & \textbf{77.5} & 43.0 & \textbf{60.0} & \textbf{46.6} \\
\midrule
\multirow{2}{*}{\textbf{Qwen2.5-VL 7B}}
  & \textbf{w/o} & \textbf{24.6} & 2.7 & 8.3 & 21.9 & \textbf{46.5} & 42.4 & 24.4 \\
  & \textbf{w/}  & 10.3 & \textbf{48.9} & \textbf{66.7} & \textbf{72.5} & 42.6 & \textbf{60.3} & \textbf{50.2} \\
\bottomrule
\end{tabular}
}
\endgroup
\end{table*}

\begin{table*}[t]
\centering
\caption{Zero-shot accuracy (\%) on SYMBOL examples for Scene Recognition, Embedded Text Recognition, Hidden Text Detection, Multiple-Choice Text Identification, Scene Category Classification, and Hidden Text Classification, without versus with zoom-out preprocessing.}
\label{tab:app-zero-shot-symbol-type}
\begingroup
\scriptsize
\setlength{\tabcolsep}{3pt}
\renewcommand{\arraystretch}{1.15}
\resizebox{\textwidth}{!}{%
\begin{tabular}{>{\centering\arraybackslash}m{2.5cm}|>{\centering\arraybackslash}m{0.8cm}|>{\centering\arraybackslash}m{1.4cm}>{\centering\arraybackslash}m{1.4cm}>{\centering\arraybackslash}m{1.4cm}>{\centering\arraybackslash}m{1.4cm}>{\centering\arraybackslash}m{1.4cm}>{\centering\arraybackslash}m{1.4cm}>{\centering\arraybackslash}m{1.4cm}}
\toprule
\textbf{Model} & \makecell{\textbf{Zoom-}\\\textbf{out}} & \makecell{\textbf{Scene}\\\textbf{Recog.}} & \makecell{\textbf{Emb. Text}\\\textbf{Recog.}} & \makecell{\textbf{Hidden Text}\\\textbf{Det.}} & \makecell{\textbf{MC Text}\\\textbf{Ident.}} & \makecell{\textbf{Scene Cat.}\\\textbf{Class.}} & \makecell{\textbf{Hidden Text}\\\textbf{Class.}} & \textbf{Average} \\
\midrule
\multirow{2}{*}{\textbf{Gemma 3 27B}}
  & \textbf{w/o} & \textbf{33.3} & 2.0 & 30.0 & 41.2 & \textbf{46.9} & 20.6 & 29.0 \\
  & \textbf{w/}  & 30.0 & \textbf{21.4} & \textbf{60.0} & \textbf{57.5} & 45.7 & \textbf{40.6} & \textbf{42.5} \\
\midrule
\multirow{2}{*}{\textbf{InternVL3 38B}}
  & \textbf{w/o} & \revised{\textbf{41.7}} & \revised{1.7} & \revised{0.0} & \revised{53.8} & \revised{\textbf{64.8}} & \revised{22.1} & \revised{30.7} \\
  & \textbf{w/}  & \revised{31.8} & \revised{\textbf{34.7}} & \revised{\textbf{60.0}} & \revised{\textbf{79.4}} & \revised{57.4} & \revised{\textbf{66.1}} & \revised{\textbf{54.9}} \\
\midrule
\multirow{2}{*}{\textbf{InternVL3 8B}}
  & \textbf{w/o} & \revised{\textbf{46.7}} & \revised{1.2} & \revised{0.0} & \revised{33.1} & \revised{\textbf{62.9}} & \revised{15.5} & \revised{26.6} \\
  & \textbf{w/}  & \revised{26.7} & \revised{\textbf{22.0}} & \revised{\textbf{50.0}} & \revised{\textbf{54.4}} & \revised{54.3} & \revised{\textbf{30.0}} & \revised{\textbf{39.6}} \\
\midrule
\multirow{2}{*}{\textbf{Kimi VL A3B}}
  & \textbf{w/o} & \textbf{57.0} & 0.6 & 10.0 & 36.9 & \textbf{43.4} & 17.6 & 27.6 \\
  & \textbf{w/}  & 10.3 & \textbf{13.9} & \textbf{40.0} & \textbf{55.6} & 29.7 & \textbf{25.4} & \textbf{29.2} \\
\midrule
\multirow{2}{*}{\textbf{Llama 3.2 11B Vis.}}
  & \textbf{w/o} & \textbf{81.1} & 1.5 & \textbf{0.0} & 43.1 & \textbf{37.1} & 5.8 & \textbf{28.1} \\
  & \textbf{w/}  & 38.3 & \textbf{8.3} & 0.0 & \textbf{52.5} & 21.5 & \textbf{9.1} & 21.6 \\
\midrule
\multirow{2}{*}{\textbf{LLaVA-1.5 13B}}
  & \textbf{w/o} & \textbf{35.6} & 0.8 & \textbf{0.0} & 33.1 & \textbf{42.6} & 13.6 & 21.0 \\
  & \textbf{w/}  & 23.0 & \textbf{8.6} & 0.0 & \textbf{55.0} & 41.8 & \textbf{17.9} & \textbf{24.4} \\
\midrule
\multirow{2}{*}{\textbf{LLaVA-1.5 7B}}
  & \textbf{w/o} & \textbf{28.9} & 0.1 & \textbf{40.0} & 33.8 & \textbf{32.4} & 13.6 & \textbf{24.8} \\
  & \textbf{w/}  & 19.9 & \textbf{5.9} & 20.0 & \textbf{46.2} & 30.5 & \textbf{22.7} & 24.2 \\
\midrule
\multirow{2}{*}{\textbf{LLaVA-1.6 7B}}
  & \textbf{w/o} & \textbf{28.9} & 0.1 & \textbf{30.0} & 35.0 & \textbf{37.5} & 18.2 & 25.0 \\
  & \textbf{w/}  & 18.5 & \textbf{7.1} & 30.0 & \textbf{49.4} & 34.0 & \textbf{18.8} & \textbf{26.3} \\
\midrule
\multirow{2}{*}{\textbf{Phi-4 MM}}
  & \textbf{w/o} & \textbf{12.9} & 0.1 & \textbf{0.0} & 44.4 & \textbf{21.1} & 13.3 & 15.3 \\
  & \textbf{w/}  & 6.2 & \textbf{12.7} & 0.0 & \textbf{60.6} & 12.1 & \textbf{30.9} & \textbf{20.4} \\
\midrule
\multirow{2}{*}{\textbf{Pixtral 12B}}
  & \textbf{w/o} & \textbf{34.4} & 2.6 & \textbf{10.0} & \textbf{44.4} & \textbf{50.8} & \textbf{29.1} & \textbf{28.5} \\
  & \textbf{w/}  & 0.1 & \textbf{3.6} & 0.0 & 37.5 & 9.4 & 20.0 & 11.8 \\
\midrule
\multirow{2}{*}{\textbf{Qwen2.5-VL 72B}}
  & \textbf{w/o} & \textbf{36.7} & 2.1 & 10.0 & 37.5 & \textbf{57.8} & 30.6 & 29.1 \\
  & \textbf{w/}  & 12.3 & \textbf{8.6} & \textbf{20.0} & \textbf{49.4} & 43.4 & \textbf{42.7} & \textbf{29.4} \\
\midrule
\multirow{2}{*}{\textbf{Qwen2.5-VL 7B}}
  & \textbf{w/o} & \textbf{26.2} & 1.5 & 0.0 & 37.5 & 50.4 & 33.9 & 24.9 \\
  & \textbf{w/}  & 13.0 & \textbf{7.7} & \textbf{10.0} & \textbf{43.1} & \textbf{50.8} & \textbf{42.1} & \textbf{27.8} \\
\bottomrule
\end{tabular}
}
\endgroup
\end{table*}

\begin{table*}[t]
\centering
\caption{Zero-shot accuracy (\%) on WORD examples for the full task suite, without versus with zoom-out preprocessing.}
\label{tab:app-zero-shot-word-type}
\begingroup
\scriptsize
\setlength{\tabcolsep}{3pt}
\renewcommand{\arraystretch}{1.15}
\resizebox{\textwidth}{!}{%
\begin{tabular}{>{\centering\arraybackslash}m{2.5cm}|>{\centering\arraybackslash}m{0.8cm}|>{\centering\arraybackslash}m{1.4cm}>{\centering\arraybackslash}m{1.4cm}>{\centering\arraybackslash}m{1.4cm}>{\centering\arraybackslash}m{1.4cm}>{\centering\arraybackslash}m{1.4cm}>{\centering\arraybackslash}m{1.4cm}>{\centering\arraybackslash}m{1.4cm}>{\centering\arraybackslash}m{1.4cm}>{\centering\arraybackslash}m{1.4cm}>{\centering\arraybackslash}m{1.4cm}>{\centering\arraybackslash}m{1.4cm}}
\toprule
\textbf{Model} & \makecell{\textbf{Zoom-}\\\textbf{out}} & \makecell{\textbf{Scene}\\\textbf{Recog.}} & \makecell{\textbf{Emb. Text}\\\textbf{Recog.}} & \makecell{\textbf{Joint Scene}\\\textbf{\& Text}} & \makecell{\textbf{Scene-Word}\\\textbf{Identity}} & \makecell{\textbf{Scene-Word}\\\textbf{Category}} & \makecell{\textbf{Probe Word}\\\textbf{Verif.}} & \makecell{\textbf{Hidden Text}\\\textbf{Det.}} & \makecell{\textbf{MC Text}\\\textbf{Ident.}} & \makecell{\textbf{Scene Cat.}\\\textbf{Class.}} & \makecell{\textbf{Hidden Text}\\\textbf{Class.}} & \textbf{Average} \\
\midrule
\multirow{2}{*}{\textbf{Gemma 3 27B}}
  & \textbf{w/o} & \textbf{40.8} & 19.3 & 8.9 & 44.2 & 52.9 & 56.4 & 65.2 & 57.6 & \textbf{59.0} & 23.4 & 42.8 \\
  & \textbf{w/}  & 22.8 & \textbf{82.7} & \textbf{24.2} & \textbf{54.4} & \textbf{56.9} & \textbf{87.1} & \textbf{79.8} & \textbf{94.0} & 51.0 & \textbf{64.5} & \textbf{61.7} \\
\midrule
\multirow{2}{*}{\textbf{InternVL3 38B}}
  & \textbf{w/o} & \revised{\textbf{46.2}} & \revised{10.3} & \revised{5.4} & \revised{63.8} & \revised{54.9} & \revised{63.0} & \revised{68.0} & \revised{47.7} & \revised{\textbf{70.7}} & \revised{22.0} & \revised{45.2} \\
  & \textbf{w/}  & \revised{33.9} & \revised{\textbf{92.3}} & \revised{\textbf{31.4}} & \revised{\textbf{79.1}} & \revised{\textbf{75.6}} & \revised{\textbf{94.5}} & \revised{\textbf{91.0}} & \revised{\textbf{96.7}} & \revised{59.4} & \revised{\textbf{69.3}} & \revised{\textbf{72.3}} \\
\midrule
\multirow{2}{*}{\textbf{InternVL3 8B}}
  & \textbf{w/o} & \revised{\textbf{40.3}} & \revised{7.8} & \revised{3.1} & \revised{\textbf{56.4}} & \revised{52.6} & \revised{60.2} & \revised{61.8} & \revised{46.1} & \revised{\textbf{62.0}} & \revised{24.2} & \revised{41.5} \\
  & \textbf{w/}  & \revised{19.8} & \revised{\textbf{87.6}} & \revised{\textbf{21.0}} & \revised{48.3} & \revised{\textbf{68.3}} & \revised{\textbf{84.9}} & \revised{\textbf{94.4}} & \revised{\textbf{96.3}} & \revised{54.9} & \revised{\textbf{61.7}} & \revised{\textbf{63.7}} \\
\midrule
\multirow{2}{*}{\textbf{Kimi VL A3B}}
  & \textbf{w/o} & \textbf{59.2} & 7.5 & 3.8 & \textbf{63.2} & \textbf{51.2} & \textbf{53.2} & 53.4 & 52.3 & \textbf{49.4} & 17.8 & 41.1 \\
  & \textbf{w/}  & 10.9 & \textbf{73.1} & \textbf{6.7} & 40.8 & 48.9 & 36.8 & \textbf{59.6} & \textbf{91.7} & 30.5 & \textbf{27.5} & \textbf{42.7} \\
\midrule
\multirow{2}{*}{\textbf{Llama 3.2 11B Vis.}}
  & \textbf{w/o} & \textbf{79.5} & 10.6 & 1.9 & 38.0 & 49.1 & 19.6 & \textbf{21.9} & 55.9 & \textbf{38.4} & 8.5 & 32.3 \\
  & \textbf{w/}  & 35.3 & \textbf{83.6} & \textbf{10.4} & \textbf{59.5} & \textbf{55.7} & \textbf{67.6} & 17.4 & \textbf{93.3} & 16.9 & \textbf{17.9} & \textbf{45.8} \\
\midrule
\multirow{2}{*}{\textbf{LLaVA-1.5 13B}}
  & \textbf{w/o} & \textbf{29.2} & 20.1 & 7.1 & 67.7 & 53.6 & 63.4 & 59.0 & 48.1 & \textbf{43.2} & 25.0 & 41.7 \\
  & \textbf{w/}  & 18.7 & \textbf{87.7} & \textbf{18.4} & \textbf{73.2} & \textbf{57.3} & \textbf{65.3} & \textbf{84.3} & \textbf{93.3} & 41.6 & \textbf{35.1} & \textbf{57.5} \\
\midrule
\multirow{2}{*}{\textbf{LLaVA-1.5 7B}}
  & \textbf{w/o} & \textbf{23.9} & 19.5 & 6.1 & \textbf{35.4} & \textbf{49.0} & \textbf{37.5} & 53.9 & 52.1 & \textbf{31.4} & 26.4 & 33.5 \\
  & \textbf{w/}  & 16.7 & \textbf{85.4} & \textbf{17.6} & 33.5 & 49.0 & 37.1 & \textbf{86.0} & \textbf{91.6} & 31.3 & \textbf{28.2} & \textbf{47.6} \\
\midrule
\multirow{2}{*}{\textbf{LLaVA-1.6 7B}}
  & \textbf{w/o} & \textbf{25.6} & 18.4 & 5.1 & 33.0 & \textbf{49.0} & 33.6 & 48.3 & 49.3 & \textbf{39.1} & 23.6 & 32.5 \\
  & \textbf{w/}  & 14.5 & \textbf{85.4} & \textbf{14.4} & \textbf{33.7} & 49.0 & \textbf{33.7} & \textbf{80.3} & \textbf{86.6} & 35.9 & \textbf{27.2} & \textbf{46.1} \\
\midrule
\multirow{2}{*}{\textbf{Phi-4 MM}}
  & \textbf{w/o} & \textbf{20.5} & 10.5 & 4.2 & 66.8 & \textbf{51.6} & 67.3 & 56.2 & 48.9 & \textbf{25.4} & 14.4 & 36.6 \\
  & \textbf{w/}  & 7.6 & \textbf{65.0} & \textbf{12.5} & \textbf{67.5} & 50.9 & \textbf{74.2} & \textbf{68.5} & \textbf{93.0} & 15.3 & \textbf{17.1} & \textbf{47.2} \\
\midrule
\multirow{2}{*}{\textbf{Pixtral 12B}}
  & \textbf{w/o} & \textbf{30.5} & 7.0 & \textbf{2.3} & 40.1 & 50.5 & 60.7 & \textbf{62.4} & 48.3 & \textbf{52.8} & 21.5 & 37.6 \\
  & \textbf{w/}  & 1.0 & \textbf{32.3} & 1.0 & \textbf{61.8} & \textbf{51.0} & \textbf{69.3} & 61.2 & \textbf{67.9} & 10.9 & \textbf{23.1} & \textbf{38.0} \\
\midrule
\multirow{2}{*}{\textbf{Qwen2.5-VL 72B}}
  & \textbf{w/o} & \textbf{41.1} & 7.3 & 3.5 & \textbf{61.0} & 52.8 & 64.6 & 62.9 & 47.4 & \textbf{62.4} & 20.1 & 42.3 \\
  & \textbf{w/}  & 11.4 & \textbf{77.7} & \textbf{11.8} & 52.2 & \textbf{55.8} & \textbf{80.4} & \textbf{83.7} & \textbf{90.9} & 43.5 & \textbf{61.8} & \textbf{56.9} \\
\midrule
\multirow{2}{*}{\textbf{Qwen2.5-VL 7B}}
  & \textbf{w/o} & \textbf{28.9} & 6.2 & 1.3 & 67.3 & 52.1 & 64.5 & 60.7 & 45.6 & \textbf{57.5} & 19.1 & 40.3 \\
  & \textbf{w/}  & 11.2 & \textbf{78.2} & \textbf{8.0} & \textbf{69.3} & \textbf{52.5} & \textbf{77.0} & \textbf{84.8} & \textbf{90.4} & 50.6 & \textbf{55.5} & \textbf{57.8} \\
\bottomrule
\end{tabular}
}
\endgroup
\end{table*}

\subsection{Breakdown by Perceptual Object Category}
\label{app:zero-shot-hidden-category-breakdown}

Category-level results show that the effect of zoom-out is not uniform within a type. FLOAT and INTEGER examples both gain strongly on average, but the gains are concentrated in text-presence and Multiple-Choice Text Identification, while fine-grained Scene Recognition declines (Tables~\ref{tab:app-zero-shot-number-float} and~\ref{tab:app-zero-shot-number-integer}). Among SYMBOL examples, SPECIAL CHARACTER benefits more than GREEK LETTER overall, suggesting that visually distinctive punctuation and marks are easier to exploit once the hidden glyphs are enlarged (Tables~\ref{tab:app-zero-shot-symbol-special-character} and~\ref{tab:app-zero-shot-symbol-greek-letter}). For WORD examples, PLACES \& STRUCTURES improves more than OBJECTS \& TOOLS, but both categories follow the same pattern: large Embedded Text Recognition gains and weaker or negative movement on scene-centric tasks (Tables~\ref{tab:app-zero-shot-word-places-structures} and~\ref{tab:app-zero-shot-word-objects-tools}).

\begin{table*}[t]
\centering
\caption{Zero-shot accuracy (\%) for NUMBER examples whose perceptual object category is FLOAT.}
\label{tab:app-zero-shot-number-float}
\begingroup
\scriptsize
\setlength{\tabcolsep}{3pt}
\renewcommand{\arraystretch}{1.15}
\resizebox{\textwidth}{!}{%
\begin{tabular}{>{\centering\arraybackslash}m{2.5cm}|>{\centering\arraybackslash}m{0.8cm}|>{\centering\arraybackslash}m{1.4cm}>{\centering\arraybackslash}m{1.4cm}>{\centering\arraybackslash}m{1.4cm}>{\centering\arraybackslash}m{1.4cm}>{\centering\arraybackslash}m{1.4cm}>{\centering\arraybackslash}m{1.4cm}>{\centering\arraybackslash}m{1.4cm}}
\toprule
\textbf{Model} & \makecell{\textbf{Zoom-}\\\textbf{out}} & \makecell{\textbf{Scene}\\\textbf{Recog.}} & \makecell{\textbf{Emb. Text}\\\textbf{Recog.}} & \makecell{\textbf{Hidden Text}\\\textbf{Det.}} & \makecell{\textbf{MC Text}\\\textbf{Ident.}} & \makecell{\textbf{Scene Cat.}\\\textbf{Class.}} & \makecell{\textbf{Hidden Text}\\\textbf{Class.}} & \textbf{Average} \\
\midrule
\multirow{2}{*}{\textbf{Gemma 3 27B}}
  & \textbf{w/o} & \textbf{48.3} & 2.9 & 33.3 & 21.2 & \textbf{64.5} & 3.3 & 28.9 \\
  & \textbf{w/}  & 26.7 & \textbf{51.2} & \textbf{100.0} & \textbf{82.5} & 51.6 & \textbf{67.5} & \textbf{63.3} \\
\midrule
\multirow{2}{*}{\textbf{InternVL3 38B}}
  & \textbf{w/o} & \revised{\textbf{50.0}} & \revised{1.7} & \revised{0.0} & \revised{13.8} & \revised{\textbf{71.0}} & \revised{1.7} & \revised{23.0} \\
  & \textbf{w/}  & \revised{36.7} & \revised{\textbf{73.8}} & \revised{\textbf{100.0}} & \revised{\textbf{97.5}} & \revised{64.5} & \revised{\textbf{81.7}} & \revised{\textbf{75.7}} \\
\midrule
\multirow{2}{*}{\textbf{InternVL3 8B}}
  & \textbf{w/o} & \revised{\textbf{44.6}} & \revised{2.1} & \revised{16.7} & \revised{23.8} & \revised{\textbf{66.1}} & \revised{0.8} & \revised{25.7} \\
  & \textbf{w/}  & \revised{31.7} & \revised{\textbf{68.3}} & \revised{\textbf{100.0}} & \revised{\textbf{82.5}} & \revised{54.8} & \revised{\textbf{43.3}} & \revised{\textbf{63.4}} \\
\midrule
\multirow{2}{*}{\textbf{Kimi VL A3B}}
  & \textbf{w/o} & \textbf{50.8} & 1.2 & 33.3 & 13.8 & \textbf{58.1} & 0.0 & 26.2 \\
  & \textbf{w/}  & 10.8 & \textbf{42.1} & \textbf{100.0} & \textbf{56.2} & 24.2 & \textbf{8.3} & \textbf{40.3} \\
\midrule
\multirow{2}{*}{\textbf{Llama 3.2 11B Vis.}}
  & \textbf{w/o} & \textbf{79.6} & 0.4 & 0.0 & 36.2 & 33.9 & \textbf{2.5} & 25.4 \\
  & \textbf{w/}  & 35.8 & \textbf{43.8} & \textbf{16.7} & \textbf{83.8} & \textbf{35.5} & 1.7 & \textbf{36.2} \\
\midrule
\multirow{2}{*}{\textbf{LLaVA-1.5 13B}}
  & \textbf{w/o} & \textbf{32.9} & 0.4 & 0.0 & 38.8 & 54.8 & 0.0 & 21.2 \\
  & \textbf{w/}  & 25.0 & \textbf{12.9} & \textbf{16.7} & \textbf{65.0} & \textbf{59.7} & \textbf{8.3} & \textbf{31.3} \\
\midrule
\multirow{2}{*}{\textbf{LLaVA-1.5 7B}}
  & \textbf{w/o} & 18.8 & 0.4 & 66.7 & 36.2 & \textbf{48.4} & \textbf{0.0} & 28.4 \\
  & \textbf{w/}  & \textbf{20.0} & \textbf{4.2} & \textbf{100.0} & \textbf{40.0} & 48.4 & 0.0 & \textbf{35.4} \\
\midrule
\multirow{2}{*}{\textbf{LLaVA-1.6 7B}}
  & \textbf{w/o} & \textbf{30.8} & 0.8 & 33.3 & 18.8 & \textbf{54.8} & \textbf{0.0} & 23.1 \\
  & \textbf{w/}  & 21.7 & \textbf{25.0} & \textbf{100.0} & \textbf{45.0} & 51.6 & 0.0 & \textbf{40.5} \\
\midrule
\multirow{2}{*}{\textbf{Phi-4 MM}}
  & \textbf{w/o} & \textbf{26.7} & 1.7 & 0.0 & 13.8 & \textbf{33.9} & 0.0 & 12.7 \\
  & \textbf{w/}  & 9.6 & \textbf{35.0} & \textbf{83.3} & \textbf{60.0} & 17.7 & \textbf{10.0} & \textbf{35.9} \\
\midrule
\multirow{2}{*}{\textbf{Pixtral 12B}}
  & \textbf{w/o} & \textbf{40.0} & 0.0 & \textbf{0.0} & 26.2 & \textbf{64.5} & \textbf{0.0} & \textbf{21.8} \\
  & \textbf{w/}  & 0.0 & \textbf{7.1} & 0.0 & \textbf{40.0} & 9.7 & 0.0 & 9.5 \\
\midrule
\multirow{2}{*}{\textbf{Qwen2.5-VL 72B}}
  & \textbf{w/o} & \textbf{43.8} & 0.4 & \textbf{16.7} & 17.5 & \textbf{66.1} & 1.7 & 24.4 \\
  & \textbf{w/}  & 12.9 & \textbf{39.2} & 0.0 & \textbf{73.8} & 41.9 & \textbf{30.0} & \textbf{33.0} \\
\midrule
\multirow{2}{*}{\textbf{Qwen2.5-VL 7B}}
  & \textbf{w/o} & \textbf{28.3} & 0.4 & 16.7 & 11.2 & \textbf{58.1} & 0.0 & 19.1 \\
  & \textbf{w/}  & 11.7 & \textbf{42.1} & \textbf{50.0} & \textbf{63.7} & 38.7 & \textbf{35.8} & \textbf{40.3} \\
\bottomrule
\end{tabular}
}
\endgroup
\end{table*}

\begin{table*}[t]
\centering
\caption{Zero-shot accuracy (\%) for NUMBER examples whose perceptual object category is INTEGER.}
\label{tab:app-zero-shot-number-integer}
\begingroup
\scriptsize
\setlength{\tabcolsep}{3pt}
\renewcommand{\arraystretch}{1.15}
\resizebox{\textwidth}{!}{%
\begin{tabular}{>{\centering\arraybackslash}m{2.5cm}|>{\centering\arraybackslash}m{0.8cm}|>{\centering\arraybackslash}m{1.4cm}>{\centering\arraybackslash}m{1.4cm}>{\centering\arraybackslash}m{1.4cm}>{\centering\arraybackslash}m{1.4cm}>{\centering\arraybackslash}m{1.4cm}>{\centering\arraybackslash}m{1.4cm}>{\centering\arraybackslash}m{1.4cm}}
\toprule
\textbf{Model} & \makecell{\textbf{Zoom-}\\\textbf{out}} & \makecell{\textbf{Scene}\\\textbf{Recog.}} & \makecell{\textbf{Emb. Text}\\\textbf{Recog.}} & \makecell{\textbf{Hidden Text}\\\textbf{Det.}} & \makecell{\textbf{MC Text}\\\textbf{Ident.}} & \makecell{\textbf{Scene Cat.}\\\textbf{Class.}} & \makecell{\textbf{Hidden Text}\\\textbf{Class.}} & \textbf{Average} \\
\midrule
\multirow{2}{*}{\textbf{Gemma 3 27B}}
  & \textbf{w/o} & \textbf{39.3} & 15.7 & \textbf{100.0} & 58.3 & \textbf{52.8} & \textbf{99.3} & 60.9 \\
  & \textbf{w/}  & 18.9 & \textbf{65.7} & 100.0 & \textbf{90.0} & 40.6 & 97.1 & \textbf{68.7} \\
\midrule
\multirow{2}{*}{\textbf{InternVL3 38B}}
  & \textbf{w/o} & \revised{\textbf{40.7}} & \revised{12.9} & \revised{50.0} & \revised{63.3} & \revised{\textbf{67.8}} & \revised{\textbf{99.3}} & \revised{\textbf{55.7}} \\
  & \textbf{w/}  & \revised{26.4} & \revised{\textbf{87.1}} & \revised{\textbf{100.0}} & \revised{\textbf{100.0}} & \revised{46.1} & \revised{95.0} & \revised{75.8} \\
\midrule
\multirow{2}{*}{\textbf{InternVL3 8B}}
  & \textbf{w/o} & \revised{\textbf{39.6}} & \revised{7.1} & \revised{0.0} & \revised{51.7} & \revised{\textbf{52.8}} & \revised{99.3} & \revised{41.8} \\
  & \textbf{w/}  & \revised{22.1} & \revised{\textbf{77.5}} & \revised{\textbf{100.0}} & \revised{\textbf{93.3}} & \revised{41.1} & \revised{\textbf{100.0}} & \revised{\textbf{72.3}} \\
\midrule
\multirow{2}{*}{\textbf{Kimi VL A3B}}
  & \textbf{w/o} & \textbf{48.2} & 9.6 & 0.0 & 56.7 & \textbf{40.0} & \textbf{100.0} & 42.4 \\
  & \textbf{w/}  & 3.9 & \textbf{67.1} & \textbf{100.0} & \textbf{90.0} & 18.3 & 97.9 & \textbf{62.9} \\
\midrule
\multirow{2}{*}{\textbf{Llama 3.2 11B Vis.}}
  & \textbf{w/o} & \textbf{76.8} & 8.2 & \textbf{50.0} & 60.0 & \textbf{37.2} & 14.3 & \textbf{41.1} \\
  & \textbf{w/}  & 33.2 & \textbf{47.5} & 0.0 & \textbf{91.7} & 14.4 & \textbf{47.9} & 39.1 \\
\midrule
\multirow{2}{*}{\textbf{LLaVA-1.5 13B}}
  & \textbf{w/o} & \textbf{28.2} & 10.4 & 0.0 & 41.7 & \textbf{35.6} & \textbf{100.0} & 36.0 \\
  & \textbf{w/}  & 17.1 & \textbf{41.8} & \textbf{50.0} & \textbf{63.3} & 30.6 & 100.0 & \textbf{50.5} \\
\midrule
\multirow{2}{*}{\textbf{LLaVA-1.5 7B}}
  & \textbf{w/o} & \textbf{18.9} & 9.3 & 0.0 & 46.7 & 25.0 & \textbf{100.0} & 33.3 \\
  & \textbf{w/}  & 13.9 & \textbf{28.2} & \textbf{100.0} & \textbf{56.7} & \textbf{25.6} & 100.0 & \textbf{54.1} \\
\midrule
\multirow{2}{*}{\textbf{LLaVA-1.6 7B}}
  & \textbf{w/o} & \textbf{24.3} & 9.6 & 50.0 & 43.3 & \textbf{27.8} & 98.6 & 42.3 \\
  & \textbf{w/}  & 13.9 & \textbf{42.1} & \textbf{100.0} & \textbf{71.7} & 26.7 & \textbf{100.0} & \textbf{59.1} \\
\midrule
\multirow{2}{*}{\textbf{Phi-4 MM}}
  & \textbf{w/o} & \textbf{19.6} & 4.6 & 0.0 & 45.0 & \textbf{18.9} & \textbf{100.0} & 31.4 \\
  & \textbf{w/}  & 4.6 & \textbf{57.5} & \textbf{50.0} & \textbf{86.7} & 10.0 & 100.0 & \textbf{51.5} \\
\midrule
\multirow{2}{*}{\textbf{Pixtral 12B}}
  & \textbf{w/o} & \textbf{27.5} & 6.8 & \textbf{50.0} & 51.7 & \textbf{46.7} & \textbf{100.0} & \textbf{47.1} \\
  & \textbf{w/}  & 0.0 & \textbf{24.3} & 0.0 & \textbf{70.0} & 7.8 & 100.0 & 33.7 \\
\midrule
\multirow{2}{*}{\textbf{Qwen2.5-VL 72B}}
  & \textbf{w/o} & \textbf{34.6} & 9.6 & 0.0 & 55.0 & \textbf{56.7} & \textbf{100.0} & 42.7 \\
  & \textbf{w/}  & 9.6 & \textbf{57.5} & \textbf{100.0} & \textbf{83.3} & 40.6 & 100.0 & \textbf{65.2} \\
\midrule
\multirow{2}{*}{\textbf{Qwen2.5-VL 7B}}
  & \textbf{w/o} & \textbf{23.6} & 5.7 & 0.0 & 41.7 & 39.4 & \textbf{100.0} & 35.1 \\
  & \textbf{w/}  & 9.3 & \textbf{60.0} & \textbf{100.0} & \textbf{83.3} & \textbf{41.7} & 100.0 & \textbf{65.7} \\
\bottomrule
\end{tabular}
}
\endgroup
\end{table*}

\begin{table*}[t]
\centering
\caption{Zero-shot accuracy (\%) for SYMBOL examples whose perceptual object category is GREEK LETTER.}
\label{tab:app-zero-shot-symbol-greek-letter}
\begingroup
\scriptsize
\setlength{\tabcolsep}{3pt}
\renewcommand{\arraystretch}{1.15}
\resizebox{\textwidth}{!}{%
\begin{tabular}{>{\centering\arraybackslash}m{2.5cm}|>{\centering\arraybackslash}m{0.8cm}|>{\centering\arraybackslash}m{1.4cm}>{\centering\arraybackslash}m{1.4cm}>{\centering\arraybackslash}m{1.4cm}>{\centering\arraybackslash}m{1.4cm}>{\centering\arraybackslash}m{1.4cm}>{\centering\arraybackslash}m{1.4cm}>{\centering\arraybackslash}m{1.4cm}}
\toprule
\textbf{Model} & \makecell{\textbf{Zoom-}\\\textbf{out}} & \makecell{\textbf{Scene}\\\textbf{Recog.}} & \makecell{\textbf{Emb. Text}\\\textbf{Recog.}} & \makecell{\textbf{Hidden Text}\\\textbf{Det.}} & \makecell{\textbf{MC Text}\\\textbf{Ident.}} & \makecell{\textbf{Scene Cat.}\\\textbf{Class.}} & \makecell{\textbf{Hidden Text}\\\textbf{Class.}} & \textbf{Average} \\
\midrule
\multirow{2}{*}{\textbf{Gemma 3 27B}}
  & \textbf{w/o} & \textbf{32.1} & 2.1 & 0.0 & 32.5 & \textbf{72.0} & 11.7 & 25.1 \\
  & \textbf{w/}  & 31.2 & \textbf{18.8} & \textbf{100.0} & \textbf{65.0} & 62.0 & \textbf{29.2} & \textbf{51.0} \\
\midrule
\multirow{2}{*}{\textbf{InternVL3 38B}}
  & \textbf{w/o} & \revised{\textbf{47.5}} & \revised{0.0} & \revised{0.0} & \revised{35.0} & \revised{\textbf{84.0}} & \revised{12.5} & \revised{29.8} \\
  & \textbf{w/}  & \revised{37.9} & \revised{\textbf{24.6}} & \revised{\textbf{100.0}} & \revised{\textbf{72.5}} & \revised{74.0} & \revised{\textbf{65.8}} & \revised{\textbf{62.5}} \\
\midrule
\multirow{2}{*}{\textbf{InternVL3 8B}}
  & \textbf{w/o} & \revised{\textbf{51.2}} & \revised{0.0} & \revised{0.0} & \revised{30.0} & \revised{\textbf{84.0}} & \revised{0.0} & \revised{27.5} \\
  & \textbf{w/}  & \revised{30.4} & \revised{\textbf{12.5}} & \revised{\textbf{100.0}} & \revised{\textbf{50.0}} & \revised{66.0} & \revised{\textbf{10.0}} & \revised{\textbf{44.8}} \\
\midrule
\multirow{2}{*}{\textbf{Kimi VL A3B}}
  & \textbf{w/o} & \textbf{60.0} & 1.2 & 0.0 & 25.0 & \textbf{68.0} & 1.7 & 26.0 \\
  & \textbf{w/}  & 15.0 & \textbf{12.9} & \textbf{100.0} & \textbf{40.0} & 44.0 & \textbf{20.8} & \textbf{38.8} \\
\midrule
\multirow{2}{*}{\textbf{Llama 3.2 11B Vis.}}
  & \textbf{w/o} & \textbf{82.1} & 0.4 & \textbf{0.0} & 40.0 & \textbf{46.0} & 1.7 & \textbf{28.4} \\
  & \textbf{w/}  & 41.7 & \textbf{7.5} & 0.0 & \textbf{50.0} & 28.0 & \textbf{6.7} & 22.3 \\
\midrule
\multirow{2}{*}{\textbf{LLaVA-1.5 13B}}
  & \textbf{w/o} & \textbf{41.2} & 0.0 & \textbf{0.0} & 17.5 & \textbf{62.0} & \textbf{0.0} & 20.1 \\
  & \textbf{w/}  & 31.2 & \textbf{1.2} & 0.0 & \textbf{42.5} & 58.0 & 0.0 & \textbf{22.2} \\
\midrule
\multirow{2}{*}{\textbf{LLaVA-1.5 7B}}
  & \textbf{w/o} & \textbf{32.1} & 0.4 & \textbf{100.0} & 25.0 & \textbf{46.0} & 3.3 & 34.5 \\
  & \textbf{w/}  & 23.8 & \textbf{0.8} & 100.0 & \textbf{35.0} & 38.0 & \textbf{11.7} & \textbf{34.9} \\
\midrule
\multirow{2}{*}{\textbf{LLaVA-1.6 7B}}
  & \textbf{w/o} & \textbf{35.8} & 0.0 & 0.0 & 25.0 & \textbf{58.0} & \textbf{15.0} & 22.3 \\
  & \textbf{w/}  & 25.8 & \textbf{3.3} & \textbf{100.0} & \textbf{40.0} & 50.0 & 4.2 & \textbf{37.2} \\
\midrule
\multirow{2}{*}{\textbf{Phi-4 MM}}
  & \textbf{w/o} & \textbf{16.2} & 0.4 & \textbf{0.0} & 32.5 & \textbf{38.0} & 2.5 & 14.9 \\
  & \textbf{w/}  & 8.8 & \textbf{10.0} & 0.0 & \textbf{52.5} & 24.0 & \textbf{20.8} & \textbf{19.3} \\
\midrule
\multirow{2}{*}{\textbf{Pixtral 12B}}
  & \textbf{w/o} & \textbf{39.2} & \textbf{1.2} & \textbf{0.0} & \textbf{37.5} & \textbf{78.0} & \textbf{46.7} & \textbf{33.8} \\
  & \textbf{w/}  & 0.4 & 0.0 & 0.0 & 30.0 & 16.0 & 3.3 & 8.3 \\
\midrule
\multirow{2}{*}{\textbf{Qwen2.5-VL 72B}}
  & \textbf{w/o} & \textbf{42.9} & 0.8 & \textbf{100.0} & 25.0 & \textbf{80.0} & 48.3 & \textbf{49.5} \\
  & \textbf{w/}  & 14.6 & \textbf{2.5} & 0.0 & \textbf{42.5} & 54.0 & \textbf{87.5} & 33.5 \\
\midrule
\multirow{2}{*}{\textbf{Qwen2.5-VL 7B}}
  & \textbf{w/o} & \textbf{27.9} & 1.7 & \textbf{0.0} & 22.5 & \textbf{78.0} & 81.7 & \textbf{35.3} \\
  & \textbf{w/}  & 15.0 & \textbf{6.2} & 0.0 & \textbf{30.0} & 58.0 & \textbf{82.5} & 32.0 \\
\bottomrule
\end{tabular}
}
\endgroup
\end{table*}

\begin{table*}[t]
\centering
\caption{Zero-shot accuracy (\%) for SYMBOL examples whose perceptual object category is SPECIAL CHARACTER.}
\label{tab:app-zero-shot-symbol-special-character}
\begingroup
\scriptsize
\setlength{\tabcolsep}{3pt}
\renewcommand{\arraystretch}{1.15}
\resizebox{\textwidth}{!}{%
\begin{tabular}{>{\centering\arraybackslash}m{2.5cm}|>{\centering\arraybackslash}m{0.8cm}|>{\centering\arraybackslash}m{1.4cm}>{\centering\arraybackslash}m{1.4cm}>{\centering\arraybackslash}m{1.4cm}>{\centering\arraybackslash}m{1.4cm}>{\centering\arraybackslash}m{1.4cm}>{\centering\arraybackslash}m{1.4cm}>{\centering\arraybackslash}m{1.4cm}}
\toprule
\textbf{Model} & \makecell{\textbf{Zoom-}\\\textbf{out}} & \makecell{\textbf{Scene}\\\textbf{Recog.}} & \makecell{\textbf{Emb. Text}\\\textbf{Recog.}} & \makecell{\textbf{Hidden Text}\\\textbf{Det.}} & \makecell{\textbf{MC Text}\\\textbf{Ident.}} & \makecell{\textbf{Scene Cat.}\\\textbf{Class.}} & \makecell{\textbf{Hidden Text}\\\textbf{Class.}} & \textbf{Average} \\
\midrule
\multirow{2}{*}{\textbf{Gemma 3 27B}}
  & \textbf{w/o} & \textbf{37.0} & 5.0 & 50.0 & 52.5 & \textbf{43.5} & 8.0 & 32.7 \\
  & \textbf{w/}  & 35.0 & \textbf{52.0} & \textbf{100.0} & \textbf{70.0} & 41.3 & \textbf{28.0} & \textbf{54.4} \\
\midrule
\multirow{2}{*}{\textbf{InternVL3 38B}}
  & \textbf{w/o} & \revised{\textbf{52.0}} & \revised{5.0} & \revised{0.0} & \revised{57.5} & \revised{\textbf{60.9}} & \revised{14.0} & \revised{31.6} \\
  & \textbf{w/}  & \revised{42.0} & \revised{\textbf{79.0}} & \revised{\textbf{100.0}} & \revised{\textbf{97.5}} & \revised{47.8} & \revised{\textbf{58.0}} & \revised{\textbf{70.7}} \\
\midrule
\multirow{2}{*}{\textbf{InternVL3 8B}}
  & \textbf{w/o} & \revised{\textbf{49.0}} & \revised{3.0} & \revised{0.0} & \revised{47.5} & \revised{\textbf{47.8}} & \revised{0.0} & \revised{24.6} \\
  & \textbf{w/}  & \revised{30.0} & \revised{\textbf{66.0}} & \revised{\textbf{100.0}} & \revised{\textbf{80.0}} & \revised{39.1} & \revised{\textbf{4.0}} & \revised{\textbf{53.2}} \\
\midrule
\multirow{2}{*}{\textbf{Kimi VL A3B}}
  & \textbf{w/o} & \textbf{52.0} & 1.0 & \textbf{50.0} & 35.0 & \textbf{34.8} & \textbf{10.0} & 30.5 \\
  & \textbf{w/}  & 3.0 & \textbf{51.0} & 50.0 & \textbf{87.5} & 15.2 & 2.0 & \textbf{34.8} \\
\midrule
\multirow{2}{*}{\textbf{Llama 3.2 11B Vis.}}
  & \textbf{w/o} & \textbf{83.0} & 4.0 & \textbf{0.0} & 50.0 & \textbf{28.3} & 2.0 & \textbf{27.9} \\
  & \textbf{w/}  & 34.0 & \textbf{28.0} & 0.0 & \textbf{77.5} & 10.9 & \textbf{4.0} & 25.7 \\
\midrule
\multirow{2}{*}{\textbf{LLaVA-1.5 13B}}
  & \textbf{w/o} & \textbf{38.0} & 1.0 & \textbf{0.0} & 30.0 & \textbf{37.0} & \textbf{54.0} & 26.7 \\
  & \textbf{w/}  & 23.0 & \textbf{32.0} & 0.0 & \textbf{75.0} & 32.6 & 42.0 & \textbf{34.1} \\
\midrule
\multirow{2}{*}{\textbf{LLaVA-1.5 7B}}
  & \textbf{w/o} & \textbf{34.0} & 0.0 & \textbf{50.0} & 32.5 & \textbf{28.3} & \textbf{0.0} & 24.1 \\
  & \textbf{w/}  & 24.0 & \textbf{18.0} & 50.0 & \textbf{72.5} & 26.1 & 0.0 & \textbf{31.8} \\
\midrule
\multirow{2}{*}{\textbf{LLaVA-1.6 7B}}
  & \textbf{w/o} & \textbf{32.0} & 1.0 & \textbf{50.0} & 35.0 & \textbf{30.4} & 12.0 & 26.7 \\
  & \textbf{w/}  & 18.0 & \textbf{22.0} & 50.0 & \textbf{77.5} & 21.7 & \textbf{34.0} & \textbf{37.2} \\
\midrule
\multirow{2}{*}{\textbf{Phi-4 MM}}
  & \textbf{w/o} & \textbf{16.0} & 0.0 & \textbf{0.0} & 55.0 & \textbf{21.7} & \textbf{0.0} & 15.5 \\
  & \textbf{w/}  & 11.0 & \textbf{39.0} & 0.0 & \textbf{80.0} & 15.2 & 0.0 & \textbf{24.2} \\
\midrule
\multirow{2}{*}{\textbf{Pixtral 12B}}
  & \textbf{w/o} & \textbf{43.0} & 9.0 & \textbf{50.0} & \textbf{65.0} & \textbf{41.3} & 58.0 & \textbf{44.4} \\
  & \textbf{w/}  & 0.0 & \textbf{21.0} & 0.0 & 50.0 & 13.0 & \textbf{78.0} & 27.0 \\
\midrule
\multirow{2}{*}{\textbf{Qwen2.5-VL 72B}}
  & \textbf{w/o} & \textbf{40.0} & 3.0 & 0.0 & 47.5 & \textbf{50.0} & 6.0 & 24.4 \\
  & \textbf{w/}  & 12.0 & \textbf{34.0} & \textbf{50.0} & \textbf{67.5} & 41.3 & \textbf{14.0} & \textbf{36.5} \\
\midrule
\multirow{2}{*}{\textbf{Qwen2.5-VL 7B}}
  & \textbf{w/o} & \textbf{32.0} & 1.0 & 0.0 & 67.5 & \textbf{45.6} & 0.0 & 24.4 \\
  & \textbf{w/}  & 14.0 & \textbf{29.0} & \textbf{50.0} & \textbf{70.0} & 45.6 & \textbf{4.0} & \textbf{35.4} \\
\bottomrule
\end{tabular}
}
\endgroup
\end{table*}

\begin{table*}[t]
\centering
\caption{Zero-shot accuracy (\%) for WORD examples whose perceptual object category is OBJECTS \& TOOLS.}
\label{tab:app-zero-shot-word-objects-tools}
\begingroup
\scriptsize
\setlength{\tabcolsep}{3pt}
\renewcommand{\arraystretch}{1.15}
\resizebox{\textwidth}{!}{%
\begin{tabular}{>{\centering\arraybackslash}m{2.5cm}|>{\centering\arraybackslash}m{0.8cm}|>{\centering\arraybackslash}m{1.4cm}>{\centering\arraybackslash}m{1.4cm}>{\centering\arraybackslash}m{1.4cm}>{\centering\arraybackslash}m{1.4cm}>{\centering\arraybackslash}m{1.4cm}>{\centering\arraybackslash}m{1.4cm}>{\centering\arraybackslash}m{1.4cm}>{\centering\arraybackslash}m{1.4cm}>{\centering\arraybackslash}m{1.4cm}>{\centering\arraybackslash}m{1.4cm}>{\centering\arraybackslash}m{1.4cm}}
\toprule
\textbf{Model} & \makecell{\textbf{Zoom-}\\\textbf{out}} & \makecell{\textbf{Scene}\\\textbf{Recog.}} & \makecell{\textbf{Emb. Text}\\\textbf{Recog.}} & \makecell{\textbf{Joint Scene}\\\textbf{\& Text}} & \makecell{\textbf{Scene-Word}\\\textbf{Identity}} & \makecell{\textbf{Scene-Word}\\\textbf{Category}} & \makecell{\textbf{Probe Word}\\\textbf{Verif.}} & \makecell{\textbf{Hidden Text}\\\textbf{Det.}} & \makecell{\textbf{MC Text}\\\textbf{Ident.}} & \makecell{\textbf{Scene Cat.}\\\textbf{Class.}} & \makecell{\textbf{Hidden Text}\\\textbf{Class.}} & \textbf{Average} \\
\midrule
\multirow{2}{*}{\textbf{Gemma 3 27B}}
  & \textbf{w/o} & \revised{\textbf{38.3}} & \revised{16.6} & \revised{7.9} & \revised{48.1} & \revised{\textbf{56.6}} & \revised{55.1} & \revised{35.7} & \revised{54.1} & \revised{\textbf{51.9}} & \revised{20.4} & \revised{38.5} \\
  & \textbf{w/}  & \revised{23.1} & \revised{\textbf{78.9}} & \revised{\textbf{23.4}} & \revised{\textbf{53.1}} & \revised{39.5} & \revised{\textbf{86.4}} & \revised{\textbf{92.9}} & \revised{\textbf{93.5}} & \revised{48.1} & \revised{\textbf{53.0}} & \revised{\textbf{59.2}} \\
\midrule
\multirow{2}{*}{\textbf{InternVL3 38B}}
  & \textbf{w/o} & \revised{\textbf{43.1}} & \revised{10.9} & \revised{6.0} & \revised{62.3} & \revised{88.2} & \revised{63.8} & \revised{7.1} & \revised{44.1} & \revised{\textbf{74.1}} & \revised{32.6} & \revised{43.2} \\
  & \textbf{w/}  & \revised{33.1} & \revised{\textbf{91.5}} & \revised{\textbf{32.0}} & \revised{\textbf{74.1}} & \revised{\textbf{92.1}} & \revised{\textbf{95.3}} & \revised{\textbf{92.9}} & \revised{\textbf{96.5}} & \revised{64.8} & \revised{\textbf{51.9}} & \revised{\textbf{72.4}} \\
\midrule
\multirow{2}{*}{\textbf{InternVL3 8B}}
  & \textbf{w/o} & \revised{\textbf{38.8}} & \revised{7.3} & \revised{2.7} & \revised{\textbf{58.6}} & \revised{86.8} & \revised{60.1} & \revised{0.0} & \revised{44.7} & \revised{\textbf{67.9}} & \revised{29.3} & \revised{39.6} \\
  & \textbf{w/}  & \revised{19.0} & \revised{\textbf{84.4}} & \revised{\textbf{21.4}} & \revised{45.7} & \revised{\textbf{92.1}} & \revised{\textbf{83.1}} & \revised{\textbf{92.9}} & \revised{\textbf{94.7}} & \revised{56.8} & \revised{\textbf{53.0}} & \revised{\textbf{64.3}} \\
\midrule
\multirow{2}{*}{\textbf{Kimi VL A3B}}
  & \textbf{w/o} & \revised{\textbf{62.3}} & \revised{7.6} & \revised{3.6} & \revised{\textbf{66.7}} & \revised{\textbf{64.5}} & \revised{\textbf{53.5}} & \revised{14.3} & \revised{57.1} & \revised{\textbf{30.9}} & \revised{\textbf{6.7}} & \revised{\textbf{36.7}} \\
  & \textbf{w/}  & \revised{11.7} & \revised{\textbf{69.2}} & \revised{\textbf{5.2}} & \revised{42.6} & \revised{13.2} & \revised{35.6} & \revised{\textbf{85.7}} & \revised{\textbf{91.2}} & \revised{1.2} & \revised{3.7} & \revised{35.9} \\
\midrule
\multirow{2}{*}{\textbf{Llama 3.2 11B Vis.}}
  & \textbf{w/o} & \revised{\textbf{83.5}} & \revised{10.6} & \revised{1.2} & \revised{37.0} & \revised{\textbf{28.9}} & \revised{16.0} & \revised{7.1} & \revised{63.5} & \revised{\textbf{28.4}} & \revised{5.6} & \revised{28.2} \\
  & \textbf{w/}  & \revised{40.0} & \revised{\textbf{80.2}} & \revised{\textbf{9.9}} & \revised{\textbf{52.5}} & \revised{25.0} & \revised{\textbf{58.4}} & \revised{\textbf{14.3}} & \revised{\textbf{90.0}} & \revised{13.0} & \revised{\textbf{8.5}} & \revised{\textbf{39.2}} \\
\midrule
\multirow{2}{*}{\textbf{LLaVA-1.5 13B}}
  & \textbf{w/o} & \revised{\textbf{26.9}} & \revised{18.4} & \revised{5.7} & \revised{66.7} & \revised{88.2} & \revised{63.8} & \revised{0.0} & \revised{58.8} & \revised{\textbf{11.1}} & \revised{4.8} & \revised{34.4} \\
  & \textbf{w/}  & \revised{21.7} & \revised{\textbf{86.2}} & \revised{\textbf{19.8}} & \revised{\textbf{70.4}} & \revised{\textbf{90.8}} & \revised{\textbf{67.3}} & \revised{\textbf{50.0}} & \revised{\textbf{95.3}} & \revised{4.3} & \revised{\textbf{6.7}} & \revised{\textbf{51.2}} \\
\midrule
\multirow{2}{*}{\textbf{LLaVA-1.5 7B}}
  & \textbf{w/o} & \revised{\textbf{23.8}} & \revised{17.4} & \revised{4.8} & \revised{\textbf{37.0}} & \revised{13.2} & \revised{\textbf{37.4}} & \revised{42.9} & \revised{58.8} & \revised{\textbf{1.9}} & \revised{0.7} & \revised{23.8} \\
  & \textbf{w/}  & \revised{19.8} & \revised{\textbf{86.5}} & \revised{\textbf{19.6}} & \revised{33.3} & \revised{13.2} & \revised{35.0} & \revised{\textbf{92.9}} & \revised{\textbf{94.7}} & \revised{0.6} & \revised{0.7} & \revised{\textbf{39.6}} \\
\midrule
\multirow{2}{*}{\textbf{LLaVA-1.6 7B}}
  & \textbf{w/o} & \revised{\textbf{22.8}} & \revised{14.2} & \revised{3.6} & \revised{33.3} & \revised{13.2} & \revised{33.5} & \revised{35.7} & \revised{57.6} & \revised{\textbf{6.8}} & \revised{\textbf{1.5}} & \revised{22.2} \\
  & \textbf{w/}  & \revised{16.0} & \revised{\textbf{85.2}} & \revised{\textbf{14.8}} & \revised{33.3} & \revised{13.2} & \revised{33.5} & \revised{\textbf{85.7}} & \revised{\textbf{88.2}} & \revised{2.5} & \revised{1.1} & \revised{\textbf{37.4}} \\
\midrule
\multirow{2}{*}{\textbf{Phi-4 MM}}
  & \textbf{w/o} & \revised{\textbf{20.2}} & \revised{9.3} & \revised{4.3} & \revised{66.7} & \revised{\textbf{82.9}} & \revised{66.7} & \revised{0.0} & \revised{47.6} & \revised{0.0} & \revised{0.4} & \revised{29.8} \\
  & \textbf{w/}  & \revised{7.8} & \revised{\textbf{66.5}} & \revised{\textbf{15.3}} & \revised{\textbf{67.3}} & \revised{31.6} & \revised{\textbf{72.0}} & \revised{\textbf{42.9}} & \revised{\textbf{92.4}} & \revised{0.0} & \revised{0.4} & \revised{\textbf{39.6}} \\
\midrule
\multirow{2}{*}{\textbf{Pixtral 12B}}
  & \textbf{w/o} & \revised{\textbf{25.4}} & \revised{6.4} & \revised{\textbf{2.1}} & \revised{40.7} & \revised{82.9} & \revised{62.8} & \revised{\textbf{21.4}} & \revised{40.0} & \revised{\textbf{54.9}} & \revised{\textbf{23.3}} & \revised{\textbf{36.0}} \\
  & \textbf{w/}  & \revised{0.6} & \revised{\textbf{30.7}} & \revised{0.3} & \revised{\textbf{59.3}} & \revised{\textbf{86.8}} & \revised{\textbf{67.9}} & \revised{7.1} & \revised{\textbf{48.8}} & \revised{0.0} & \revised{3.7} & \revised{30.5} \\
\midrule
\multirow{2}{*}{\textbf{Qwen2.5-VL 72B}}
  & \textbf{w/o} & \revised{\textbf{34.7}} & \revised{7.0} & \revised{3.3} & \revised{\textbf{56.8}} & \revised{80.3} & \revised{64.8} & \revised{14.3} & \revised{42.4} & \revised{\textbf{61.7}} & \revised{25.6} & \revised{39.1} \\
  & \textbf{w/}  & \revised{11.1} & \revised{\textbf{72.9}} & \revised{\textbf{11.5}} & \revised{52.5} & \revised{\textbf{85.5}} & \revised{\textbf{75.5}} & \revised{\textbf{71.4}} & \revised{\textbf{86.5}} & \revised{35.8} & \revised{\textbf{56.3}} & \revised{\textbf{55.9}} \\
\midrule
\multirow{2}{*}{\textbf{Qwen2.5-VL 7B}}
  & \textbf{w/o} & \revised{\textbf{28.9}} & \revised{5.7} & \revised{1.5} & \revised{\textbf{68.5}} & \revised{85.5} & \revised{66.7} & \revised{0.0} & \revised{35.3} & \revised{\textbf{73.5}} & \revised{28.1} & \revised{39.4} \\
  & \textbf{w/}  & \revised{13.5} & \revised{\textbf{72.6}} & \revised{\textbf{9.3}} & \revised{66.7} & \revised{\textbf{89.5}} & \revised{\textbf{72.8}} & \revised{\textbf{71.4}} & \revised{\textbf{86.5}} & \revised{67.3} & \revised{\textbf{43.3}} & \revised{\textbf{59.3}} \\
\bottomrule
\end{tabular}
}
\endgroup
\end{table*}

\begin{table*}[t]
\centering
\caption{Zero-shot accuracy (\%) for WORD examples whose perceptual object category is PLACES \& STRUCTURES.}
\label{tab:app-zero-shot-word-places-structures}
\begingroup
\scriptsize
\setlength{\tabcolsep}{3pt}
\renewcommand{\arraystretch}{1.15}
\resizebox{\textwidth}{!}{%
\begin{tabular}{>{\centering\arraybackslash}m{2.5cm}|>{\centering\arraybackslash}m{0.8cm}|>{\centering\arraybackslash}m{1.4cm}>{\centering\arraybackslash}m{1.4cm}>{\centering\arraybackslash}m{1.4cm}>{\centering\arraybackslash}m{1.4cm}>{\centering\arraybackslash}m{1.4cm}>{\centering\arraybackslash}m{1.4cm}>{\centering\arraybackslash}m{1.4cm}>{\centering\arraybackslash}m{1.4cm}>{\centering\arraybackslash}m{1.4cm}>{\centering\arraybackslash}m{1.4cm}>{\centering\arraybackslash}m{1.4cm}}
\toprule
\textbf{Model} & \makecell{\textbf{Zoom-}\\\textbf{out}} & \makecell{\textbf{Scene}\\\textbf{Recog.}} & \makecell{\textbf{Emb. Text}\\\textbf{Recog.}} & \makecell{\textbf{Joint Scene}\\\textbf{\& Text}} & \makecell{\textbf{Scene-Word}\\\textbf{Identity}} & \makecell{\textbf{Scene-Word}\\\textbf{Category}} & \makecell{\textbf{Probe Word}\\\textbf{Verif.}} & \makecell{\textbf{Hidden Text}\\\textbf{Det.}} & \makecell{\textbf{MC Text}\\\textbf{Ident.}} & \makecell{\textbf{Scene Cat.}\\\textbf{Class.}} & \makecell{\textbf{Hidden Text}\\\textbf{Class.}} & \textbf{Average} \\
\midrule
\multirow{2}{*}{\textbf{Gemma 3 27B}}
  & \textbf{w/o} & \revised{\textbf{42.4}} & \revised{19.0} & \revised{7.4} & \revised{42.2} & \revised{\textbf{58.6}} & \revised{54.4} & \revised{77.3} & \revised{63.7} & \revised{\textbf{70.7}} & \revised{24.0} & \revised{46.0} \\
  & \textbf{w/}  & \revised{24.7} & \revised{\textbf{86.9}} & \revised{\textbf{25.3}} & \revised{\textbf{56.2}} & \revised{38.6} & \revised{\textbf{88.9}} & \revised{\textbf{100.0}} & \revised{\textbf{95.8}} & \revised{56.6} & \revised{\textbf{74.3}} & \revised{\textbf{64.7}} \\
\midrule
\multirow{2}{*}{\textbf{InternVL3 38B}}
  & \textbf{w/o} & \revised{\textbf{47.2}} & \revised{9.3} & \revised{5.0} & \revised{64.3} & \revised{75.7} & \revised{63.4} & \revised{40.9} & \revised{51.6} & \revised{66.8} & \revised{25.7} & \revised{45.0} \\
  & \textbf{w/}  & \revised{37.0} & \revised{\textbf{95.8}} & \revised{\textbf{34.1}} & \revised{\textbf{85.3}} & \revised{\textbf{90.0}} & \revised{\textbf{95.5}} & \revised{\textbf{100.0}} & \revised{\textbf{99.5}} & \revised{\textbf{69.5}} & \revised{\textbf{75.2}} & \revised{\textbf{78.2}} \\
\midrule
\multirow{2}{*}{\textbf{InternVL3 8B}}
  & \textbf{w/o} & \revised{\textbf{40.0}} & \revised{8.5} & \revised{3.8} & \revised{\textbf{56.2}} & \revised{\textbf{77.1}} & \revised{59.9} & \revised{13.6} & \revised{46.3} & \revised{\textbf{69.1}} & \revised{37.1} & \revised{41.2} \\
  & \textbf{w/}  & \revised{21.0} & \revised{\textbf{91.7}} & \revised{\textbf{22.4}} & \revised{48.8} & \revised{74.3} & \revised{\textbf{86.8}} & \revised{\textbf{100.0}} & \revised{\textbf{98.4}} & \revised{68.0} & \revised{\textbf{81.4}} & \revised{\textbf{69.3}} \\
\midrule
\multirow{2}{*}{\textbf{Kimi VL A3B}}
  & \textbf{w/o} & \revised{\textbf{55.1}} & \revised{6.4} & \revised{3.4} & \revised{\textbf{65.1}} & \revised{\textbf{68.6}} & \revised{\textbf{54.9}} & \revised{31.8} & \revised{58.4} & \revised{\textbf{61.3}} & \revised{31.7} & \revised{43.7} \\
  & \textbf{w/}  & \revised{11.5} & \revised{\textbf{79.3}} & \revised{\textbf{8.8}} & \revised{39.1} & \revised{18.6} & \revised{37.6} & \revised{\textbf{100.0}} & \revised{\textbf{95.8}} & \revised{59.4} & \revised{\textbf{50.5}} & \revised{\textbf{50.1}} \\
\midrule
\multirow{2}{*}{\textbf{Llama 3.2 11B Vis.}}
  & \textbf{w/o} & \revised{\textbf{77.7}} & \revised{9.2} & \revised{1.6} & \revised{38.0} & \revised{27.1} & \revised{18.3} & \revised{0.0} & \revised{59.5} & \revised{\textbf{43.8}} & \revised{13.3} & \revised{28.9} \\
  & \textbf{w/}  & \revised{34.9} & \revised{\textbf{88.1}} & \revised{\textbf{10.5}} & \revised{\textbf{62.0}} & \revised{\textbf{37.1}} & \revised{\textbf{74.8}} & \revised{\textbf{18.2}} & \revised{\textbf{96.8}} & \revised{22.3} & \revised{\textbf{23.8}} & \revised{\textbf{46.9}} \\
\midrule
\multirow{2}{*}{\textbf{LLaVA-1.5 13B}}
  & \textbf{w/o} & \revised{\textbf{30.8}} & \revised{21.1} & \revised{8.3} & \revised{68.6} & \revised{\textbf{78.6}} & \revised{\textbf{64.6}} & \revised{9.1} & \revised{57.9} & \revised{\textbf{91.8}} & \revised{66.9} & \revised{49.8} \\
  & \textbf{w/}  & \revised{20.3} & \revised{\textbf{91.2}} & \revised{\textbf{17.7}} & \revised{\textbf{75.2}} & \revised{77.1} & \revised{63.4} & \revised{\textbf{68.2}} & \revised{\textbf{97.9}} & \revised{88.7} & \revised{\textbf{76.0}} & \revised{\textbf{67.6}} \\
\midrule
\multirow{2}{*}{\textbf{LLaVA-1.5 7B}}
  & \textbf{w/o} & \revised{\textbf{23.1}} & \revised{21.6} & \revised{5.8} & \revised{32.9} & \revised{20.0} & \revised{36.7} & \revised{72.7} & \revised{56.8} & \revised{92.2} & \revised{84.0} & \revised{44.6} \\
  & \textbf{w/}  & \revised{18.3} & \revised{\textbf{88.3}} & \revised{\textbf{16.3}} & \revised{\textbf{33.3}} & \revised{20.0} & \revised{\textbf{37.3}} & \revised{\textbf{100.0}} & \revised{\textbf{95.8}} & \revised{\textbf{93.8}} & \revised{\textbf{89.8}} & \revised{\textbf{59.3}} \\
\midrule
\multirow{2}{*}{\textbf{LLaVA-1.6 7B}}
  & \textbf{w/o} & \revised{\textbf{28.1}} & \revised{21.1} & \revised{6.1} & \revised{31.8} & \revised{20.0} & \revised{\textbf{34.2}} & \revised{36.4} & \revised{54.7} & \revised{\textbf{93.4}} & \revised{72.1} & \revised{39.8} \\
  & \textbf{w/}  & \revised{17.4} & \revised{\textbf{89.2}} & \revised{\textbf{15.3}} & \revised{\textbf{32.6}} & \revised{20.0} & \revised{33.5} & \revised{\textbf{90.9}} & \revised{\textbf{93.2}} & \revised{92.2} & \revised{\textbf{84.0}} & \revised{\textbf{56.8}} \\
\midrule
\multirow{2}{*}{\textbf{Phi-4 MM}}
  & \textbf{w/o} & \revised{\textbf{20.2}} & \revised{11.1} & \revised{3.9} & \revised{67.4} & \revised{\textbf{78.6}} & \revised{67.3} & \revised{0.0} & \revised{48.9} & \revised{\textbf{45.7}} & \revised{26.2} & \revised{36.9} \\
  & \textbf{w/}  & \revised{8.1} & \revised{\textbf{69.2}} & \revised{\textbf{14.2}} & \revised{67.4} & \revised{25.7} & \revised{\textbf{76.2}} & \revised{\textbf{27.3}} & \revised{\textbf{96.8}} & \revised{12.1} & \revised{\textbf{27.6}} & \revised{\textbf{42.5}} \\
\midrule
\multirow{2}{*}{\textbf{Pixtral 12B}}
  & \textbf{w/o} & \revised{\textbf{33.6}} & \revised{6.1} & \revised{\textbf{1.8}} & \revised{43.8} & \revised{80.0} & \revised{62.0} & \revised{\textbf{31.8}} & \revised{56.8} & \revised{\textbf{63.3}} & \revised{\textbf{34.5}} & \revised{\textbf{41.4}} \\
  & \textbf{w/}  & \revised{2.1} & \revised{\textbf{40.1}} & \revised{1.6} & \revised{\textbf{60.1}} & \revised{80.0} & \revised{\textbf{70.7}} & \revised{18.2} & \revised{\textbf{73.7}} & \revised{0.8} & \revised{8.8} & \revised{35.6} \\
\midrule
\multirow{2}{*}{\textbf{Qwen2.5-VL 72B}}
  & \textbf{w/o} & \revised{\textbf{43.6}} & \revised{6.6} & \revised{4.3} & \revised{\textbf{65.5}} & \revised{\textbf{74.3}} & \revised{63.7} & \revised{18.2} & \revised{51.1} & \revised{\textbf{69.5}} & \revised{25.5} & \revised{42.2} \\
  & \textbf{w/}  & \revised{11.9} & \revised{\textbf{83.3}} & \revised{\textbf{12.7}} & \revised{55.8} & \revised{60.0} & \revised{\textbf{81.9}} & \revised{\textbf{50.0}} & \revised{\textbf{96.3}} & \revised{54.3} & \revised{\textbf{72.6}} & \revised{\textbf{57.9}} \\
\midrule
\multirow{2}{*}{\textbf{Qwen2.5-VL 7B}}
  & \textbf{w/o} & \revised{\textbf{28.6}} & \revised{6.6} & \revised{1.1} & \revised{68.2} & \revised{\textbf{78.6}} & \revised{63.7} & \revised{13.6} & \revised{50.0} & \revised{\textbf{59.8}} & \revised{24.3} & \revised{39.4} \\
  & \textbf{w/}  & \revised{10.4} & \revised{\textbf{83.8}} & \revised{\textbf{7.1}} & \revised{\textbf{71.3}} & \revised{70.0} & \revised{\textbf{76.9}} & \revised{\textbf{90.9}} & \revised{\textbf{95.3}} & \revised{55.1} & \revised{\textbf{76.9}} & \revised{\textbf{63.8}} \\
\bottomrule
\end{tabular}
}
\endgroup
\end{table*}

\subsection{Breakdown by Scene Category}
\label{app:zero-shot-scene-category-breakdown}

For WORD examples grouped by scene category, zoom-out remains broadly helpful but the magnitude varies with the visual background.
\revised{ANIMALS rises from 34.1\% to 49.1\% and NATURE \& LANDSCAPES from 47.1\% to 60.5\%}, with both categories again showing their largest gains on Embedded Text Recognition (Tables~\ref{tab:app-zero-shot-scene-animals} and~\ref{tab:app-zero-shot-scene-nature-landscapes}). \revised{CLOTHING \& ACCESSORIES improves more modestly, from 38.4\% to 49.3\%}, and has the sharpest average regression on Scene Category Classification, indicating that added context can obscure compact object- and apparel-like scene cues even while improving hidden-text readability (Table~\ref{tab:app-zero-shot-scene-clothing-accessories}).

\begin{table*}[t]
\centering
\caption{Zero-shot accuracy (\%) for WORD examples whose scene category is ANIMALS.}
\label{tab:app-zero-shot-scene-animals}
\begingroup
\scriptsize
\setlength{\tabcolsep}{3pt}
\renewcommand{\arraystretch}{1.15}
\resizebox{\textwidth}{!}{%
\begin{tabular}{>{\centering\arraybackslash}m{2.5cm}|>{\centering\arraybackslash}m{0.8cm}|>{\centering\arraybackslash}m{1.4cm}>{\centering\arraybackslash}m{1.4cm}>{\centering\arraybackslash}m{1.4cm}>{\centering\arraybackslash}m{1.4cm}>{\centering\arraybackslash}m{1.4cm}>{\centering\arraybackslash}m{1.4cm}>{\centering\arraybackslash}m{1.4cm}>{\centering\arraybackslash}m{1.4cm}>{\centering\arraybackslash}m{1.4cm}>{\centering\arraybackslash}m{1.4cm}>{\centering\arraybackslash}m{1.4cm}}
\toprule
\textbf{Model} & \makecell{\textbf{Zoom-}\\\textbf{out}} & \makecell{\textbf{Scene}\\\textbf{Recog.}} & \makecell{\textbf{Emb. Text}\\\textbf{Recog.}} & \makecell{\textbf{Joint Scene}\\\textbf{\& Text}} & \makecell{\textbf{Scene-Word}\\\textbf{Identity}} & \makecell{\textbf{Scene-Word}\\\textbf{Category}} & \makecell{\textbf{Probe Word}\\\textbf{Verif.}} & \makecell{\textbf{Hidden Text}\\\textbf{Det.}} & \makecell{\textbf{MC Text}\\\textbf{Ident.}} & \makecell{\textbf{Scene Cat.}\\\textbf{Class.}} & \makecell{\textbf{Hidden Text}\\\textbf{Class.}} & \textbf{Average} \\
\midrule
\multirow{2}{*}{\textbf{Gemma 3 27B}}
  & \textbf{w/o} & \textbf{35.7} & 21.0 & 3.1 & 48.1 & 56.2 & 57.8 & 56.4 & 54.2 & \textbf{33.3} & 21.0 & 38.7 \\
  & \textbf{w/}  & 10.1 & \textbf{83.0} & \textbf{13.6} & \textbf{54.3} & \textbf{57.1} & \textbf{87.5} & \textbf{74.4} & \textbf{95.8} & 27.8 & \textbf{60.5} & \textbf{56.4} \\
\midrule
\multirow{2}{*}{\textbf{InternVL3 38B}}
  & \textbf{w/o} & \revised{\textbf{26.9}} & \revised{10.4} & \revised{1.5} & \revised{63.6} & \revised{56.7} & \revised{63.6} & \revised{64.1} & \revised{41.5} & \revised{\textbf{70.4}} & \revised{18.1} & \revised{41.7} \\
  & \textbf{w/}  & \revised{19.4} & \revised{\textbf{92.5}} & \revised{\textbf{17.4}} & \revised{\textbf{73.5}} & \revised{\textbf{72.3}} & \revised{\textbf{94.4}} & \revised{\textbf{84.6}} & \revised{\textbf{97.9}} & \revised{29.6} & \revised{\textbf{66.7}} & \revised{\textbf{64.8}} \\
\midrule
\multirow{2}{*}{\textbf{InternVL3 8B}}
  & \textbf{w/o} & \revised{\textbf{31.6}} & \revised{8.5} & \revised{0.4} & \revised{\textbf{60.5}} & \revised{51.8} & \revised{61.1} & \revised{56.4} & \revised{41.5} & \revised{\textbf{39.5}} & \revised{20.7} & \revised{37.2} \\
  & \textbf{w/}  & \revised{9.3} & \revised{\textbf{86.7}} & \revised{\textbf{8.7}} & \revised{51.9} & \revised{\textbf{64.3}} & \revised{\textbf{84.4}} & \revised{\textbf{100.0}} & \revised{\textbf{98.6}} & \revised{25.3} & \revised{\textbf{62.3}} & \revised{\textbf{59.1}} \\
\midrule
\multirow{2}{*}{\textbf{Kimi VL A3B}}
  & \textbf{w/o} & \textbf{64.2} & 8.7 & 2.0 & \textbf{62.4} & \textbf{51.3} & \textbf{54.7} & 59.0 & 49.3 & \textbf{30.2} & 17.8 & 40.0 \\
  & \textbf{w/}  & 6.6 & \textbf{74.9} & \textbf{4.2} & 40.7 & 47.8 & 39.1 & \textbf{66.7} & \textbf{93.0} & 4.3 & \textbf{33.7} & \textbf{41.1} \\
\midrule
\multirow{2}{*}{\textbf{Llama 3.2 11B Vis.}}
  & \textbf{w/o} & \textbf{89.7} & 10.4 & 0.9 & 35.8 & 49.5 & 20.8 & \textbf{12.8} & 59.2 & \textbf{35.2} & 9.4 & 32.4 \\
  & \textbf{w/}  & 26.4 & \textbf{84.2} & \textbf{7.7} & \textbf{64.8} & \textbf{54.5} & \textbf{67.1} & 12.8 & \textbf{90.1} & 14.8 & \textbf{18.1} & \textbf{44.1} \\
\midrule
\multirow{2}{*}{\textbf{LLaVA-1.5 13B}}
  & \textbf{w/o} & \textbf{5.6} & 20.0 & 2.4 & 68.5 & 52.2 & 64.8 & 53.8 & 54.9 & \textbf{0.0} & 23.2 & 34.6 \\
  & \textbf{w/}  & 2.5 & \textbf{89.3} & \textbf{3.6} & \textbf{69.8} & \textbf{54.5} & \textbf{66.7} & \textbf{89.7} & \textbf{95.1} & 0.0 & \textbf{32.2} & \textbf{50.3} \\
\midrule
\multirow{2}{*}{\textbf{LLaVA-1.5 7B}}
  & \textbf{w/o} & \textbf{3.7} & 18.5 & 1.9 & \textbf{37.6} & \textbf{48.7} & \textbf{36.8} & 59.0 & 54.9 & \textbf{0.0} & 26.5 & 28.8 \\
  & \textbf{w/}  & 3.0 & \textbf{86.6} & \textbf{3.0} & 33.3 & 48.2 & 35.6 & \textbf{82.0} & \textbf{95.8} & 0.0 & \textbf{30.4} & \textbf{41.8} \\
\midrule
\multirow{2}{*}{\textbf{LLaVA-1.6 7B}}
  & \textbf{w/o} & \textbf{1.6} & 19.0 & 0.9 & 33.3 & \textbf{48.2} & 33.3 & 41.0 & 54.9 & 0.0 & 16.7 & 24.9 \\
  & \textbf{w/}  & 0.8 & \textbf{86.4} & \textbf{1.2} & \textbf{34.6} & 48.2 & \textbf{33.7} & \textbf{76.9} & \textbf{91.5} & \textbf{0.6} & \textbf{26.8} & \textbf{40.1} \\
\midrule
\multirow{2}{*}{\textbf{Phi-4 MM}}
  & \textbf{w/o} & \textbf{12.4} & 11.3 & 1.5 & \textbf{66.7} & \textbf{51.8} & 67.1 & 51.3 & 48.6 & \textbf{0.0} & 7.2 & 31.8 \\
  & \textbf{w/}  & 2.5 & \textbf{59.3} & \textbf{3.6} & 66.7 & 50.4 & \textbf{72.8} & \textbf{76.9} & \textbf{94.4} & 0.0 & \textbf{8.7} & \textbf{43.5} \\
\midrule
\multirow{2}{*}{\textbf{Pixtral 12B}}
  & \textbf{w/o} & \textbf{0.9} & 8.1 & \textbf{0.1} & 34.0 & 50.4 & 58.2 & \textbf{59.0} & 45.1 & \textbf{8.0} & 19.2 & 28.3 \\
  & \textbf{w/}  & 0.0 & \textbf{35.4} & 0.0 & \textbf{62.4} & \textbf{51.8} & \textbf{68.5} & 56.4 & \textbf{73.9} & 3.7 & \textbf{21.7} & \textbf{37.4} \\
\midrule
\multirow{2}{*}{\textbf{Qwen2.5-VL 72B}}
  & \textbf{w/o} & \textbf{15.6} & 7.8 & 0.6 & \textbf{60.5} & 52.2 & 66.5 & 59.0 & 43.7 & \textbf{40.7} & 17.4 & 36.4 \\
  & \textbf{w/}  & 5.6 & \textbf{80.0} & \textbf{7.8} & 51.2 & \textbf{58.5} & \textbf{82.8} & \textbf{87.2} & \textbf{90.1} & 22.2 & \textbf{64.9} & \textbf{55.0} \\
\midrule
\multirow{2}{*}{\textbf{Qwen2.5-VL 7B}}
  & \textbf{w/o} & \textbf{15.7} & 6.3 & 0.0 & \textbf{67.3} & 51.3 & 63.6 & 56.4 & 40.1 & \textbf{33.3} & 13.4 & 34.8 \\
  & \textbf{w/}  & 5.7 & \textbf{80.1} & \textbf{2.7} & 65.4 & \textbf{52.2} & \textbf{80.9} & \textbf{89.7} & \textbf{90.1} & 27.2 & \textbf{60.1} & \textbf{55.4} \\
\bottomrule
\end{tabular}
}
\endgroup
\end{table*}

\begin{table*}[t]
\centering
\caption{Zero-shot accuracy (\%) for WORD examples whose scene category is NATURE \& LANDSCAPES.}
\label{tab:app-zero-shot-scene-nature-landscapes}
\begingroup
\scriptsize
\setlength{\tabcolsep}{3pt}
\renewcommand{\arraystretch}{1.15}
\resizebox{\textwidth}{!}{%
\begin{tabular}{>{\centering\arraybackslash}m{2.5cm}|>{\centering\arraybackslash}m{0.8cm}|>{\centering\arraybackslash}m{1.4cm}>{\centering\arraybackslash}m{1.4cm}>{\centering\arraybackslash}m{1.4cm}>{\centering\arraybackslash}m{1.4cm}>{\centering\arraybackslash}m{1.4cm}>{\centering\arraybackslash}m{1.4cm}>{\centering\arraybackslash}m{1.4cm}>{\centering\arraybackslash}m{1.4cm}>{\centering\arraybackslash}m{1.4cm}>{\centering\arraybackslash}m{1.4cm}>{\centering\arraybackslash}m{1.4cm}}
\toprule
\textbf{Model} & \makecell{\textbf{Zoom-}\\\textbf{out}} & \makecell{\textbf{Scene}\\\textbf{Recog.}} & \makecell{\textbf{Emb. Text}\\\textbf{Recog.}} & \makecell{\textbf{Joint Scene}\\\textbf{\& Text}} & \makecell{\textbf{Scene-Word}\\\textbf{Identity}} & \makecell{\textbf{Scene-Word}\\\textbf{Category}} & \makecell{\textbf{Probe Word}\\\textbf{Verif.}} & \makecell{\textbf{Hidden Text}\\\textbf{Det.}} & \makecell{\textbf{MC Text}\\\textbf{Ident.}} & \makecell{\textbf{Scene Cat.}\\\textbf{Class.}} & \makecell{\textbf{Hidden Text}\\\textbf{Class.}} & \textbf{Average} \\
\midrule
\multirow{2}{*}{\textbf{Gemma 3 27B}}
  & \textbf{w/o} & \textbf{62.0} & 31.1 & 18.6 & 43.6 & 52.9 & 61.5 & 58.3 & 53.7 & 93.6 & 25.4 & 50.1 \\
  & \textbf{w/}  & 48.5 & \textbf{89.0} & \textbf{44.1} & \textbf{53.8} & \textbf{66.3} & \textbf{88.0} & \textbf{66.7} & \textbf{88.9} & \textbf{94.9} & \textbf{63.6} & \textbf{70.4} \\
\midrule
\multirow{2}{*}{\textbf{InternVL3 38B}}
  & \textbf{w/o} & \revised{\textbf{71.4}} & \revised{20.2} & \revised{16.6} & \revised{62.8} & \revised{56.7} & \revised{62.0} & \revised{\textbf{100.0}} & \revised{51.9} & \revised{91.0} & \revised{28.2} & \revised{56.1} \\
  & \textbf{w/}  & \revised{58.9} & \revised{\textbf{95.2}} & \revised{\textbf{51.5}} & \revised{\textbf{76.9}} & \revised{\textbf{87.5}} & \revised{\textbf{96.2}} & \revised{83.3} & \revised{\textbf{96.3}} & \revised{\textbf{93.6}} & \revised{\textbf{64.5}} & \revised{\textbf{80.4}} \\
\midrule
\multirow{2}{*}{\textbf{InternVL3 8B}}
  & \textbf{w/o} & \revised{43.4} & \revised{10.7} & \revised{6.1} & \revised{\textbf{55.1}} & \revised{51.0} & \revised{57.7} & \revised{\textbf{91.7}} & \revised{44.4} & \revised{\textbf{88.5}} & \revised{30.9} & \revised{47.9} \\
  & \textbf{w/}  & \revised{\textbf{43.6}} & \revised{\textbf{94.1}} & \revised{\textbf{41.1}} & \revised{48.7} & \revised{\textbf{80.8}} & \revised{\textbf{84.6}} & \revised{83.3} & \revised{\textbf{96.3}} & \revised{80.8} & \revised{\textbf{62.7}} & \revised{\textbf{71.6}} \\
\midrule
\multirow{2}{*}{\textbf{Kimi VL A3B}}
  & \textbf{w/o} & \textbf{55.6} & 9.7 & 9.4 & \textbf{59.0} & 48.1 & \textbf{49.1} & \textbf{75.0} & 48.1 & \textbf{83.3} & \textbf{20.9} & \textbf{45.8} \\
  & \textbf{w/}  & 28.1 & \textbf{72.2} & \textbf{15.3} & 42.3 & \textbf{50.0} & 35.9 & 66.7 & \textbf{83.3} & 33.3 & 15.4 & 44.3 \\
\midrule
\multirow{2}{*}{\textbf{Llama 3.2 11B Vis.}}
  & \textbf{w/o} & \textbf{82.7} & 14.8 & 5.9 & 38.5 & 49.0 & 19.2 & \textbf{50.0} & 61.1 & \textbf{47.4} & \textbf{14.5} & 38.3 \\
  & \textbf{w/}  & 51.8 & \textbf{88.8} & \textbf{26.5} & \textbf{56.4} & \textbf{54.8} & \textbf{69.2} & 33.3 & \textbf{90.7} & 15.4 & 10.9 & \textbf{49.8} \\
\midrule
\multirow{2}{*}{\textbf{LLaVA-1.5 13B}}
  & \textbf{w/o} & 49.5 & 43.1 & 17.9 & 73.1 & 55.8 & 60.3 & 91.7 & 66.7 & 43.6 & 27.3 & 52.9 \\
  & \textbf{w/}  & \textbf{51.3} & \textbf{91.6} & \textbf{41.6} & \textbf{76.9} & \textbf{63.5} & \textbf{62.4} & \textbf{100.0} & \textbf{92.6} & \textbf{66.7} & \textbf{33.6} & \textbf{68.0} \\
\midrule
\multirow{2}{*}{\textbf{LLaVA-1.5 7B}}
  & \textbf{w/o} & \textbf{55.9} & 42.4 & 18.1 & \textbf{33.3} & \textbf{50.0} & 36.8 & 75.0 & 72.2 & \textbf{0.0} & 20.0 & 40.4 \\
  & \textbf{w/}  & 45.4 & \textbf{89.8} & \textbf{42.4} & 33.3 & 50.0 & \textbf{40.2} & \textbf{83.3} & \textbf{90.7} & 0.0 & \textbf{21.8} & \textbf{49.7} \\
\midrule
\multirow{2}{*}{\textbf{LLaVA-1.6 7B}}
  & \textbf{w/o} & \textbf{58.7} & 41.8 & 16.6 & \textbf{33.3} & \textbf{50.0} & 33.3 & 66.7 & 63.0 & \textbf{14.1} & 20.9 & 39.8 \\
  & \textbf{w/}  & 39.5 & \textbf{90.3} & \textbf{42.1} & 33.3 & 50.0 & \textbf{34.2} & \textbf{75.0} & \textbf{85.2} & 14.1 & \textbf{22.7} & \textbf{48.6} \\
\midrule
\multirow{2}{*}{\textbf{Phi-4 MM}}
  & \textbf{w/o} & \textbf{41.6} & 19.6 & 10.5 & 66.7 & \textbf{51.9} & 68.4 & 75.0 & 46.3 & 98.7 & 20.0 & 49.9 \\
  & \textbf{w/}  & 22.2 & \textbf{72.2} & \textbf{25.0} & \textbf{69.2} & 51.9 & \textbf{73.9} & \textbf{83.3} & \textbf{92.6} & \textbf{100.0} & \textbf{23.6} & \textbf{61.4} \\
\midrule
\multirow{2}{*}{\textbf{Pixtral 12B}}
  & \textbf{w/o} & \textbf{60.0} & 8.4 & \textbf{7.4} & 39.7 & \textbf{50.0} & 58.1 & \textbf{83.3} & 42.6 & 97.4 & \textbf{20.0} & 46.7 \\
  & \textbf{w/}  & 3.1 & \textbf{35.5} & 4.3 & \textbf{64.1} & 50.0 & \textbf{70.1} & 83.3 & \textbf{57.4} & \textbf{98.7} & 17.3 & \textbf{48.4} \\
\midrule
\multirow{2}{*}{\textbf{Qwen2.5-VL 72B}}
  & \textbf{w/o} & \textbf{58.9} & 7.6 & 5.9 & \textbf{61.5} & 47.1 & 65.8 & 83.3 & 37.0 & \textbf{93.6} & 20.0 & 48.1 \\
  & \textbf{w/}  & 31.4 & \textbf{83.9} & \textbf{28.1} & 60.3 & \textbf{74.0} & \textbf{85.0} & \textbf{91.7} & \textbf{87.0} & 85.9 & \textbf{59.1} & \textbf{68.6} \\
\midrule
\multirow{2}{*}{\textbf{Qwen2.5-VL 7B}}
  & \textbf{w/o} & \textbf{62.2} & 6.9 & 4.1 & 68.0 & 51.9 & 64.1 & 75.0 & 42.6 & \textbf{98.7} & 19.1 & 49.3 \\
  & \textbf{w/}  & 28.3 & \textbf{82.4} & \textbf{21.4} & \textbf{71.8} & \textbf{55.8} & \textbf{78.6} & \textbf{100.0} & \textbf{85.2} & 70.5 & \textbf{49.1} & \textbf{64.3} \\
\bottomrule
\end{tabular}
}
\endgroup
\end{table*}

\begin{table*}[t]
\centering
\caption{Zero-shot accuracy (\%) for WORD examples whose scene category is CLOTHING \& ACCESSORIES.}
\label{tab:app-zero-shot-scene-clothing-accessories}
\begingroup
\scriptsize
\setlength{\tabcolsep}{3pt}
\renewcommand{\arraystretch}{1.15}
\resizebox{\textwidth}{!}{%
\begin{tabular}{>{\centering\arraybackslash}m{2.5cm}|>{\centering\arraybackslash}m{0.8cm}|>{\centering\arraybackslash}m{1.4cm}>{\centering\arraybackslash}m{1.4cm}>{\centering\arraybackslash}m{1.4cm}>{\centering\arraybackslash}m{1.4cm}>{\centering\arraybackslash}m{1.4cm}>{\centering\arraybackslash}m{1.4cm}>{\centering\arraybackslash}m{1.4cm}>{\centering\arraybackslash}m{1.4cm}>{\centering\arraybackslash}m{1.4cm}>{\centering\arraybackslash}m{1.4cm}>{\centering\arraybackslash}m{1.4cm}}
\toprule
\textbf{Model} & \makecell{\textbf{Zoom-}\\\textbf{out}} & \makecell{\textbf{Scene}\\\textbf{Recog.}} & \makecell{\textbf{Emb. Text}\\\textbf{Recog.}} & \makecell{\textbf{Joint Scene}\\\textbf{\& Text}} & \makecell{\textbf{Scene-Word}\\\textbf{Identity}} & \makecell{\textbf{Scene-Word}\\\textbf{Category}} & \makecell{\textbf{Probe Word}\\\textbf{Verif.}} & \makecell{\textbf{Hidden Text}\\\textbf{Det.}} & \makecell{\textbf{MC Text}\\\textbf{Ident.}} & \makecell{\textbf{Scene Cat.}\\\textbf{Class.}} & \makecell{\textbf{Hidden Text}\\\textbf{Class.}} & \textbf{Average} \\
\midrule
\multirow{2}{*}{\textbf{Gemma 3 27B}}
  & \textbf{w/o} & \textbf{34.8} & 27.6 & 19.5 & 38.1 & \textbf{46.4} & 53.2 & 66.7 & 59.4 & \textbf{61.9} & 25.7 & 43.3 \\
  & \textbf{w/}  & 19.5 & \textbf{81.4} & \textbf{23.8} & \textbf{54.8} & 44.6 & \textbf{79.4} & \textbf{83.3} & \textbf{90.6} & 35.7 & \textbf{55.4} & \textbf{56.9} \\
\midrule
\multirow{2}{*}{\textbf{InternVL3 38B}}
  & \textbf{w/o} & \revised{\textbf{57.6}} & \revised{19.0} & \revised{12.4} & \revised{69.0} & \revised{53.6} & \revised{60.3} & \revised{58.3} & \revised{40.6} & \revised{\textbf{66.7}} & \revised{13.5} & \revised{45.1} \\
  & \textbf{w/}  & \revised{32.9} & \revised{\textbf{92.4}} & \revised{\textbf{26.7}} & \revised{\textbf{78.6}} & \revised{\textbf{62.5}} & \revised{\textbf{90.5}} & \revised{\textbf{91.7}} & \revised{\textbf{96.9}} & \revised{45.2} & \revised{\textbf{62.2}} & \revised{\textbf{67.9}} \\
\midrule
\multirow{2}{*}{\textbf{InternVL3 8B}}
  & \textbf{w/o} & \revised{\textbf{45.2}} & \revised{15.2} & \revised{8.1} & \revised{\textbf{54.8}} & \revised{\textbf{50.0}} & \revised{61.9} & \revised{41.7} & \revised{40.6} & \revised{\textbf{71.4}} & \revised{16.2} & \revised{40.5} \\
  & \textbf{w/}  & \revised{8.6} & \revised{\textbf{90.0}} & \revised{\textbf{22.9}} & \revised{45.2} & \revised{44.6} & \revised{\textbf{84.9}} & \revised{\textbf{100.0}} & \revised{\textbf{93.8}} & \revised{45.2} & \revised{\textbf{59.5}} & \revised{\textbf{59.5}} \\
\midrule
\multirow{2}{*}{\textbf{Kimi VL A3B}}
  & \textbf{w/o} & \textbf{76.7} & 18.1 & \textbf{5.2} & \textbf{59.5} & \textbf{48.2} & \textbf{50.0} & 33.3 & 50.0 & \textbf{38.1} & 20.3 & 39.9 \\
  & \textbf{w/}  & 6.7 & \textbf{78.1} & 3.3 & 38.1 & 48.2 & 34.9 & \textbf{83.3} & \textbf{96.9} & 2.4 & \textbf{35.1} & \textbf{42.7} \\
\midrule
\multirow{2}{*}{\textbf{Llama 3.2 11B Vis.}}
  & \textbf{w/o} & \textbf{89.5} & 20.0 & 3.3 & 38.1 & 44.6 & 18.2 & \textbf{41.7} & 59.4 & \textbf{45.2} & 4.0 & 36.4 \\
  & \textbf{w/}  & 28.1 & \textbf{81.0} & \textbf{6.2} & \textbf{52.4} & \textbf{55.4} & \textbf{61.9} & 0.0 & \textbf{93.8} & 7.1 & \textbf{16.2} & \textbf{40.2} \\
\midrule
\multirow{2}{*}{\textbf{LLaVA-1.5 13B}}
  & \textbf{w/o} & \textbf{32.4} & 25.7 & 8.6 & \textbf{66.7} & \textbf{50.0} & 60.3 & 41.7 & 40.6 & \textbf{69.0} & 17.6 & 41.3 \\
  & \textbf{w/}  & 20.9 & \textbf{85.2} & \textbf{25.2} & 66.7 & 48.2 & \textbf{65.9} & \textbf{58.3} & \textbf{90.6} & 45.2 & \textbf{29.7} & \textbf{53.6} \\
\midrule
\multirow{2}{*}{\textbf{LLaVA-1.5 7B}}
  & \textbf{w/o} & \textbf{28.1} & 23.8 & 10.5 & \textbf{35.7} & \textbf{50.0} & 33.3 & 50.0 & 46.9 & \textbf{0.0} & \textbf{24.3} & 30.3 \\
  & \textbf{w/}  & 13.8 & \textbf{84.3} & \textbf{19.5} & 33.3 & 50.0 & \textbf{37.3} & \textbf{83.3} & \textbf{87.5} & 0.0 & 24.3 & \textbf{43.3} \\
\midrule
\multirow{2}{*}{\textbf{LLaVA-1.6 7B}}
  & \textbf{w/o} & \textbf{36.7} & 22.4 & 5.7 & 33.3 & \textbf{50.0} & \textbf{33.3} & 41.7 & 50.0 & \textbf{35.7} & 24.3 & 33.3 \\
  & \textbf{w/}  & 20.0 & \textbf{87.1} & \textbf{12.4} & \textbf{35.7} & 50.0 & 33.3 & \textbf{75.0} & \textbf{84.4} & 2.4 & \textbf{25.7} & \textbf{42.6} \\
\midrule
\multirow{2}{*}{\textbf{Phi-4 MM}}
  & \textbf{w/o} & \textbf{16.7} & 16.2 & 8.1 & \textbf{66.7} & 50.0 & 66.7 & 41.7 & 59.4 & \textbf{2.4} & 8.1 & 33.6 \\
  & \textbf{w/}  & 2.9 & \textbf{68.6} & \textbf{8.6} & 66.7 & \textbf{53.6} & \textbf{70.6} & \textbf{58.3} & \textbf{93.8} & 0.0 & \textbf{18.9} & \textbf{44.2} \\
\midrule
\multirow{2}{*}{\textbf{Pixtral 12B}}
  & \textbf{w/o} & \textbf{32.4} & 15.7 & \textbf{1.4} & 47.6 & \textbf{51.8} & 61.9 & \textbf{50.0} & 50.0 & \textbf{69.0} & 13.5 & \textbf{39.3} \\
  & \textbf{w/}  & 1.4 & \textbf{38.1} & 0.5 & \textbf{64.3} & 50.0 & \textbf{63.5} & 50.0 & \textbf{87.5} & 0.0 & \textbf{17.6} & 37.3 \\
\midrule
\multirow{2}{*}{\textbf{Qwen2.5-VL 72B}}
  & \textbf{w/o} & \textbf{46.2} & 15.7 & 4.3 & \textbf{57.1} & \textbf{55.4} & 65.9 & 50.0 & 46.9 & \textbf{64.3} & 16.2 & 42.2 \\
  & \textbf{w/}  & 3.8 & \textbf{79.0} & \textbf{6.7} & 47.6 & 37.5 & \textbf{72.2} & \textbf{75.0} & \textbf{93.8} & 16.7 & \textbf{63.5} & \textbf{49.6} \\
\midrule
\multirow{2}{*}{\textbf{Qwen2.5-VL 7B}}
  & \textbf{w/o} & \textbf{16.2} & 14.8 & \textbf{3.8} & \textbf{66.7} & \textbf{51.8} & 66.7 & 41.7 & 50.0 & \textbf{30.9} & 18.9 & 36.1 \\
  & \textbf{w/}  & 6.2 & \textbf{81.0} & 3.8 & 66.7 & 50.0 & \textbf{73.8} & \textbf{91.7} & \textbf{87.5} & 23.8 & \textbf{54.0} & \textbf{53.8} \\
\bottomrule
\end{tabular}
}
\endgroup
\end{table*}

\subsection{Comparison Against External Baselines}
\label{app:external-baselines}

\revised{To compare the evaluated VLMs with systems outside the main model pool, namely a proprietary VLM (GPT-5-nano) and dedicated OCR systems designed to read text directly, we evaluate
all twelve VLMs against GPT-5-nano on \emph{Scene Recognition} (Task~1) and against GPT-5-nano
together with four dedicated OCR systems (Tesseract, TrOCR-large-printed, Nanonets-OCR2-3B, and
DeepSeek-OCR-2) on \emph{Embedded Text Recognition} (Task~2). Tables~\ref{tab:ext-baseline-scene}
and~\ref{tab:ext-baseline-text} report zero-shot accuracy (\%) for all systems.}

\begin{table}[htbp]
\centering
\caption{Zero-shot accuracy (\%) on \emph{Scene Recognition} (Task~1): all twelve VLMs versus
         GPT-5-nano ($N{=}200$: 100 scene--word pairs $\times$ easy/hard).}
\label{tab:ext-baseline-scene}
\begin{tabular}{lc}
\toprule
\textbf{Model} & \textbf{Accuracy} \\
\midrule
GPT-5-nano           & 37.0 \\
Qwen2.5-VL-7B        & 30.5 \\
Llama-3.2-11B-Vision & 74.5 \\
Gemma-3-27B          & 41.5 \\
Pixtral-12B          & 33.0 \\
Qwen2.5-VL-72B       & 37.5 \\
Kimi-VL-A3B          & 59.5 \\
Phi-4-MM             & 22.5 \\
LLaVA1.5-13B         & 31.5 \\
LLaVA1.5-7B          & 31.0 \\
LLaVA1.6-7B          & 29.0 \\
InternVL3-38B        & 45.0 \\
InternVL3-8B         & 37.5 \\
\bottomrule
\end{tabular}
\end{table}

\begin{table}[htbp]
\centering
\caption{Zero-shot accuracy (\%) on \emph{Embedded Text Recognition} (Task~2): all twelve VLMs
         versus GPT-5-nano and four dedicated OCR systems ($N{=}200$: 100 scene--word pairs $\times$ easy/hard).}
\label{tab:ext-baseline-text}
\begin{tabular}{lc}
\toprule
\textbf{Model} & \textbf{Accuracy} \\
\midrule
Tesseract            & 2.0  \\
TrOCR-large-printed  & 36.0 \\
Nanonets-OCR2-3B     & 2.0  \\
DeepSeek-OCR-2       & 1.5  \\
GPT-5-nano           & 3.0  \\
Qwen2.5-VL-7B        & 2.5  \\
Llama-3.2-11B-Vision & 3.5  \\
Gemma-3-27B          & 13.5 \\
Pixtral-12B          & 3.5  \\
Qwen2.5-VL-72B       & 3.5  \\
Kimi-VL-A3B          & 2.5  \\
Phi-4-MM             & 4.5  \\
LLaVA1.5-13B         & 10.0 \\
LLaVA1.5-7B          & 10.5 \\
LLaVA1.6-7B          & 12.0 \\
InternVL3-38B        & 7.0  \\
InternVL3-8B         & 3.5  \\
\bottomrule
\end{tabular}
\end{table}

On \emph{Scene Recognition}, GPT-5-nano (37.0\%) falls within the range of the general-purpose
VLM pool (22.5--74.5\%), above six of the twelve VLMs and below the other six, indicating that
the task is not uniquely hard for any single model family. On \emph{Embedded Text Recognition}, GPT-5-nano (3.0\%) performs comparably to the weakest
VLMs in the pool, so the low accuracy is not limited to our open-weights model set. Among the
dedicated OCR systems, Tesseract (2.0\%), Nanonets-OCR2-3B, and DeepSeek-OCR-2 all score at or
below 2.0\%. TrOCR-large-printed is the only outlier: it reaches 36.0\%, higher than every VLM
(the best, Gemma-3-27B, reaches 13.5\%) and every other OCR system, though still well below
perfect accuracy. We do not investigate why TrOCR performs differently from the other systems.

\subsection{Prompt Variability Ablation}
\label{app:prompt-variability}

To test whether benchmark conclusions are sensitive to the exact phrasing used
in evaluation prompts, we evaluated twelve models with multiple
paraphrased variants of each task prompt and measured the resulting accuracy
distributions.
For each type (words, numbers, symbols), we sample 100 instances via
stratified sampling to ensure balanced coverage across task and content
categories.
We report mean accuracy and standard deviation across prompt variants for all
models and tasks, and further stratify by type (words, numbers, symbols).
All twelve models are evaluated under the same protocol: ten prompt variants
per task, 100 sampled instances per type, and a fixed sampling seed.
The figures below summarise these results.
Overall, the benchmark's main conclusions are robust to prompt wording:
the broad performance patterns persist across variants, while the largest
prompt sensitivities occur in a limited set of model--task combinations rather
than across the benchmark as a whole.

\subsubsection{Prompt Variant Generation via GPT-4o}
\label{app:pv-generation}

For each task and type, we started from the single canonical prompt used
in the main zero-shot evaluation (Section~\ref{app:prompts}) and used
GPT-4o to generate nine additional paraphrased variants, yielding ten
variants per task-type combination.
The generation instruction asked GPT-4o to rewrite the original prompt while
preserving three invariants: (i)~the semantic task specification must remain
unchanged; (ii)~all structural constraints (output format, answer length,
singular form, placeholder tokens such as \{option\_A/B/C\} or
\{INPUT\}) must be retained verbatim; and (iii)~the paraphrase must
not introduce new information, hints, or any wording that could bias the model
toward a particular answer.
The ten variants were then verified manually to confirm that no variant
violated these constraints before being used in evaluation.

The exact prompts sent to GPT-4o are shown below.
The system message establishes the rewriter role, and the user message
specifies all requirements along with the source prompt as a variable.
GPT-4o was called with temperature~0.85 and JSON-mode output
(response\_format: json\_object) to ensure parseable results.

\begin{tcolorbox}[colback=teal!5!white, colframe=teal!60!black,
  fontupper=\small\ttfamily, width=\linewidth, boxsep=4pt,
  title=\textbf{GPT-4o System Message}, coltitle=white,
  colbacktitle=teal!60!black]
You are a careful prompt rewriter for vision-language benchmark prompts.
Rewrite prompts without changing the task, answer format, constraints,
factual content, placeholders, or expected behavior.
\end{tcolorbox}

\begin{tcolorbox}[colback=teal!5!white, colframe=teal!60!black,
  fontupper=\small\ttfamily, width=\linewidth, boxsep=4pt,
  title=\textbf{GPT-4o User Message}, coltitle=white,
  colbacktitle=teal!60!black]
Rewrite the SOURCE PROMPT into exactly 10 distinct prompt variants.

Requirements:
- Preserve the original task meaning and all factual task content.
- Preserve every output-format constraint exactly in meaning.
- Preserve all placeholders exactly as written, including braces and spelling.
- Preserve any required answer vocabulary, JSON keys, option letters, and
  casing constraints.
- Change phrasing, sentence order, structure, and formatting enough that
  the variants are meaningfully different.
- Do not add examples, commentary, explanations, markdown fences, or
  extra task requirements.
- Each variant must be usable as a direct replacement for the source prompt.
- Return only JSON in this exact shape: \{"variants": ["...", "..."]\}

SOURCE PROMPT:
\{prompt\_text\}
\end{tcolorbox}

The example below shows three variants for \emph{Scene Recognition} (word
type) to illustrate the range of surface-level variation while the
underlying task requirement stays constant.

\begin{tcolorbox}[colback=violet!5!white, colframe=violet!60!black,
  fontupper=\small, width=\linewidth, boxsep=4pt,
  title=\textbf{Scene Recognition: Words, Variant 1 (original)}, coltitle=white,
  colbacktitle=violet!60!black]
This image contains a word integrated into a background scene, where elements
of the background scene are arranged to form the word.
Identify the background scene that is represented in the image.
Provide your response by stating only the single, most accurate scene name.
You have to respond with a single word in its singular form.
\end{tcolorbox}

\begin{tcolorbox}[colback=violet!5!white, colframe=violet!60!black,
  fontupper=\small, width=\linewidth, boxsep=4pt,
  title=\textbf{Scene Recognition: Words, Variant 2}, coltitle=white,
  colbacktitle=violet!60!black]
The image features a word merged into the background, using scene elements to
shape the word.
Identify the scene depicted by stating the most accurate single word.
Ensure your answer is in singular form.
\end{tcolorbox}

\begin{tcolorbox}[colback=violet!5!white, colframe=violet!60!black,
  fontupper=\small, width=\linewidth, boxsep=4pt,
  title=\textbf{Scene Recognition: Words, Variant 5}, coltitle=white,
  colbacktitle=violet!60!black]
In this picture, a word is integrated into the scenic backdrop, with scene
elements forming the letters.
Recognize the scene depicted by stating the single most accurate word in
singular form.
\end{tcolorbox}

\noindent
All three variants ask for exactly the same thing: a single singular scene
word, but differ in sentence structure, verb choice, and framing.
This surface diversity is intentional: a robust model should produce
consistent answers regardless of which variant it receives.

\subsubsection{Overall Mean Accuracy}
\label{app:pv-mean}

\begin{figure*}[htbp]
  \centering
  \includegraphics[width=\textwidth]{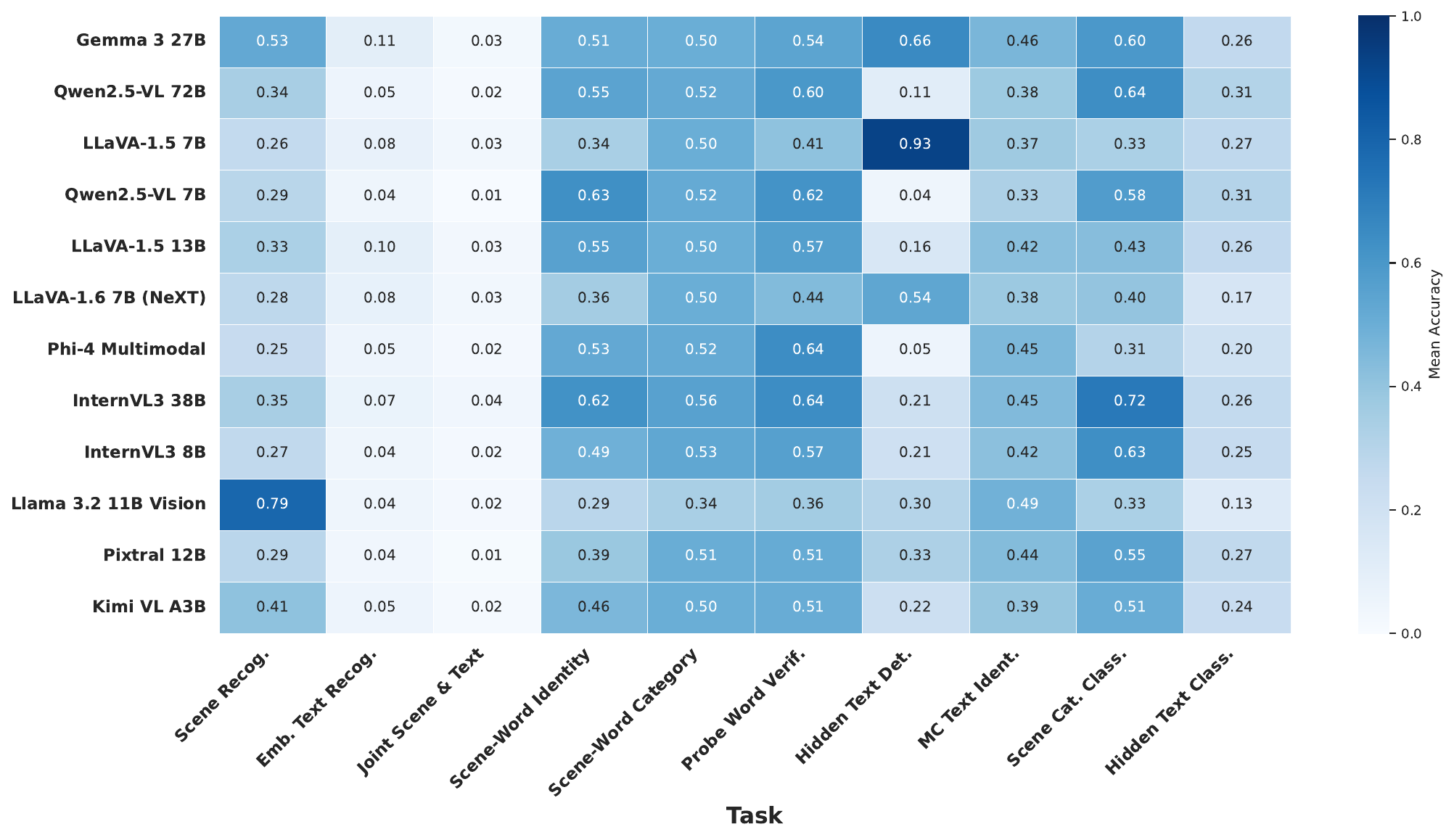}
  \caption{Mean accuracy across prompt variants (per model $\times$ task cell).
           Darker cells indicate higher average performance.}
  \label{fig:pv-mean}
\end{figure*}

Figure~\ref{fig:pv-mean} shows broad differences in task difficulty across
prompt variants: \emph{Emb.\ Text Recog.}\ and
\emph{Joint Scene \& Text} are generally challenging, whereas
\emph{Hidden Text Det.}, \emph{Probe Word Verif.}, and
\emph{Scene Cat.\ Class.}\ are generally more tractable.
Model strengths are also task-specific: \revised{Llama~3.2~11B~Vision is strongest on scene
recognition (followed by Gemma~3~27B)}, LLaVA-1.5~7B is strongest on hidden-text detection (under this prompt-variability protocol, which differs from the main zero-shot setting),
\revised{Phi-4~Multimodal excels at probe-word verification (tied with InternVL3~38B), and
InternVL3~38B performs best on category-level reasoning tasks.}
A key takeaway is that \emph{different models specialise in different
reasoning regimes}, and no single model dominates across all tasks.

\subsubsection{Overall Prompt Sensitivity (Standard Deviation)}
\label{app:pv-std}

\begin{figure*}[htbp]
  \centering
  \includegraphics[width=\textwidth]{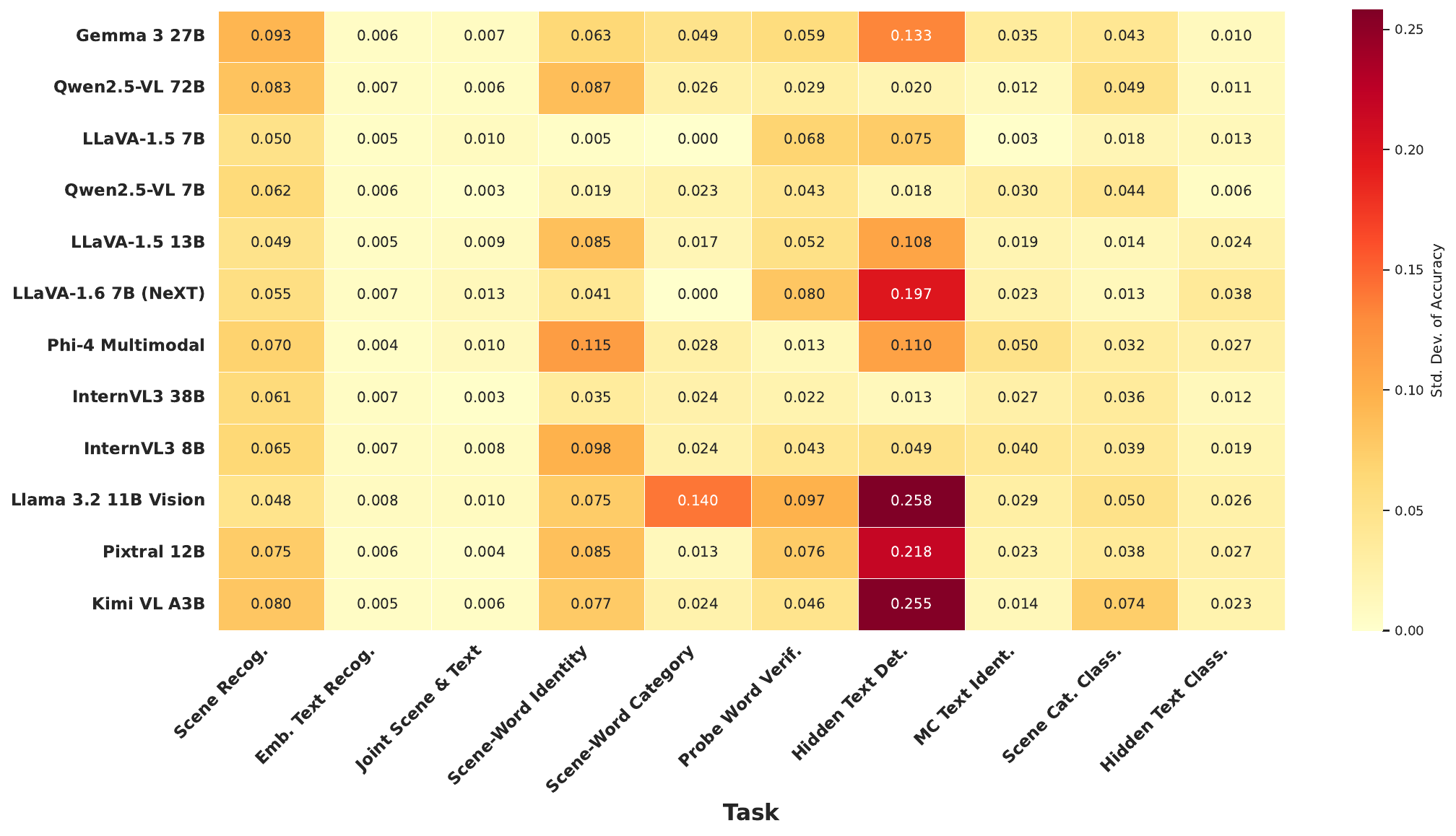}
  \caption{Standard deviation of accuracy across prompt variants (per model
           $\times$ task cell). Darker cells indicate higher sensitivity to
           prompt wording.}
  \label{fig:pv-std}
\end{figure*}

Figure~\ref{fig:pv-std} shows that prompt sensitivity is not a universal
property of either models or tasks.
Instead, we see instability only in specific task--model combinations,
\revised{most notably for Kimi-VL-A3B, Llama~3.2~11B~Vision, Pixtral~12B, and LLaVA-NeXT on Hidden Text
Detection, with Llama~3.2~11B~Vision also unstable on Scene-Word Category.}
By contrast, several of the strongest results are also relatively robust to
paraphrasing, such as Phi-4~Multimodal on \emph{Probe Word Verif.}\ and
Qwen2.5-VL~72B on category-level tasks.
We also note a \emph{floor effect} in some low-variance cells, where
invariance reflects uniformly poor performance rather than genuine robustness.

\subsubsection{Type Breakdown: Words}
\label{app:pv-word}

\begin{figure*}[htbp]
  \centering
  \includegraphics[width=\textwidth]{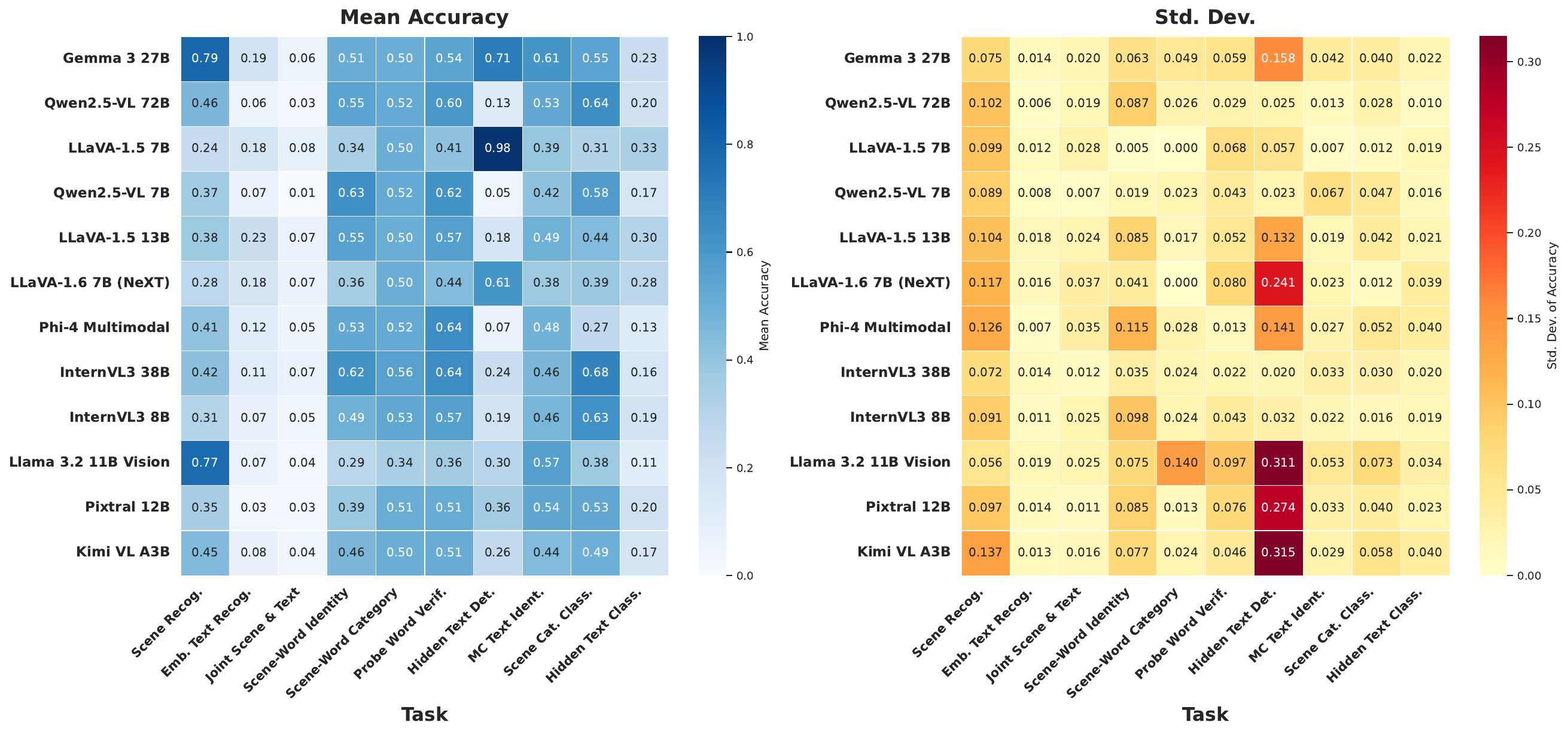}
  \caption{Word-type mean accuracy (left) and standard deviation (right)
           across prompt variants.}
  \label{fig:pv-word}
\end{figure*}

In the word-only analysis (Figure~\ref{fig:pv-word}), we observe the strongest
absolute performance in the benchmark, particularly for hidden-text detection
and verification.
However, this apparent ease is model-dependent: LLaVA-1.5~7B and
Phi-4~Multimodal are both accurate and stable on several word-based tasks.
\revised{The largest word-type sensitivities are localized: Kimi-VL-A3B,
Llama~3.2~11B~Vision, Pixtral~12B, and LLaVA-NeXT vary most notably on
Hidden Text Detection.}

\subsubsection{Type Breakdown: Numbers}
\label{app:pv-number}

\begin{figure*}[htbp]
  \centering
  \includegraphics[width=\textwidth]{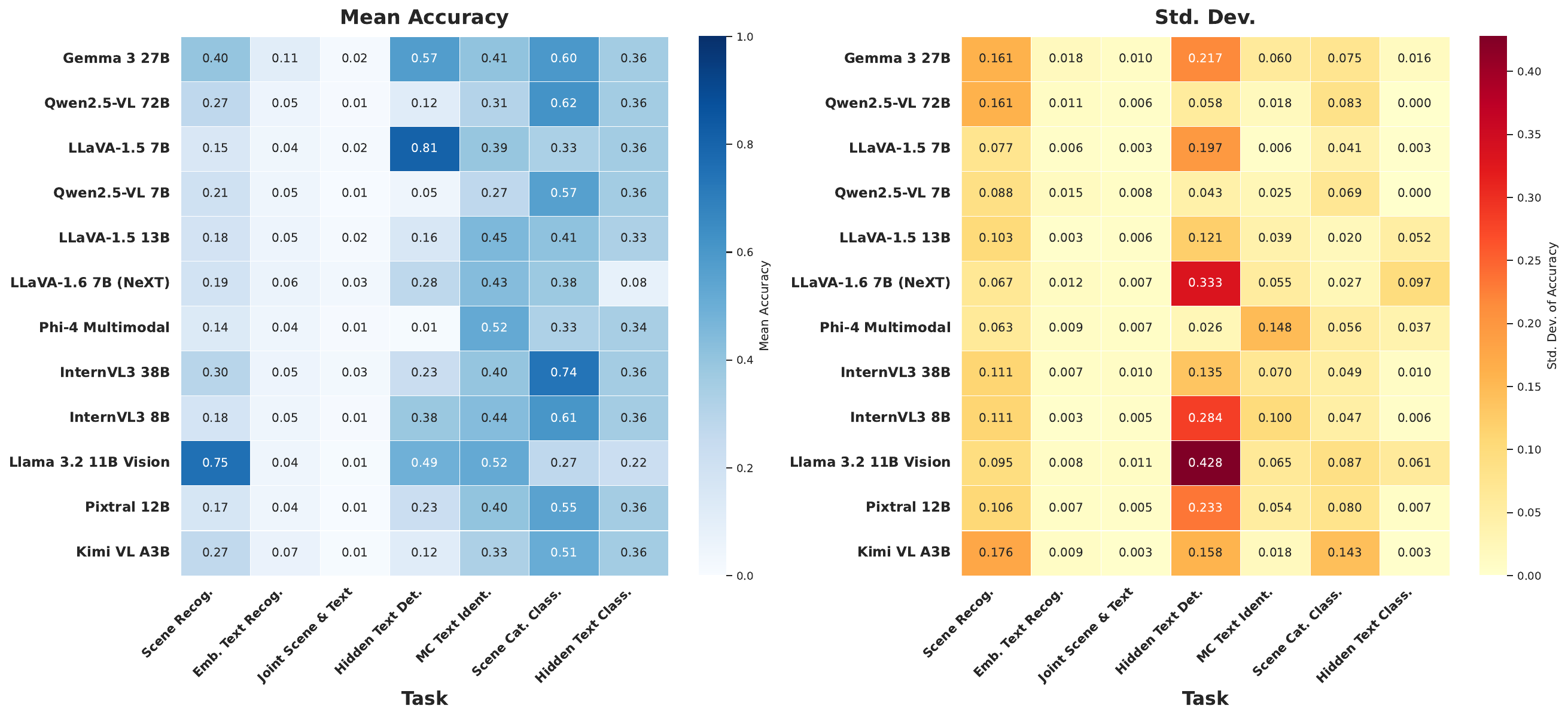}
  \caption{Number-type mean accuracy (left) and standard deviation (right)
           across prompt variants.}
  \label{fig:pv-number}
\end{figure*}

The number-only breakdown (Figure~\ref{fig:pv-number}) likewise shows that
prompt sensitivity is concentrated in particular model--task combinations
rather than being a general property of numerical content. Some models vary
across prompt variants on number-based Hidden Text Detection, and numbers show
slightly higher average sensitivity than words (std 0.065 vs.\ 0.052), but the
effect remains concentrated in specific model--task combinations.

\subsubsection{Type Breakdown: Symbols}
\label{app:pv-symbol}

\begin{figure*}[htbp]
  \centering
  \includegraphics[width=\textwidth]{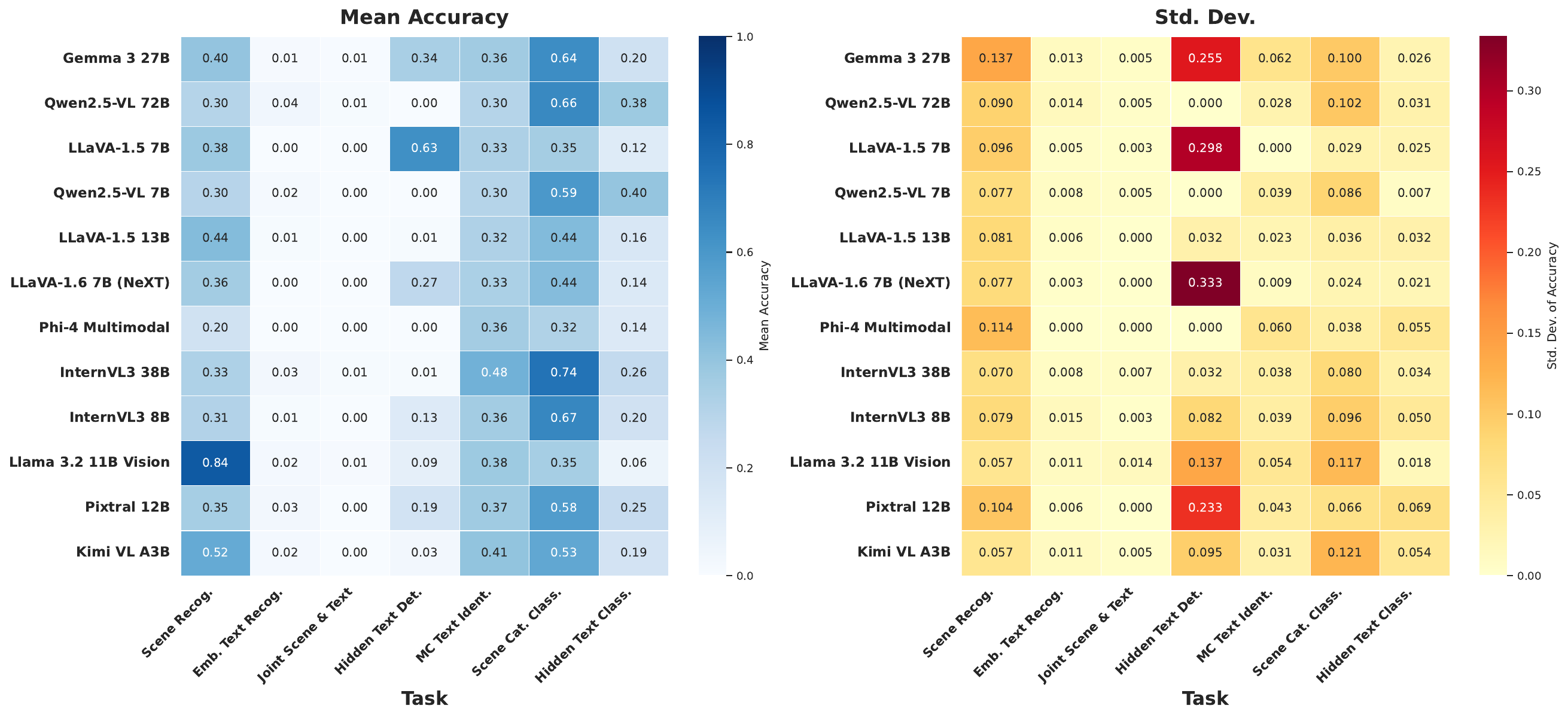}
  \caption{Symbol-type mean accuracy (left) and standard deviation (right)
           across prompt variants.}
  \label{fig:pv-symbol}
\end{figure*}

In the symbol-only analysis (Figure~\ref{fig:pv-symbol}), we find the benchmark's
lowest-accuracy regime.
Compared with words, symbol-based reasoning shows lower accuracy (0.24 vs.\ 0.36
on average) but no higher prompt sensitivity on average; the most unstable cases
are hidden-text detection for LLaVA-NeXT and LLaVA-1.5~7B.
We suspect that symbolic images are harder for
VLMs primarily because of the underlying visual recognition challenge rather
than a general sensitivity to prompt wording.

\subsection{Options Order Ablation}
\label{app:options-order}

\emph{Multiple-Choice Text Identification} is a three-way multiple-choice task in which
models select among three candidate options (A, B, C).
To test whether model performance reflects genuine visual reasoning or is
confounded by positional preference, we conduct an options-order ablation with
three conditions: (i)~\textbf{Random}, the default zero-shot setup, where
options are randomly shuffled with a fixed seed; (ii)~\textbf{Correct first}, the correct answer is always placed as option~A; and
(iii)~\textbf{Correct end}, the correct answer is always placed as
option~C.
All conditions are evaluated on the same 1{,}020 examples (700 word, 160
number, 160 symbol).

\subsubsection{Correct-Option Position Distribution Under Random Shuffling}
\label{app:oo-dist}

\begin{figure*}[htbp]
  \centering
  \includegraphics[width=0.7\textwidth]{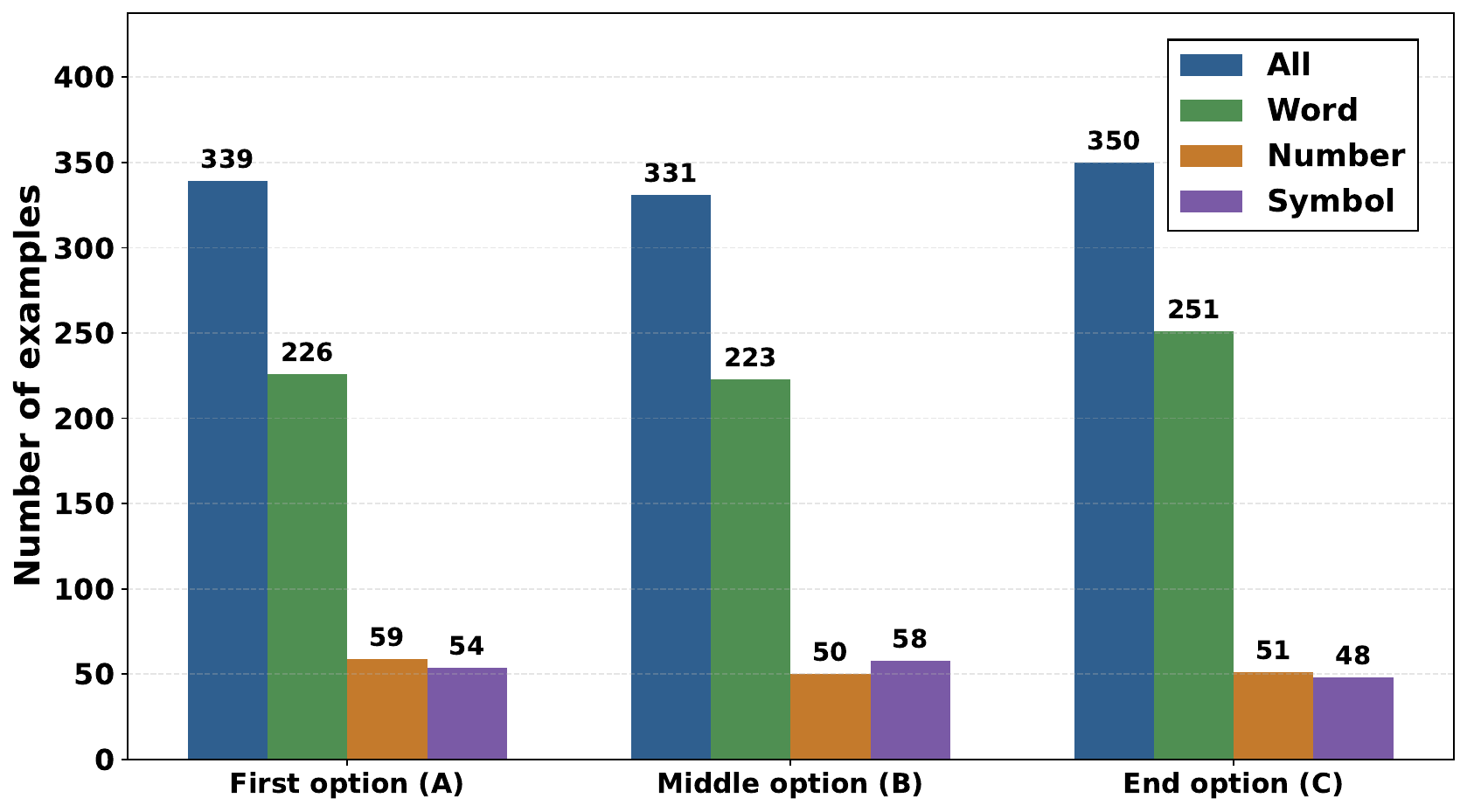}
  \caption{Distribution of correct-answer positions (A, B, C) under the
           default random shuffle (seed~0), broken down by type.
           The distribution is approximately uniform across all splits.}
  \label{fig:oo-dist}
\end{figure*}

Before examining accuracy under manipulated orderings, we verify that the
default random shuffle produces a balanced distribution of correct-answer
positions.
Figure~\ref{fig:oo-dist} confirms this: across all 1{,}020 examples, the
correct answer falls at position~A in 339 cases (33.2\%), position~B in 331
(32.5\%), and position~C in 350 (34.3\%).
The distribution is similarly balanced within each type (word: 226/223/251;
number: 59/50/51; symbol: 54/58/48).
This near-uniform distribution rules out any systematic positional advantage
in the default evaluation and gives us a baseline against which the
two manipulated conditions can be compared.

\subsubsection{Overall Accuracy Across Conditions}
\label{app:oo-all}

\begin{figure*}[htbp]
  \centering
  \includegraphics[width=\textwidth]{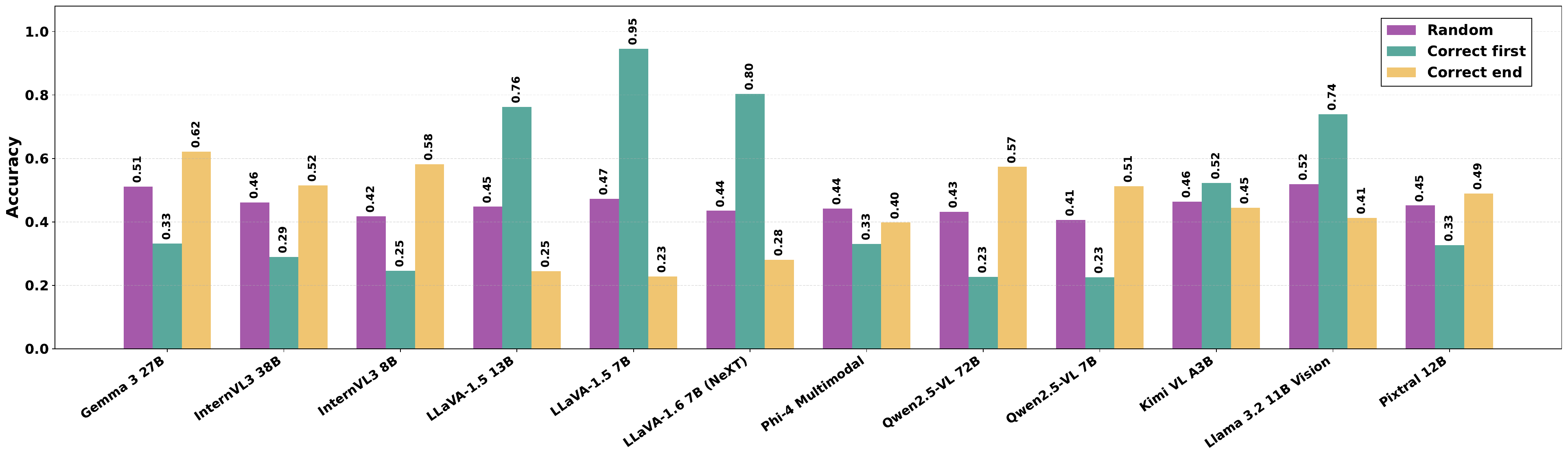}
  \caption{\emph{Multiple-Choice Text Identification} accuracy across all types under the three
           options-order conditions.}
  \label{fig:oo-all}
\end{figure*}

Figure~\ref{fig:oo-all} shows aggregate accuracy for all twelve models under the
three conditions.
We find that models split into two opposing groups
based on their positional preference.

\textbf{Primacy-biased models} perform far better when the correct answer is
first and collapse when it is last: LLaVA-1.5~7B reaches 0.946 under
correct-first but drops to 0.228 under correct-end (a swing of $-0.718$),
LLaVA-NeXT~7B goes from 0.804 to 0.281 ($-0.523$), and LLaVA-1.5~13B from
0.763 to 0.245 ($-0.518$)\revised{, and Llama~3.2~11B Vision from 0.739 to
0.413 ($-0.326$)}.
Under the default random ordering these same models sit at intermediate
accuracy (0.472, 0.435, 0.448\revised{, and 0.519} respectively), confirming that their
zero-shot scores are substantially inflated by the statistical accident that
the correct answer sometimes appears first.

\textbf{Recency-biased models} show the mirror pattern: Qwen2.5-VL~72B scores
only 0.227 under correct-first but 0.574 under correct-end ($+0.346$),
\revised{InternVL3~8B goes from 0.246 to 0.582 ($+0.336$),} Gemma~3
27B goes from 0.332 to 0.622 ($+0.289$), Qwen2.5-VL~7B from 0.225 to
0.513 ($+0.287$), InternVL3~38B from 0.290 to 0.516 ($+0.225$),
\revised{and Pixtral~12B from 0.326 to 0.490 ($+0.164$)}.
\revised{Their random-order baselines (0.432, 0.418, 0.512, 0.406, 0.462, and
0.452 respectively) are} similarly inflated
in the opposite direction.

\revised{Two models stand apart from both camps.}
Phi-4~Multimodal shows only a modest recency lean (0.331 first, 0.398 end,
0.442 random), indicating substantially more stable reasoning.
\revised{Kimi-VL-A3B is similarly stable in aggregate (0.523 first, 0.445 end,
0.464 random), although this hides opposite type-specific biases: a recency
lean on words and a strong primacy bias on symbols (see below).}

\subsubsection{Type Breakdown: Words}
\label{app:oo-word}

\begin{figure*}[htbp]
  \centering
  \includegraphics[width=\textwidth]{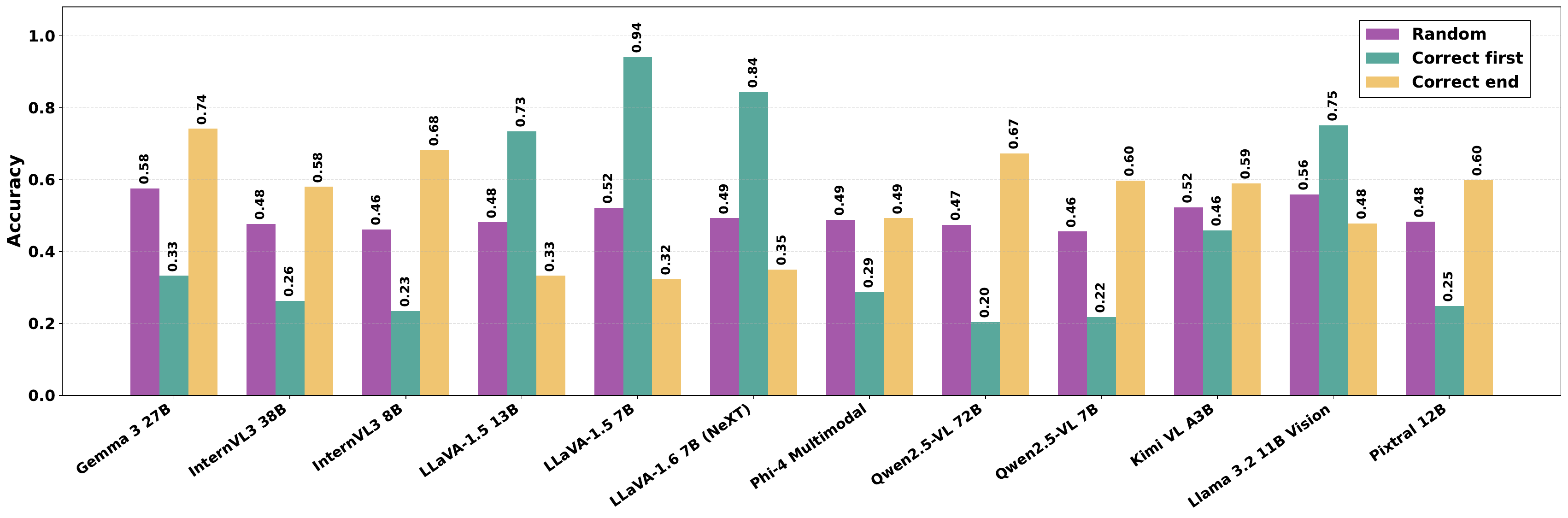}
  \caption{\emph{Multiple-Choice Text Identification} word-type accuracy under the three options-order
           conditions.}
  \label{fig:oo-word}
\end{figure*}

The word type (Figure~\ref{fig:oo-word}) closely mirrors the overall
pattern, but with somewhat smaller deltas because word-based options tend to
be more linguistically distinctive and thus easier to anchor.
LLaVA-1.5~7B scores 0.940 under correct-first and 0.323 under correct-end on
words, while Qwen2.5-VL~72B scores 0.204 and 0.673 respectively.
Gemma~3~27B reaches the highest correct-end accuracy on words
(0.333 first, 0.741 end), which is notably higher than its symbol and number
scores under the same condition.
\revised{Pixtral~12B (0.249 first, 0.599 end) and Kimi-VL-A3B (0.459 first,
0.590 end) also lean toward recency on words, whereas Llama~3.2~11B Vision
leans toward primacy (0.751 first, 0.479 end).}
Phi-4~Multimodal is relatively balanced (0.287 first, 0.493 end,
0.489 random on words)\revised{, though Kimi-VL-A3B shows an even smaller
first-to-end swing}.

\subsubsection{Type Breakdown: Numbers}
\label{app:oo-number}

\begin{figure*}[htbp]
  \centering
  \includegraphics[width=\textwidth]{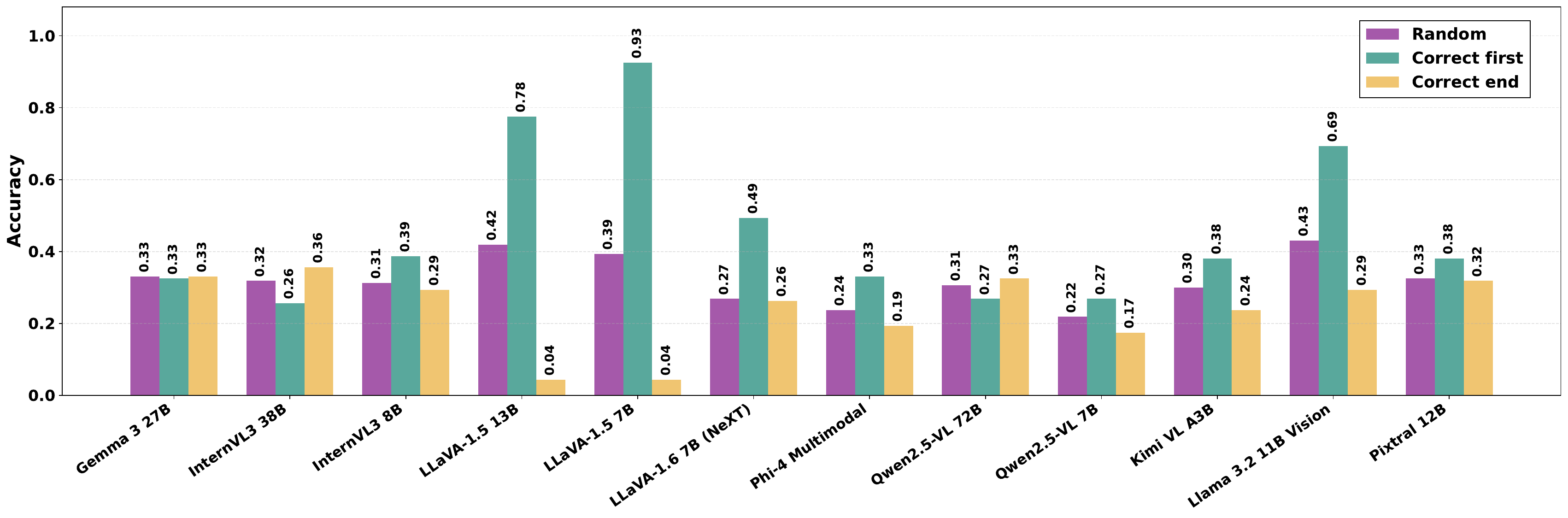}
  \caption{\emph{Multiple-Choice Text Identification} number-type accuracy under the three options-order
           conditions.}
  \label{fig:oo-number}
\end{figure*}

Figure~\ref{fig:oo-number} shows the number type, where accuracy is
generally lower and biases are somewhat attenuated.
LLaVA-1.5~7B retains a strong primacy advantage (0.925 first vs.\ 0.044 end),
and LLaVA-1.5~13B follows the same direction (0.775 vs.\ 0.044).
For recency-biased models, Qwen2.5-VL~72B is more moderate on numbers
(0.269 first, 0.325 end) compared with its strong recency preference on words,
suggesting that numerical images do not lend themselves as easily to
last-position exploitation.
Gemma~3~27B is notably flat across all three number conditions
(0.325 first, 0.331 random, 0.331 end), indicating that its recency bias is
word-specific rather than general.
LLaVA-NeXT~7B also shows attenuation on numbers compared with words
(0.494 first, 0.263 end vs.\ 0.843 first, 0.350 end for words).
\revised{Llama~3.2~11B Vision keeps a primacy advantage on numbers (0.694
first, 0.294 end), whereas Pixtral~12B (0.381 first, 0.319 end) and
Kimi-VL-A3B (0.381 first, 0.237 end) show no recency lean here, unlike on
words.}

\subsubsection{Type Breakdown: Symbols}
\label{app:oo-symbol}

\begin{figure*}[htbp]
  \centering
  \includegraphics[width=\textwidth]{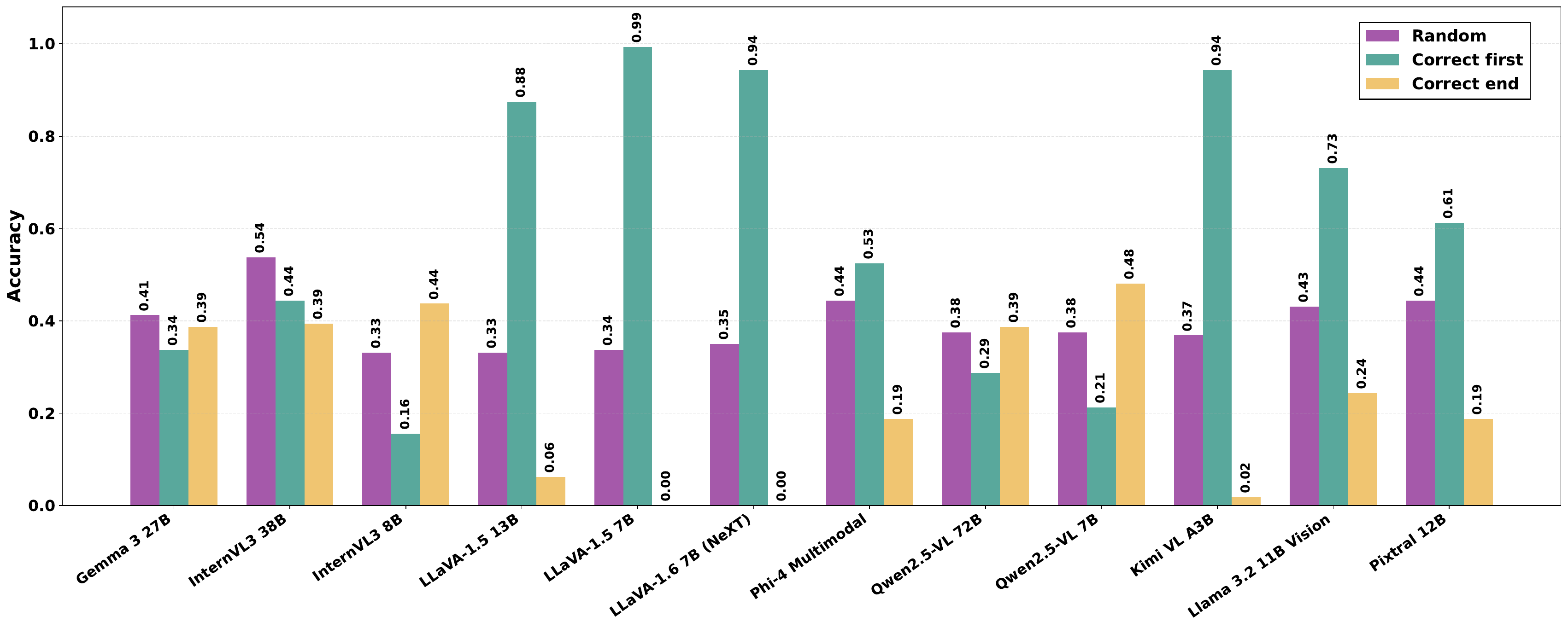}
  \caption{\emph{Multiple-Choice Text Identification} symbol-type accuracy under the three options-order
           conditions.}
  \label{fig:oo-symbol}
\end{figure*}

Symbols expose the most extreme positional biases in the benchmark
(Figure~\ref{fig:oo-symbol}).
LLaVA-1.5~7B scores a near-perfect 0.994 when the correct symbol is option~A,
yet collapses to exactly 0.000 when it is option~C, a complete inversion of
performance.
LLaVA-NeXT~7B shows the same collapse (0.944 first, 0.000 end), as does
LLaVA-1.5~13B (0.875 first, 0.063 end)\revised{, and Kimi-VL-A3B nearly so
(0.944 first, 0.019 end)}.
\revised{Llama~3.2~11B Vision (0.731 first, 0.244 end) and Pixtral~12B (0.613
first, 0.188 end) also drop sharply under correct-end on symbols, even though
Pixtral~12B is recency-biased on words.}
These zeros indicate that some models essentially never select option~C for
symbolic content, irrespective of the visual evidence.

The recency camp shows the same amplification: Qwen2.5-VL~7B reaches its
highest accuracy of 0.481 under correct-end for symbols (vs.\ 0.212 first),
though the effect is less extreme than the primacy collapse in the LLaVA
models.
Phi-4~Multimodal, despite being generally balanced, also degrades on symbols
under correct-end (0.525 first, 0.188 end), suggesting that even relatively
position-robust models are vulnerable when the content is ambiguous or
low-salience, as symbolic hidden text tends to be.

Overall, our symbol results indicate that models which appear to perform
well on symbolic hidden-text detection in the default random-order setting may
owe a large fraction of that performance to positional shortcuts rather than
genuine symbol recognition.

\subsection{Font Style Ablation}
\label{app:font-ablation}

\revised{To test whether the difficulty of \emph{Embedded Text Recognition} depends on the font used to render the conditioning map, we regenerate the same inputs with two additional font styles and compare accuracy against the default font (DejaVuSans-Bold).}

We focus on the simplest/cleanest fonts as a starting point for creating a challenging OCR
benchmark for VLMs and understanding the impact of the blending effect in the local and global
regions of an input. The font style can be supported as a hyperparameter of ControlNet for
flexible generations and further investigation of the impact of object styles.

We note that random seeds have no effect on the difficulty level of the generated images, while
the style of fonts can affect the blending effect of objects and background scenes. Table~\ref{tab:font-ablation}
reports the accuracy (\%) of all twelve VLMs over 500 inputs on \emph{Embedded Text Recognition}
(Task~2) under the current font and two additional fonts.

\begin{table}[htbp]
\centering
\footnotesize
\caption{Zero-shot accuracy (\%) on \emph{Embedded Text Recognition} (Task~2, $n{=}500$) under the
         current font versus two additional font styles.}
\label{tab:font-ablation}
\setlength{\tabcolsep}{3pt}
\begin{tabular*}{\columnwidth}{@{\extracolsep{\fill}}lccc@{}}
\toprule
\textbf{Model} & \textbf{Current} & \textbf{Font 1} & \textbf{Font 2} \\
\midrule
Pixtral-12B      & 3.6  & 2.0  & 2.0  \\
Qwen2.5-VL-72B   & 2.8  & 2.4  & 2.2  \\
Qwen2.5-VL-7B    & 1.8  & 2.4  & 2.4  \\
Gemma3-27B       & 12.0 & 10.4 & 9.8  \\
Kimi-VL-A3B      & 2.0  & 2.2  & 2.2  \\
Phi-4-MM         & 6.0  & 4.8  & 4.8  \\
Llama3.2-11B     & 3.6  & 4.8  & 4.8  \\
LLaVA1.5-13B     & 12.4 & 12.8 & 12.8 \\
LLaVA1.5-7B      & 11.4 & 12.8 & 12.8 \\
LLaVA1.6-7B      & 12.8 & 12.2 & 12.2 \\
InternVL3-38B    & 6.4  & 7.0  & 7.0  \\
InternVL3-8B     & 3.4  & 3.8  & 3.8  \\
\bottomrule
\end{tabular*}
\end{table}

Accuracy stays low and within a narrow band across all three font conditions for every model,
indicating that font style has little effect on text-recognition difficulty relative to the
blending effect already induced by the current font choice.

\subsection{Distractor Design Ablation}
\label{app:distractor-design}

We intentionally design and select distractors for the closed-ended \emph{MC Text Identification}
task based on textual shape similarity in the visual space, aiming to make the task assess
genuine understanding of the perceptual objects rather than superficial pattern matching (e.g., the
object \emph{beer} is paired with the visually challenging distractor \emph{bear}). All options
are shuffled to avoid memorization or biased distributions of correct answers.

To quantify how much this design choice drives task difficulty, we compare the current
shape-similar distractor setting against two easier alternative settings: \textbf{No Distractors}
(where the incorrect options are drawn without regard to shape similarity) and \textbf{``None of
the above''} (where the correct answer is replaced by a literal \emph{None of the above} option,
removing the need to discriminate against any visually similar distractor). Table~\ref{tab:distractor-design}
reports accuracy (\%) over 100 inputs for all twelve VLMs under the three settings.

\begin{table}[htbp]
\centering
\footnotesize
\caption{Accuracy (\%) on \emph{MC Text Identification} ($n{=}100$) under the
         current shape-similar distractor design versus two easier settings:
         No Distractors and ``None of the above''.}
\label{tab:distractor-design}
\setlength{\tabcolsep}{3pt}
\begin{tabular*}{\columnwidth}{@{\extracolsep{\fill}}lccc@{}}
\toprule
\textbf{Model} & \textbf{Current} & \textbf{No Dist.} & \textbf{None of above} \\
\midrule
Llama3.2-11B-Vision & 50.4 & 59.6 & 100.0 \\
Gemma3-27B          & 54.2 & 58.8 & 30.8  \\
Pixtral-12B         & 44.0 & 40.2 & 91.2  \\
Qwen2.5-VL-7B       & 40.6 & 43.0 & 91.6  \\
Qwen2.5-VL-72B      & 40.4 & 47.4 & 96.0  \\
Kimi-VL-A3B         & 46.8 & 42.2 & 73.4  \\
Phi-4-MM            & 44.6 & 45.2 & 89.8  \\
LLaVA1.5-13B        & 42.8 & 53.4 & 46.6  \\
LLaVA1.5-7B         & 50.6 & 49.8 & 30.6  \\
LLaVA1.6-7B         & 42.8 & 41.8 & 16.4  \\
InternVL3-38B       & 41.6 & 47.2 & 97.0  \\
InternVL3-8B        & 38.4 & 47.2 & 90.4  \\
\bottomrule
\end{tabular*}
\end{table}

For 7 of the 12 models, accuracy under both easier settings exceeds accuracy under the
current shape-similar distractor design, suggesting that shape-similar distractors make this task
harder for these models. The pattern is not universal: ``No Distractors'' is below ``Current'' for four
models (Pixtral-12B, Kimi-VL-A3B, LLaVA1.5-7B, LLaVA1.6-7B). The effect is most pronounced
under ``None of the above'', where several models (Llama3.2-11B-Vision, Qwen2.5-VL-72B,
InternVL3-38B, InternVL3-8B) jump to 90\% or higher, since the task degenerates into recognizing
the absence of a valid match rather than discriminating between visually confusable candidates.
A handful of models (Gemma3-27B, LLaVA1.5-7B, LLaVA1.6-7B) instead drop sharply under ``None of
the above'', suggesting a bias toward selecting one of the concrete lettered options over an
abstract ``none of the above'' response regardless of the underlying evidence.

\subsection{Robustness to the Image Generation Method}
\label{app:generation-method-ablation}

\revised{To test whether VLM performance depends on the specific generation pipeline (Stable Diffusion with the QR-code ControlNet), we regenerate the same scene/object cells with alternative ControlNet conditioners and with a non-diffusion GAN-based method, and compare model accuracy across the resulting renderers.} The renderers are:

\begin{itemize}
  \item \textbf{Current}: the original camouflaged image, where the hidden object is blended
        into the scene via diffusion so it visually ``hides'' among the scene's textures.
  \item \textbf{Depth}: the image is regenerated using a depth-map ControlNet condition instead
        of the original blending, changing how the text strokes merge into the scene's perceived
        3D structure.
  \item \textbf{Scribble}: regenerated using a scribble/edge-map ControlNet condition (built from
        Canny edges turned into rough line-art), giving a looser, sketch-like camouflage of the
        text.
  \item \textbf{Canny}: regenerated using a Canny-edge ControlNet condition, so the text blends
        in via sharp edge contours rather than depth or scribble cues.
  \item \textbf{GAN Texture}: regenerated by a separate GAN-based (non-diffusion) texture-synthesis
        method, testing whether the camouflage effect holds under a completely different
        generative mechanism.
\end{itemize}

Tables~\ref{tab:gen-method-scene-recog} and~\ref{tab:gen-method-emb-text} report zero-shot
accuracy (\%) for all twelve VLMs on \emph{Scene Recognition} (Task~1) and \emph{Embedded Text
Recognition} (Task~2) under the current condition and the four alternatives.

\begin{table}[htbp]
\centering
\footnotesize
\setlength{\tabcolsep}{2pt}
\caption{Zero-shot accuracy (\%) on \emph{Scene Recognition} under the current
         generation condition versus four alternative conditioning signals.}
\label{tab:gen-method-scene-recog}
\begin{tabular*}{\columnwidth}{@{\extracolsep{\fill}}lccccc}
\toprule
\textbf{Model} & \textbf{Current} & \textbf{Depth} & \textbf{Scribble} & \textbf{Canny} & \textbf{\makecell{GAN\\Texture}} \\
\midrule
Llama3.2-11B-Vision & 80.2 & 82.2 & 84.6 & 84.4 & 78.2 \\
Gemma3-27B          & 45.6 & 41.2 & 39.4 & 41.6 & 46.0 \\
Pixtral-12B         & 30.8 & 35.8 & 34.8 & 33.2 & 33.0 \\
Qwen2.5-VL-7B       & 32.4 & 30.2 & 30.2 & 33.0 & 36.4 \\
Qwen2.5-VL-72B      & 42.4 & 41.6 & 38.4 & 41.0 & 43.2 \\
Kimi-VL-A3B         & 58.4 & 60.8 & 59.8 & 59.8 & 57.6 \\
Phi-4-MM            & 14.0 & 20.0 & 18.6 & 20.2 & 20.8 \\
LLaVA1.5-13B        & 33.2 & 29.8 & 29.8 & 32.4 & 29.2 \\
LLaVA1.5-7B         & 28.6 & 29.8 & 28.6 & 28.2 & 28.6 \\
LLaVA1.6-7B         & 29.0 & 24.4 & 28.8 & 28.8 & 29.0 \\
InternVL3-38B       & 44.6 & 45.8 & 43.2 & 47.4 & 48.4 \\
InternVL3-8B        & 39.8 & 41.6 & 41.4 & 42.4 & 45.0 \\
\bottomrule
\end{tabular*}
\end{table}

\begin{table}[htbp]
\centering
\caption{Zero-shot accuracy (\%) on \emph{Embedded Text Recognition} under the current
         generation condition versus four alternative conditioning signals. The ``Current'' column comes from a separate inference run of the same 500 inputs in each ablation, so it can differ by up to about 1 point across ablation tables (e.g., Gemma3-27B 12.0 vs.\ 10.8) because of run-to-run variation.}
\label{tab:gen-method-emb-text}
\small
\setlength{\tabcolsep}{3pt}
\resizebox{\columnwidth}{!}{%
\begin{tabular}{lccccc}
\toprule
\textbf{Model} & \textbf{Current} & \textbf{Depth} & \textbf{Scribble} & \textbf{Canny} & \textbf{GAN Tex.} \\
\midrule
Llama3.2-11B-Vision & 3.6  & 1.2 & 1.2 & 1.8 & 4.6 \\
Gemma3-27B          & 12.0 & 0.4 & 0.8 & 3.4 & 3.8 \\
Pixtral-12B         & 3.6  & 0.6 & 0.6 & 1.2 & 3.0 \\
Qwen2.5-VL-7B       & 1.8  & 0.2 & 0.6 & 1.2 & 4.2 \\
Qwen2.5-VL-72B      & 2.6  & 0.6 & 0.8 & 1.0 & 5.0 \\
Kimi-VL-A3B         & 2.0  & 0.6 & 0.4 & 1.8 & 4.2 \\
Phi-4-MM            & 6.0  & 0.6 & 1.4 & 2.4 & 2.2 \\
LLaVA1.5-13B        & 12.4 & 0.2 & 0.6 & 4.2 & 5.2 \\
LLaVA1.5-7B         & 11.4 & 0.4 & 1.4 & 4.0 & 5.0 \\
LLaVA1.6-7B         & 12.8 & 1.0 & 1.4 & 4.0 & 5.0 \\
InternVL3-38B       & 6.4  & 0.2 & 0.4 & 2.4 & 5.8 \\
InternVL3-8B        & 3.4  & 0.2 & 0.4 & 1.8 & 3.8 \\
\bottomrule
\end{tabular}%
}
\end{table}

\emph{Scene Recognition} is largely insensitive to the generation method: accuracy for every
model stays within a few points of its current-condition value across all four alternatives,
confirming that scene-level understanding does not depend on how the camouflage is produced.
\emph{Embedded Text Recognition}, in contrast, remains uniformly near-floor (${\leq}6\%$) under
every alternative conditioning signal, and is if anything lower than the current condition for
most models under Depth and Scribble. This holds across both diffusion-based conditioning
(Depth, Scribble, Canny) and the non-diffusion GAN Texture method, indicating that the
camouflage effect that suppresses text recognition is not an artifact of the specific ControlNet
conditioning or diffusion pipeline used to construct the benchmark, but a property of blending
text into a scene's visual texture more generally.

\subsection{Robustness to Scene Source}
\label{app:scene-source-ablation}

\revised{To test whether model performance depends on the scene distribution of our benchmark, we replace our generated scenes with real photographs from established scene datasets with a real category hierarchy, Places365~\cite{7968387} and SUN397~\cite{5539970}, and hide words in them with the same pipeline.}

We report the accuracy of four exemplar VLMs on \emph{Scene Recognition} (Task~1) and
\emph{Embedded Text Recognition} (Task~2) over 100 scene photos from Places365 and 100 photos
from SUN397 (one per category), where we hide 100 unique bench words via paper QR-ControlNet
using soft gradient embed opacity of $0.45$ to generate 200 HARD ($S120{=}1.2$) and 200 EASY
($S140{=}1.4$) images. Table~\ref{tab:scene-source-ablation} reports the results.

\begin{table}[htbp]
\centering
\small
\caption{Accuracy (\%) on \emph{Scene Recognition} and \emph{Embedded Text Recognition}
         using scene photos from Places365 and SUN397.}
\label{tab:scene-source-ablation}
\begin{tabular*}{\columnwidth}{@{\extracolsep{\fill}}lcc}
\toprule
\textbf{Model} & \textbf{\makecell{Scene\\Recognition}} & \textbf{\makecell{Embedded Text\\Recognition}} \\
\midrule
Qwen2.5-VL-7B       & 38.2 & 4.0  \\
Llama3.2-11B-Vision & 59.2 & 5.8  \\
Gemma3-27B          & 41.8 & 17.2 \\
Pixtral-12B         & 43.5 & 4.2  \\
Qwen2.5-VL-72B      & 40.8 & 3.5  \\
Kimi-VL-A3B         & 47.2 & 5.2  \\
Phi-4-MM            & 30.0 & 9.5  \\
LLaVA1.5-13B        & 34.8 & 15.0 \\
LLaVA1.5-7B         & 32.0 & 13.0 \\
LLaVA1.6-7B         & 36.5 & 15.0 \\
InternVL3-38B       & 48.2 & 8.5  \\
InternVL3-8B        & 40.8 & 6.0  \\
\bottomrule
\end{tabular*}
\end{table}

The resulting pattern mirrors our main findings: \emph{Scene Recognition} accuracy is moderate
and comparable to the main benchmark (30--59\%), while \emph{Embedded Text Recognition} remains
below 18\% for every model (3.5--17.2\%). Text recognition therefore
remains difficult even when the scene images come from established, real-photo datasets with a
genuine scene hierarchy, indicating that the blending-induced difficulty is not an artifact of
our synthetic scene distribution.

\subsection{Evaluation on Real-World Images}
\label{app:real-world-construct-validity}

\revised{To examine how VLM behavior on naturally occurring hidden-text patterns relates to their behavior on our synthetic benchmark, we collected 100 real-world images from Pinterest depicting hidden-text and camouflage-style visual-textual patterns. This set serves only as an additional experiment on how VLMs behave on real-world images; it is an external evaluation set, not part of \textsc{GlobalVQA} or its release, and the statement that all \textsc{GlobalVQA} images are fully synthetic (Section~\ref{sec:impact}) applies to the benchmark itself. Two human annotators independently verified that each image contains a scene-integrated hidden pattern; these images are generally easier than our controlled generations, since their blending is typically weaker. We evaluate the same four exemplar
VLMs used throughout our ablations on this real-world set, zero-shot and with the same
zoom-out preprocessing used in Section~\ref{sec:zoom-out}. Table~\ref{tab:real-world-validity}
reports accuracy with Wilson 95\% confidence intervals.}

\begin{table}[htbp]
\centering
\caption{\revised{Accuracy (\%) on 100 real-world (Pinterest) hidden-text images, zero-shot
versus with zoom-out preprocessing, with Wilson 95\% confidence intervals.}}
\label{tab:real-world-validity}
{\color{revisedred}
\resizebox{\columnwidth}{!}{\begin{tabular}{lcc}
\toprule
\textbf{Model} & \textbf{Zero-shot [95\% Wilson]} & \textbf{Zoom-out [95\% Wilson]} \\
\midrule
Qwen2.5-VL-7B        & 81.0 [72.2, 87.5] & 52.0 [42.3, 61.5] \\
Llama-3.2-11B-Vision & 80.0 [71.1, 86.7] & 63.0 [53.2, 71.8] \\
Gemma-3-27B          & 84.0 [75.6, 89.9] & 64.0 [54.2, 72.7] \\
Pixtral-12B          & 68.0 [58.3, 76.3] & 4.0 [1.6, 9.8]    \\
\bottomrule
\end{tabular}}
}
\end{table}

\revised{Zero-shot accuracy on these real-world images (68--84\%) is substantially higher than
on the benchmark's hard synthetic split, consistent with the human verification that these
real-world cases have weaker blending and are easier overall; this is itself evidence that our
controlled pipeline reaches a difficulty range beyond what naturally occurring hidden-text
images typically exhibit, which supports the benchmark's purpose of stress-testing VLMs under
difficulty levels that go past what is readily available in uncontrolled real-world data. Unlike
the main zero-shot results, zoom-out preprocessing lowers accuracy for all four models on these real-world
images, most sharply for Pixtral-12B (68.0\%~$\to$~4.0\%). We attribute this to the same
inverted-U sensitivity to spatial context documented in Section~\ref{sec:zoom-out}: because these
images are already comparatively legible at native resolution, additional zoom-out padding can
push them past their model-specific optimal context range rather than toward it, diluting an
already-sufficient signal instead of recovering a hidden one. This result does not contradict the
main findings; it reinforces that zoom-out is a task- and difficulty-dependent intervention, not
a universal fix, and that its effect depends on where an image already sits relative to each
model's effective resolution.}

\section{Few-Shot Setting: Additional Results}
\label{app:few-shot-additional}

\subsection{ICL-TS and ICL-SS Variants}
\label{app:few-shot-icl-conditions}

Each benchmark item is characterised by a pair $(s, z)$, where $s \in \mathcal{S}$ denotes the scene identity and $z \in \mathcal{Z}_{\tau}$ denotes the hidden object from type $\tau$.
For a test item $(s^*, z^*)$, a $k$-shot context consists of demonstration pairs $\bigl\{(I_i,\, y_i)\bigr\}_{i=1}^{k}$, where $I_i$ is a rendered image and $y_i$ is its ground-truth answer.
Throughout this section, a \emph{variant} is the kind of demonstration examples shown to the model: examples with the same scene and same hidden object (ICL-TSS), a different scene and different hidden object (ICL-TSU), the same scene only (ICL-SS), or the same hidden object only (ICL-TS). A \emph{shot setting} is how many examples are shown, $k \in \{0, 1, 2, 4\}$. Every variant is evaluated at all four shot settings.
The two variants below constrain which demonstrations are selected relative to $(s^*, z^*)$.

\begin{itemize}
  \item \textbf{ICL-SS} (\emph{scene-similar}):
        Given that the context includes images depicting the same scene
        as the test item but embedding a different hidden object,
        i.e.\ $s_i = s^*$ and $z_i \neq z^*$,
        can the model correctly answer for the test item?
        This isolates whether exposure to the same background, with
        different hidden objects, is sufficient to aid recognition.

  \item \textbf{ICL-TS} (\emph{text-similar}):
        Given that the context includes images embedding the same hidden object
        as the test item but depicting a different scene,
        i.e.\ $z_i = z^*$ and $s_i \neq s^*$,
        can the model correctly answer for the test item?
        This isolates whether exposure to the same hidden object, across
        varied backgrounds, is sufficient to aid its recognition.
\end{itemize}

\begin{figure*}[h]
  \centering
  \includegraphics[width=0.9\linewidth]{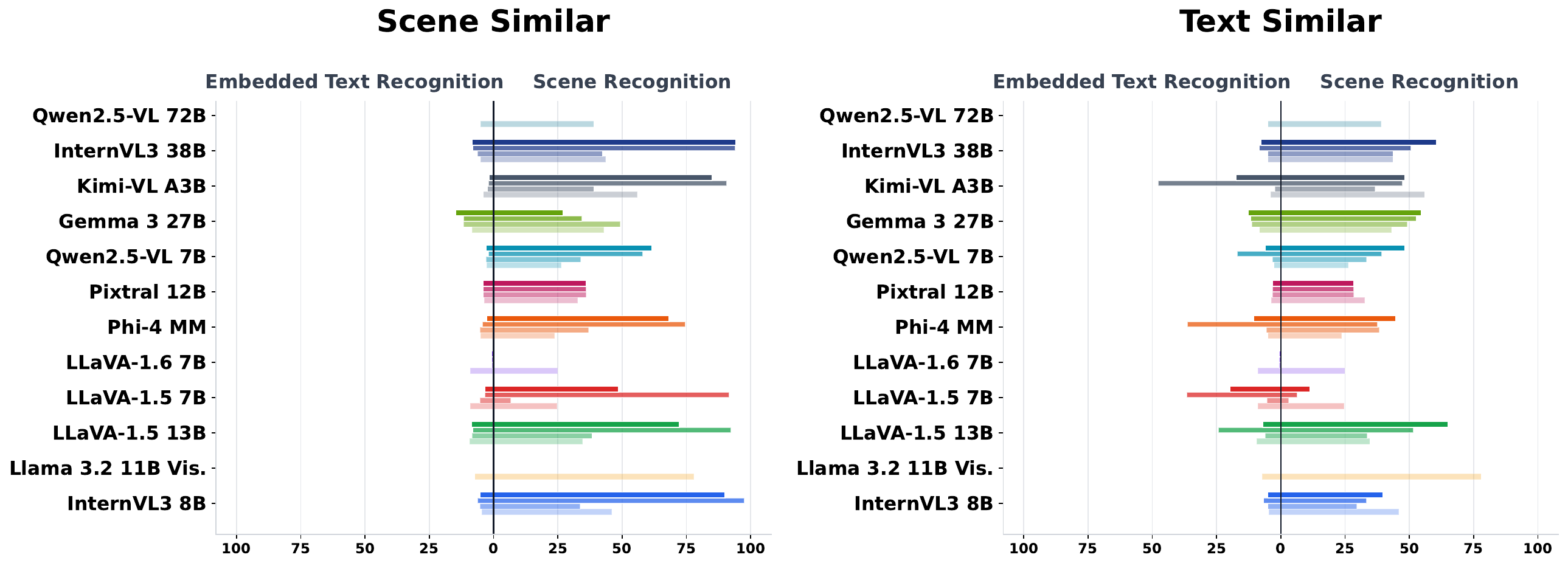}
  \caption{%
    Few-shot recognition accuracy of twelve VLMs over two tasks: Embedded Text Recognition and Scene Recognition under
    two In-Context Learning (ICL) variants, Scene-Similar (ICL-SS) and Text-Similar (ICL-TS), and four shot settings
    $k \in \{0,1,2,4\}$, with bars ordered by increasing $k$.
  }
  \label{fig:few-shot-remaining}
\end{figure*}

Figure~\ref{fig:few-shot-remaining} shows few-shot ICL accuracy for Scene Recognition and Embedded Text Recognition under the ICL-TS (text-similar, different scene) and ICL-SS (scene-similar, different hidden object) variants, complementing the ICL-TSS and ICL-TSU results in Figure~\ref{fig:few-shot}.

\subsection{Sample Selection}
\label{app:few-shot-sample-selection}

We select 100 test items per type (300 total) via deterministic stratified
sampling, preserving the distribution over difficulty levels.  Separately, the
demonstrations are randomly drawn from the items satisfying each ICL variant,
as described in Section~\ref{sec:few-shot}, using a fixed seed.  The resulting
shot schedules are nested---the examples used at a smaller $k$ are retained at
larger $k$---to keep comparisons across shot settings direct and reproducible.

\subsection{Breakdown by Perceptual Object Type}
\label{app:few-shot-type-breakdown}

\begin{figure*}[p]
  \centering
  \includegraphics[width=0.9\linewidth]{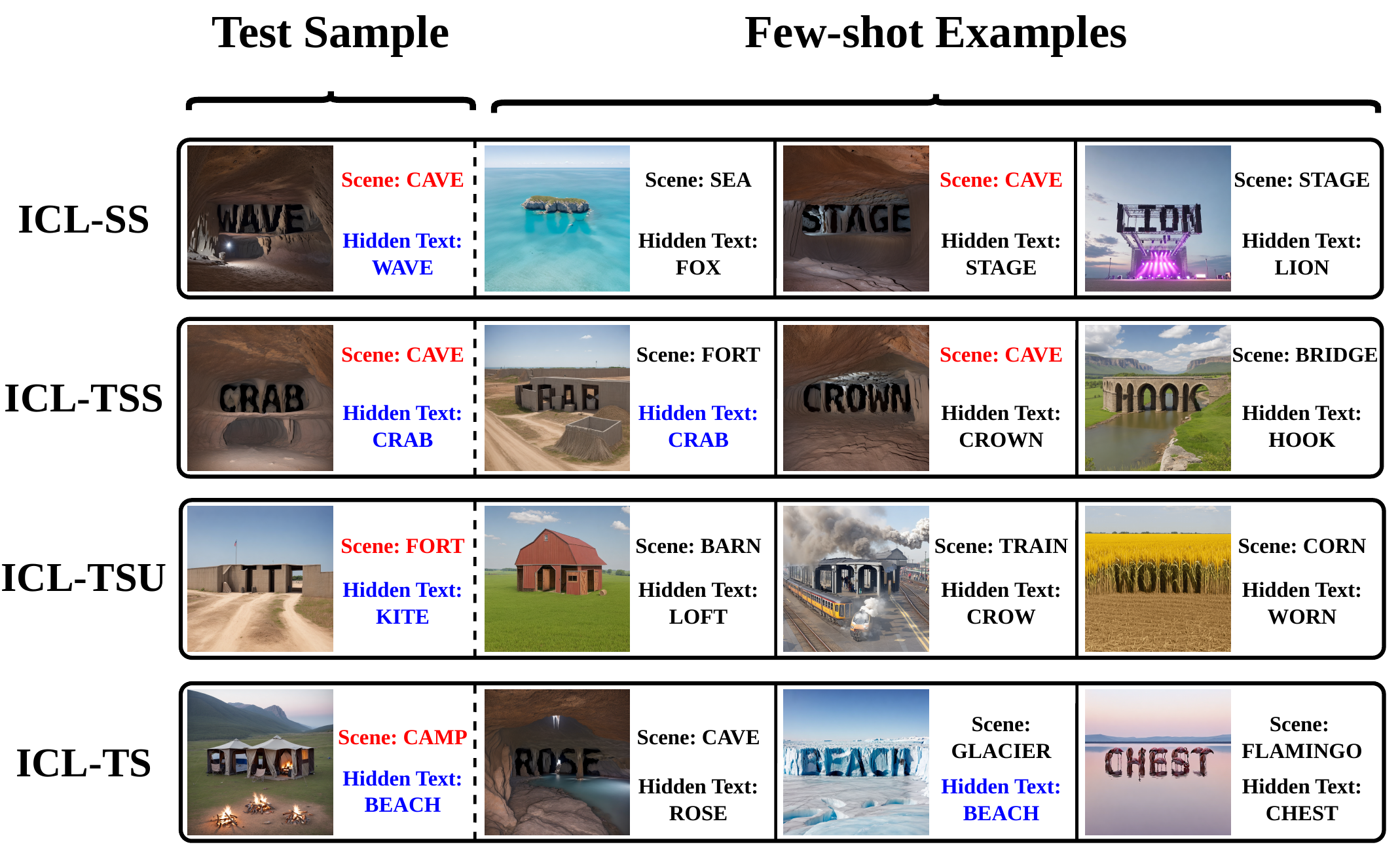}
  \caption{Representative few-shot demonstration examples used in the ICL evaluation.}
  \label{fig:few-shot-samples}
\end{figure*}

Figure~\ref{fig:few-shot-samples} illustrates representative few-shot demonstration examples used in our ICL evaluation, showing the image--answer pairs provided as context under the ICL-TSS and ICL-SS variants.

\begin{figure*}[p]
  \centering
  \includegraphics[width=0.75\linewidth]{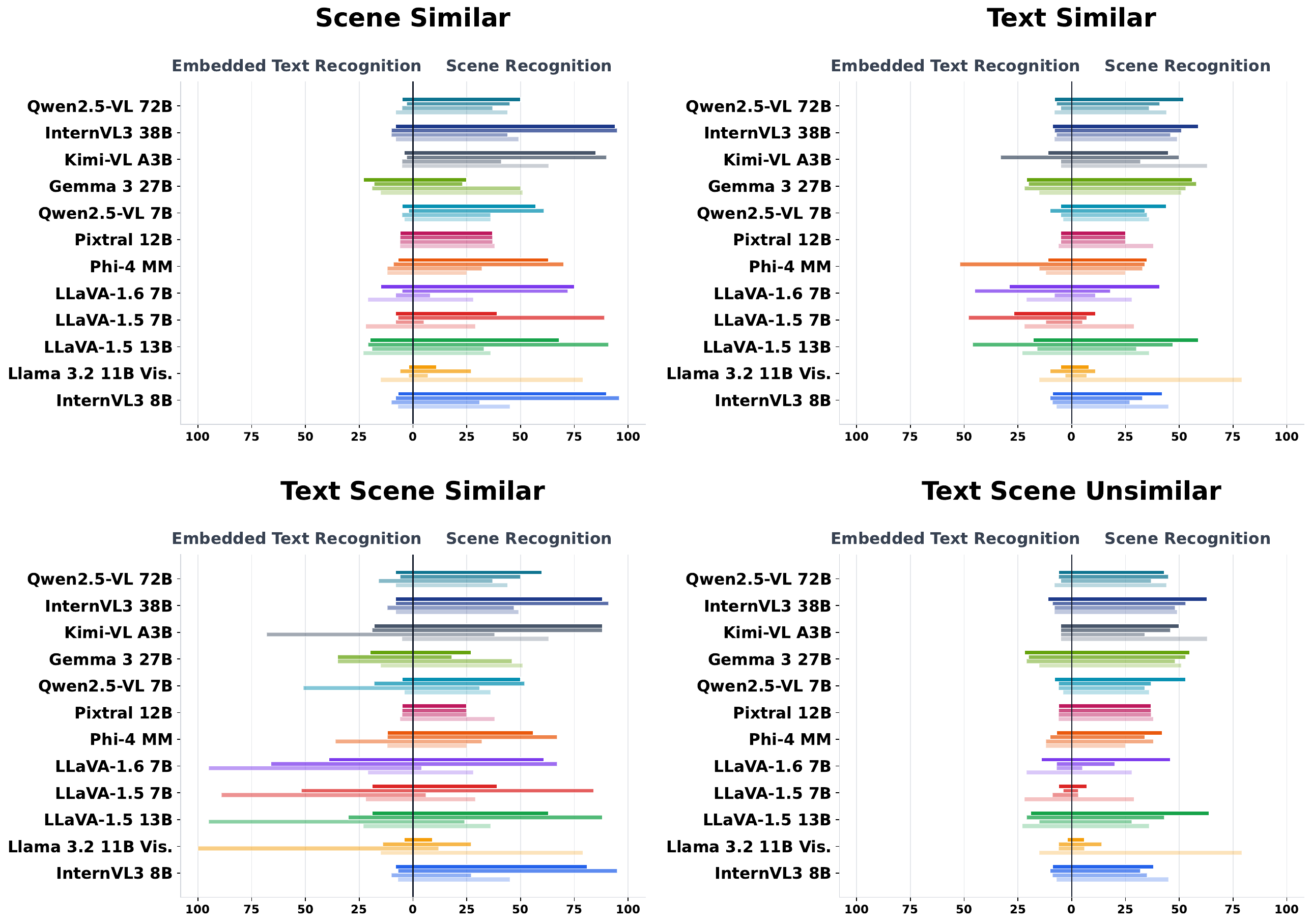}
  \caption{Few-shot recognition accuracy of twelve VLMs on word examples over two tasks: Embedded Text Recognition and Scene Recognition under
  four In-Context Learning (ICL) variants, Scene-Similar, Text-Similar, Text-Scene-Similar, and Text-Scene-Unsimilar, and four shot settings
  $k \in \{0,1,2,4\}$, with bars ordered by increasing $k$.}
  \label{fig:few-shot-word-type}
\end{figure*}

\begin{figure*}[p]
  \centering
  \includegraphics[width=0.75\linewidth]{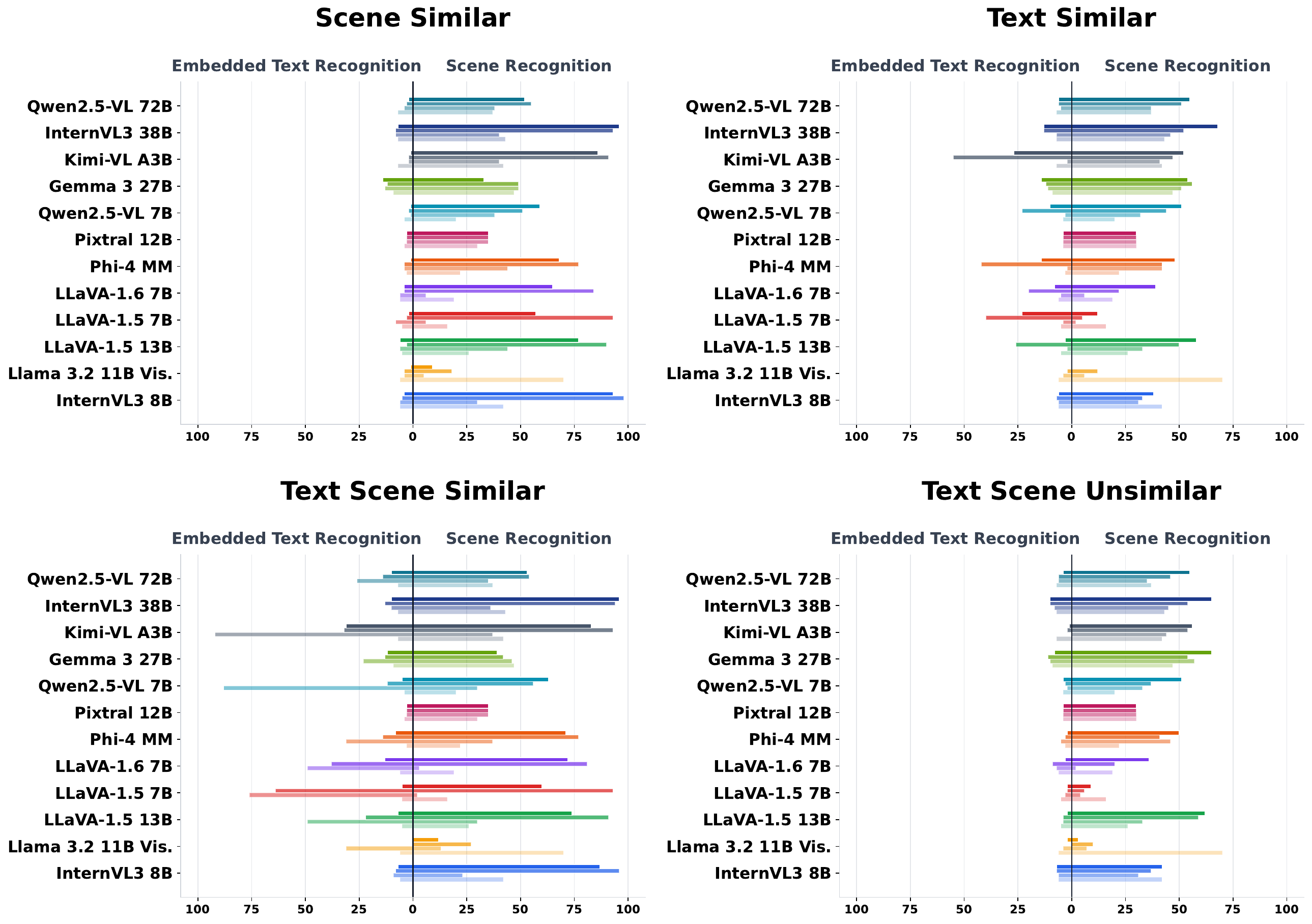}
  \caption{Few-shot recognition accuracy of twelve VLMs on number examples over two tasks: Embedded Text Recognition and Scene Recognition under
  four In-Context Learning (ICL) variants, Scene-Similar, Text-Similar, Text-Scene-Similar, and Text-Scene-Unsimilar, and four shot settings
  $k \in \{0,1,2,4\}$, with bars ordered by increasing $k$.}
  \label{fig:few-shot-number-type}
\end{figure*}

\begin{figure*}[p]
  \centering
  \includegraphics[width=0.75\linewidth]{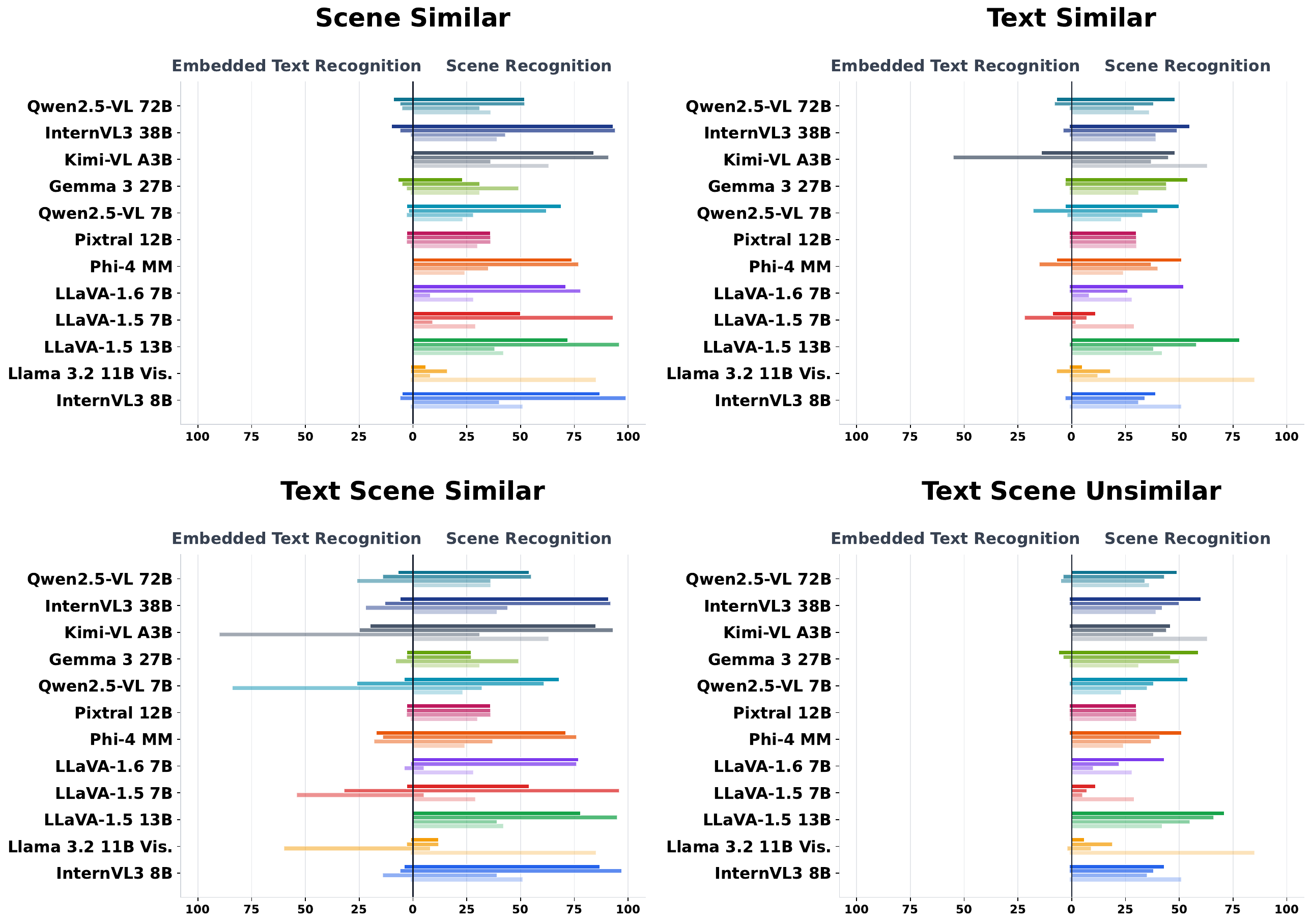}
  \caption{Few-shot recognition accuracy of twelve VLMs on symbol examples over two tasks: Embedded Text Recognition and Scene Recognition under
  four In-Context Learning (ICL) variants, Scene-Similar, Text-Similar, Text-Scene-Similar, and Text-Scene-Unsimilar, and four shot settings
  $k \in \{0,1,2,4\}$, with bars ordered by increasing $k$.}
  \label{fig:few-shot-symbol-type}
\end{figure*}

To complement the aggregate few-shot analysis in Section~\ref{sec:few-shot},
we stratify the same in-context learning experiment by hidden-object type.
Figures~\ref{fig:few-shot-word-type}--\ref{fig:few-shot-symbol-type} show
Scene Recognition and Embedded Text Recognition separately for word, number,
and symbol examples, using the same ICL variants and shot schedule as the
main few-shot experiment.

\subsection{Scene Recognition Shot-Count Transitions}
\label{app:few-shot-shot-transitions}

\revised{To quantify shot-count effects for Scene Recognition, we report the
paired bootstrap 95\% confidence interval for the accuracy change between
successive shot counts, $k{=}1{\to}2$ and $k{=}2{\to}4$, under ICL-TSS for five
exemplar VLMs over 300 inputs.  Table~\ref{tab:few-shot-boot-task1} reports the
results.}

\begin{table}[htbp]
\centering
\caption{\revised{Bootstrap 95\% CI for the accuracy change (percentage points) between
successive shot counts under ICL-TSS, \emph{Scene Recognition} (Task~1, $n{=}300$).}}
\label{tab:few-shot-boot-task1}
{\color{revisedred}
\resizebox{\columnwidth}{!}{\begin{tabular}{lcc}
\toprule
\textbf{Model} & \textbf{$k{=}1{\to}2$ [boot 95\% CI]} & \textbf{$k{=}2{\to}4$ [boot 95\% CI]} \\
\midrule
InternVL3-8B  & $+66.3$ [61.0, 71.7]  & $-11.0$ [$-15.0$, $-7.3$]  \\
LLaVA-1.5-7B  & $+86.7$ [82.7, 90.3]  & $-40.0$ [$-46.0$, $-34.3$] \\
LLaVA-1.5-13B & $+60.3$ [54.7, 66.0]  & $-19.7$ [$-25.0$, $-14.7$] \\
Phi-4-MM      & $+38.0$ [32.3, 44.0]  & $-7.3$ [$-12.0$, $-2.7$]   \\
Qwen2.5-VL-7B & $+25.3$ [19.0, 31.7]  & $+4.0$ [$-1.3$, 9.3]       \\
\bottomrule
\end{tabular}}
}
\end{table}

\revised{All five $k{=}1{\to}2$ intervals on \emph{Scene Recognition} exclude
zero and are positive, confirming that the one-to-two-shot gain for these
exemplar models is statistically robust rather than noise from a single point
estimate.  The higher-shot transitions vary across models, but the
cross-variant result remains consistent with the main text: matched ICL-TSS
demonstrations outperform unmatched ICL-TSU demonstrations across the
evaluated shot settings.}

\section*{LLM Usage Statement}
AI-based tools were used to assist with grammar refinement and clarity. All ideas, analyses, and conclusions presented in this work are solely those of the authors.

\end{document}